\pdfoutput=1

\documentclass[10pt,twocolumn,letterpaper]{article}

\usepackage[pagenumbers]{cvpr} %

\providecommand{\suppcolw}{\columnwidth}

\usepackage{xspace}
\usepackage{placeins}  %
\newcommand{\method}{Sample\&Fuse\xspace} %

\definecolor{cvprblue}{rgb}{0.21,0.49,0.74}
\usepackage[pagebackref,breaklinks,colorlinks,allcolors=cvprblue]{hyperref}
\usepackage{array}
\usepackage{microtype}
\newcommand{\mainref}[1]{\cref{#1}}

\def\confName{CVPR}
\def\confYear{2027}

\newcommand{\projecturl}{https://bf2harven.github.io/Sample-and-Fuse/}
\newcommand{\projectlink}{\href{\projecturl}{\texttt{bf2harven.github.io/Sample-and-Fuse}}}
\title{Sample\&Fuse: Enhancing Feed-Forward 3D Gaussian Splatting Renders\\with Per-Ray Depth Distributions}
\author{
Aaron Olender$^{1,2,*,\ddagger}$\hspace{0.6em}%
Roni Itkin$^{1,2,*,\ddagger}$\hspace{0.6em}%
Ishay Be'ery$^{1}$\hspace{0.6em}%
Ianir Ideses$^{1}$\hspace{0.6em}%
Sagie Benaim$^{1,2,\dagger}$\hspace{0.6em}%
Eli Alshan$^{1,\dagger}$\\
$^{1}$Amazon Prime Video\qquad $^{2}$Hebrew University of Jerusalem\\[0.3em]
{\small Project page: \projectlink}
}

\makeatletter\patchcmd{\@maketitle}{\vskip .375in}{\vskip .22in}{}{\errmessage{patch failed}}\makeatother
\begin{document}
\twocolumn[{%
\renewcommand\twocolumn[1][]{#1}%
\maketitle
\vspace*{-19pt}%
\begin{center}
  \captionsetup{type=figure}%
  \includegraphics[width=\textwidth]{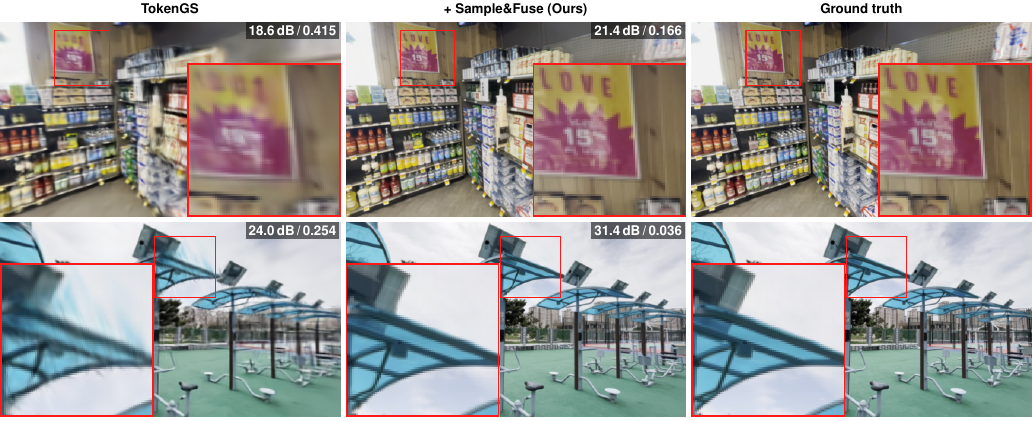}%
  \captionof{figure}{%
\textbf{\method recovers fine details of feed-forward 3DGS renders from the input views.}
For each target pixel, \method samples the input views at several depths drawn from the Gaussians' compositing-weight distribution along the ray, and learns to fuse the sampled colors with the render.
\method is plug-and-play and applies to diverse feed-forward backbones.
DL3DV targets rendered by TokenGS~\cite{ren2026tokengs} from six input views, enhanced renders and the ground truth, with boxed regions enlarged and PSNR\,/\,LPIPS per image.%
}

  \label{fig:teaser}
\end{center}%
}]
{\renewcommand{\thefootnote}{\fnsymbol{footnote}}%
\footnotetext[1]{Equal contribution.\quad\textsuperscript{\dag}Equal supervision.}%
\footnotetext[3]{Work done during an internship at Amazon Prime Video.}}%
\begin{abstract}
Feed-forward 3D Gaussian Splatting (3DGS) reconstructs a scene from a few input images in a single pass, but its novel-view renders often lack fine details that the nearby input views clearly capture.
Many render enhancers rely on generative priors that are prone to hallucinations, and those that use the input views locate details by image matching or near a single depth per pixel, which can be unreliable where the reconstruction is inaccurate. %
Our key insight is that even there, the Gaussians tell us where to look in the input views: along each target ray, their compositing weights define a distribution over candidate depths that carries more information than any single depth.
Building on this, we introduce \method, a single-pass, feed-forward enhancer that (1) samples the input views at several depths drawn from this distribution and (2) learns, for each target pixel, how to fuse the sampled colors with the render.
\method achieves the highest PSNR among evaluated enhancers on the same renders.
A single network trained on renders from one feed-forward model improves unseen backbones without retraining, reducing LPIPS by 38\% on average at six input views.
It transfers zero-shot to new datasets and 4K renders.

\end{abstract}
\section{Introduction}
\label{sec:intro}

Feed-forward 3D Gaussian Splatting (3DGS) reconstructs a scene
from a few input images in a single network
pass~\cite{charatan2024pixelsplat,chen2024mvsplat,xu2025depthsplat}.
Its strong learned priors and low latency make it attractive for new
scenes, yet its novel-view renders often lack fine details that
remain visible in the nearby input views~\cite{tang2025hisplat}.
We tackle the task of recovering these details from the input views
with a feed-forward enhancer that applies across feed-forward 3DGS
models.

Render enhancers address this by improving the rendered image after
reconstruction.
Generative enhancers~\cite{wu2025difix3d,cao2026geoquery,artifixer,gsfixer}
rely on learned image priors, which can hallucinate content the input
views do not contain.
Enhancers that draw on the input views must locate each target pixel
in them, either by learned image
matching~\cite{zhou2023nerflix,bosiger2024mariner} or around a single
depth per pixel, rendered or estimated~\cite{catleychandar2024roguenerf,cao2026geoquery,nguyen2025ibgs,yoon2024gmt},
rather than the full range of depths along the ray. Both can be unreliable where the reconstruction is inaccurate.

\begin{figure*}[t]
  \centering
  \includegraphics[width=\textwidth]{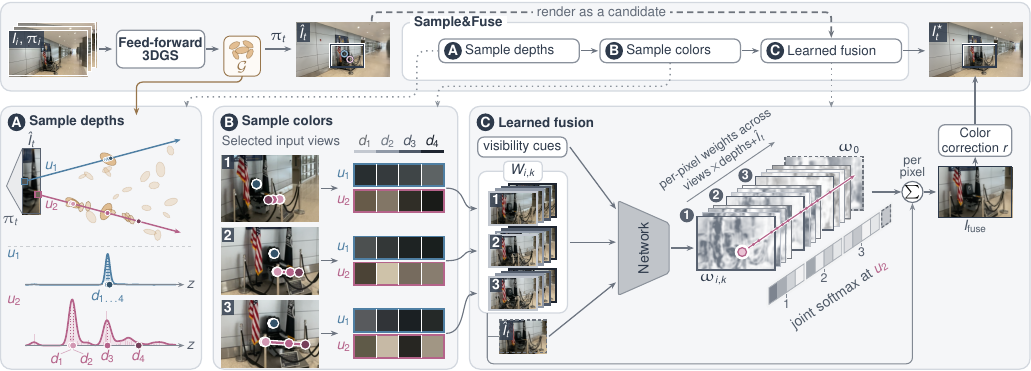}
  \caption{%
  \textbf{\method samples input-view colors across each target ray's depth
  distribution and learns to fuse them with the initial render.}
  Top: a frozen feed-forward 3DGS model predicts Gaussians $\mathcal G$ from
  the input views and renders $\hat I_t$ at the target camera $\pi_t$.
  \method computes $I_t^\star$ in three stages, detailed below for two target
  pixels, $u_1$ (blue) and $u_2$ (pink).
  (A)~First, $K{=}4$ depth hypotheses (dots) are sampled at quantiles of the
  compositing-weight distribution along each target ray, plotted over depth
  $z$ (\cref{sec:depths}).
  They cluster when the weights are concentrated ($u_1$) and span different
  depths when the weights spread over several peaks ($u_2$).
  (B)~Then, the hypotheses are projected into the selected input views 1 to 3,
  and the colors at their projections are sampled (swatches, one column per
  depth; \cref{sec:warp}).
  The hypotheses of $u_1$ land within 3\,px and yield similar colors. Those
  of $u_2$ spread over 19 to 68\,px and yield different colors.
  (C)~Finally, a network takes the sampled images (one stack of $K$ images per
  view), the render (dashed) and per-candidate cues (visibility,
  quantile level, viewing angle), and predicts per-pixel weights over all
  views $\times$ depths and the render with one joint softmax (bar: the
  weights at $u_2$).
  The weighted sum of the sampled colors and the render, plus a bounded
  color correction, gives $I_t^\star$
  (\cref{sec:blend}).
}
  \label{fig:method}
\vspace{-2mm}%
\end{figure*}

Our key insight is that even where the reconstruction is inaccurate, it already tells us where to look in the input views.
A rendered depth collapses the Gaussians' compositing weights along a ray into a single value, but their distribution carries more information.
At some pixels the weights concentrate at one depth; at others they spread along the ray (\cref{fig:method}).
Where the weights spread, the render blends contributions from different depths, which can blur details visible in the input views.
By projecting several depths into these views, we obtain candidate pixels that a single depth may miss.
Some candidates are wrong, due to depth, visibility or alignment errors, so they must be weighed against each other and the render.

To this end, we introduce \method, a feed-forward enhancer that works
in two steps:
(1)~\emph{Sample.} The compositing weights along each target ray define
a distribution over depth, from which we take $K$ depths (four in our
setting) at evenly spaced quantiles from the 10th to the 90th
percentile.
We project these depths into a few selected input views and sample
their colors.
(2)~\emph{Fuse.} A network predicts, for each target pixel, convex
weights over the sampled colors and the render, which down-weight
unreliable candidates, followed by a bounded color correction.
Both steps run in a single forward pass.

We evaluate \method on five feed-forward backbones and three datasets.
We show that a single network, trained only on TokenGS~\cite{ren2026tokengs}
renders of DL3DV~\cite{ling2024dl3dv}, plugs into other backbones
without retraining: it improves the six-view PSNR of four unseen
backbones by 3.0\,dB on average.
On DepthSplat~\cite{xu2025depthsplat}, with six input views, it exceeds the strongest PSNR
competitor, NeRFLiX, by 1.4\,dB with 40\% lower LPIPS.
It also transfers zero-shot to RealEstate10K~\cite{zhou2018stereo} and
ACID~\cite{liu2021infinite}, and to renders at up to $3840{\times}2048$,
where it surpasses LGTM~\cite{lao2026lgtm}, a model designed for
high-resolution rendering, by 0.4\,dB at 4K, with 4.3$\times$ fewer primitives.

Our main contributions are:
\begin{itemize}
  \item We observe that the compositing-weight distribution of feed-forward
  3DGS along each target ray carries more information than a single
  depth: sampling the input views across it improves over a single
  depth by 0.5 to 0.8\,dB.
  \item We introduce \method, to our knowledge the first feed-forward enhancer
  that samples the input views at multiple depths drawn from this
  distribution and learns to fuse the samples with the render.
  \item \method is plug-and-play: trained once, it improves off-the-shelf feed-forward models without retraining, by
  up to 4.2\,dB in PSNR and 47\,\% in LPIPS with six input views, transfers to new datasets and to resolutions up to
  $3840{\times}2048$, and achieves the highest PSNR among the evaluated enhancers on the same renders.
\end{itemize}
\section{Related Work}
\label{sec:related}

\noindent\textbf{Feed-forward 3DGS.}
3DGS~\cite{kerbl3dgs} represents a scene with anisotropic Gaussian
primitives, optimized per scene from posed images and rendered by
alpha compositing along each ray.
Feed-forward methods instead predict these primitives directly
from input views, using architectures based on epipolar
attention~\cite{charatan2024pixelsplat}, cost
volumes~\cite{chen2024mvsplat,xu2025depthsplat}, or learned
scene tokens~\cite{ren2026tokengs,itkin2026globalsplat}.
Later methods extend feed-forward reconstruction to larger view sets~\cite{wang2025zpressor,wang2026volsplat}
and unknown camera poses~\cite{ye2025noposplat,jiang2025anysplat,
ye2026yonosplat}.
Despite these advances, Gaussian renders can still lose fine
textures visible in the source images~\cite{tang2025hisplat,
nguyen2025ibgs}.
\method enhances these renders with one network across backbones.

\noindent\textbf{3DGS refinement and texturing.}
Several methods refine Gaussians after initial prediction, with
learned optimizers~\cite{chen2024g3r,pearl2026learn2splat} or
iterative rendering feedback~\cite{xu2026resplat,park2026deltasplat}.
Textured-Gaussian methods increase per-primitive appearance detail
through per-scene optimization~\cite{chao2025texturedgaussians,
rong2025gstex}, while LGTM~\cite{lao2026lgtm} predicts textured
Gaussians feed-forward at up to 4K resolution.
These change the scene representation, whereas \method
keeps the Gaussians and samples missing detail from
the input images after rendering.

\noindent\textbf{Image-based rendering.}
Early approaches select and blend source observations based
on viewing geometry~\cite{kang2006ibr,debevec1996facade,buehler2001ulr},
while Deep Blending learns per-pixel blending
weights~\cite{hedman2018deepblending}, as do kernel-prediction
denoisers~\cite{bako2017kernel,mildenhall2018burst}.
Later methods warp source-image features and decode them into
novel views~\cite{riegler2020fvs,riegler2021svs,cao2022fwd,
harrer2023inovis}.
Plane-sweep methods~\cite{flynn2016deepstereo} and multiplane
images~\cite{zhou2018stereo} sample the source images over a fixed
set of depth planes.
Generalizable methods such as IBRNet~\cite{wang2021ibrnet} and GPNR~\cite{suhail2022gpnr} render each view from scratch by aggregating many samples along every target ray, while ENeRF~\cite{lin2022enerf} uses estimated depth to guide efficient sampling.
IBRNet follows NeRF's hierarchical sampling~\cite{mildenhall2020nerf}, drawing fine samples from a coarse network's weight distribution to evaluate a radiance field.
Unlike these methods, which reproject through one reconstructed surface per pixel, sample fixed depth planes, or render each view from scratch, \method takes a few quantiles of a frozen 3DGS's compositing weights to select where to retrieve input-view colors, and fuses them with the initial render.

\noindent\textbf{Image-based Gaussian splatting.}
IBGS~\cite{nguyen2025ibgs} samples source colors at multiple
Gaussian-ray intersections near the median depth, aggregates them
using Gaussian compositing weights, and predicts a residual
correction from the result.
GADA~\cite{lim2026gada} iteratively aligns source observations
using deformable offsets and combines them with learned
confidence weights.
Both IBGS and GADA jointly optimize their Gaussian scene
representations and rendering networks for each scene,
whereas \method is trained once and applied feed-forward to
frozen reconstructions.
Unlike IBGS, which samples near the median depth, \method samples
across the compositing-weight distribution along the ray, from
its 10th to its 90th percentile.

\noindent\textbf{Render enhancement.}
Generative enhancers such as Difix~\cite{wu2025difix3d},
3DGS-Enhancer~\cite{liu2024gsenhancer},
GeoQuery~\cite{cao2026geoquery}, FlowR~\cite{flowr},
ArtiFixer~\cite{artifixer}, and GSFixer~\cite{gsfixer} apply learned image priors,
optionally conditioned on reference views; such priors can introduce content
unsupported by the inputs~\cite{wu2025difix3d,artifixer}.
Reference-based enhancers transfer details from nearby source images
using learned features: NeRFLiX~\cite{zhou2023nerflix} aggregates
neighboring views, and MaRINeR~\cite{bosiger2024mariner} matches the
render to a reference before hierarchical detail transfer.
Others also use the reconstructed geometry:
RoGUENeRF~\cite{catleychandar2024roguenerf} reprojects nearby
training images through the rendered depth, and
GMT~\cite{yoon2024gmt} aligns source-view features with
generalizable NeRF renders at one location per pixel and view,
predicted using the alpha values along the ray.
Unlike these enhancers, \method keeps several depth hypotheses per pixel and convexly fuses their input-view colors with the render, followed by a bounded correction.
\section{Method}
\label{sec:method}

Given $V$ input views $I_i$ with calibrated camera projections $\pi_i$,
a frozen feed-forward model predicts 3D Gaussians $\mathcal G$.
For a target view with camera $\pi_t$, \method computes its image
$I_t^\star$ from $\mathcal G$, the initial render $\hat I_t$ and the input
views (\cref{fig:method}).
The Gaussians' compositing weights define a distribution over depths along
each target ray.
These depths provide candidate 3D locations whose projections identify
possible correspondences in the input views.
\method first samples depths from this distribution (\cref{sec:depths}),
then samples input-view colors at these depths (\cref{sec:warp}), and
finally learns to fuse them with the initial render (\cref{sec:blend}):
\begin{equation}
  I_t^\star(u)=I_{\mathrm{fuse}}(u)+r(u),
  \label{eq:correction}
\end{equation}
where, at each target pixel $u$, $I_{\mathrm{fuse}}$ is a convex
combination of the sampled colors and the rendered color, with learned
weights, and $r$ is a bounded RGB correction.

\subsection{Sampling depths}
\label{sec:depths}

At each target pixel $u$, we sample $K=4$ depth hypotheses
at quantile levels $q_k$ evenly spaced from 0.1 to 0.9 of the
compositing-weight distribution along the target ray
(\cref{fig:method}A).
Let $\beta_g(u)$ denote the compositing weight of Gaussian $g$
at pixel $u$~\cite{kerbl3dgs}, and $z_g$ its center depth
in the target camera. Each hypothesis $d_k(u)$ is the smallest depth
at which the cumulative fraction of the weights reaches $q_k$:
\begin{equation}
  d_k(u)=\inf\!\left\{z:
  \frac{\sum_{g:z_g\le z}\beta_g(u)}
       {\sum_g\beta_g(u)}\ge q_k\right\}.
  \label{eq:quantiles}
\end{equation}
On nearly empty rays, whose accumulated opacity (the denominator) is at
most $10^{-3}$, all $K$ hypotheses take the depth of the last contributing
Gaussian. %
Quantile sampling adapts the hypotheses to the compositing-weight
distribution: they cluster where the weights are concentrated and
span a wider depth range where they are spread.

\subsection{Sampling colors}
\label{sec:warp}
\label{sec:hyp}

\noindent\textbf{Input view selection.}
To sample colors from views close to the target view, we select a subset
$\mathcal V_t$ of the input views by voting.
Each target pixel $u$ back-projects its expected depth $D_t(u)$, the
compositing-weighted mean depth along its ray, to a 3D point.
It votes for the input view whose ray to this point makes the smallest
angle with the target ray, among the views in which the point lies in
front of the camera, projects inside the image, and is unoccluded
(estimated transmittance at least 0.5).
We keep the $\min(V,3)$ views with the most votes.

\noindent\textbf{Multi-depth reprojection.}
For each target pixel $u$, we back-project its depth hypotheses
$d_k(u)$ to 3D points $X_k(u)$ and project them into each selected input
view $i\in\mathcal V_t$, at pixels $u_{i,k}$ with depths $z_{i,k}$.
Bilinear sampling of $I_i$ at $u_{i,k}$ yields the sampled color
$W_{i,k}(u)$ of candidate $(i,k)$ (\cref{fig:method}B).
A binary mask $M_{i,k}(u)$ marks a candidate as valid when $D_t(u)$ is
positive ($>10^{-2}$), $X_k(u)$ lies in front of camera $i$, and $u_{i,k}$ lies within
$I_i$. %
Further details of depth sampling, view selection and color sampling are given in \cref{sec:supp_retrieval}. %

\subsection{Learned fusion}
\label{sec:blend}

\noindent\textbf{Visibility and cues.}
The projection $u_{i,k}$ of a valid candidate may land on an occluder
rather than on the hypothesized surface.
We therefore estimate the candidate's visibility
in each input view from the frozen Gaussians:
\begin{equation}
  v_{i,k}(u)=1-P_i\!\left(u_{i,k},\,0.95\,z_{i,k}\right),
  \label{eq:occlusion_cue}
\end{equation}
where $P_i(p,z)$ denotes the accumulated opacity up to depth $z$
at pixel $p$ of input view $i$. %
The 5\% depth margin reduces self-occlusion by evaluating
opacity slightly in front of the candidate.
The fusion network receives this soft visibility together with two further cues, the quantile level $q_k$ and the viewing angle between the target ray and the ray from camera $i$ to $X_k(u)$. %

\noindent\textbf{Fusion weights.}
To combine the sampled colors with the initial render,
\method predicts per-pixel fusion weights (\cref{fig:method}C).
A shared convolutional encoder processes each candidate's sampled
color, visibility and cues together with the initial render.
A U-Net aggregates the stacked features into per-pixel context
features $h(u)$.
A logit is predicted for each candidate from its features and
$h(u)$, and for the render from its color and $h(u)$.
The fused color is
\begin{equation}
  I_{\mathrm{fuse}}(u)
  = \omega_0(u)\hat I_t(u)
  + \sum_{i\in\mathcal V_t}\sum_{k=1}^{K}
    \omega_{i,k}(u)W_{i,k}(u),
  \label{eq:blend}
\end{equation}
where $\omega_0$ weights the render and $\omega_{i,k}$
weights the sampled color from input view $i$ at depth hypothesis $k$.
A single softmax over the render and all candidates, with invalid
candidates masked out ($M_{i,k}=0$), produces nonnegative weights
that sum to one.
For pixels without valid candidates, the fused color equals the render.

\noindent\textbf{Color correction.}
A correction head $B_\theta$ then predicts a bounded RGB correction
from $h(u)$ and the fused color:
\begin{equation}
  r(u) = 0.2\tanh B_\theta\bigl(h(u),I_{\mathrm{fuse}}(u)\bigr),
  \label{eq:residual}
\end{equation}
which completes \cref{eq:correction}.

\noindent\textbf{Training objective.}
With the reconstruction model and its Gaussians frozen, we train the
fusion network to minimize
\begin{equation}
  \mathcal L=
  \mathcal L_2(I_t^\star,I_t)
  +0.2\,\mathrm{LPIPS}_{\mathrm{VGG}}(I_t^\star,I_t)
  \label{eq:loss}
\end{equation}
against the ground-truth target view $I_t$, where $\mathcal L_2$ is
mean-squared error and LPIPS uses VGG features~\cite{zhang2018lpips}.
Further architecture and implementation details are given in \cref{sec:supp_arch}. %
\section{Experiments}
\label{sec:experiments}

\providecommand{\tc}{\textcolor{red}{--}}
\providecommand{\mk}[1]{\textsuperscript{#1}}
\providecommand{\psl}{\tc\,/\,\tc\,/\,\tc}
\providecommand{\dpsl}{$\pm$\tc\,/\,$\pm$\tc\,/\,$\pm$\tc}
\providecommand{\rankbox}[2]{{\setlength{\fboxsep}{0.8pt}\colorbox{#1}{#2}}}
\providecommand{\first}[1]{\rankbox{red!30}{#1}}
\providecommand{\second}[1]{\rankbox{orange!30}{#1}}
\providecommand{\third}[1]{\rankbox{yellow!40}{#1}}
\begin{table*}[t]
\caption{%
\textbf{Comparison with competing enhancers.}
All methods enhance the same DepthSplat~\cite{xu2025depthsplat} renders on DL3DV-140~\cite{ling2024dl3dv} ($448{\times}256$), using the same input views. No enhancer saw DepthSplat renders in training.
P/S/L: PSNR$\uparrow$/SSIM$\uparrow$/LPIPS$\downarrow$; best in bold, second best underlined.
Gray row: mean frame gap between consecutive input views; 12 and 24 views use a different index (\cref{sec:setup}).
\S: retrained on TokenGS renders, as \method; \ddag: official weights; $\diamond$: training data include some DL3DV-140 test scenes.
\method leads on every metric at every view count, with its PSNR margin over the runner-up, NeRFLiX, increasing with the number of input views.
Cost: runtime overhead per target (ms) and peak GPU memory above the backbone (GB), measured with TokenGS, 6 views, on one H100.
}
\label{tab:main}
\setlength{\tabcolsep}{5pt}
\centering
\footnotesize
\begin{tabular}{lccccc|cc}%
\toprule
Method & 2 views & 4 views & 6 views & 12 views & 24 views & Time & Peak \\
{\scriptsize\color{gray} input spacing (frames)} & {\scriptsize\color{gray} 47.8} & {\scriptsize\color{gray} 16.0} & {\scriptsize\color{gray} 9.6} & {\scriptsize\color{gray} 8.8} & {\scriptsize\color{gray} 6.4} & overhead & memory \\
 & {\scriptsize P\,/\,S\,/\,L} & {\scriptsize P\,/\,S\,/\,L} & {\scriptsize P\,/\,S\,/\,L} & {\scriptsize P\,/\,S\,/\,L} & {\scriptsize P\,/\,S\,/\,L} & {\scriptsize ms} & {\scriptsize GB} \\
\midrule
Render & 19.43\,/\,.627\,/\,.306 & 23.03\,/\,.780\,/\,.179 & 24.08\,/\,.819\,/\,.150 & 22.06\,/\,.763\,/\,.197 & 20.20\,/\,.707\,/\,.255 & -- & -- \\
ULR~\cite{buehler2001ulr} & 19.73\,/\,.610\,/\,.347 & 23.62\,/\,.766\,/\,.227 & 25.26\,/\,.817\,/\,.189 & 24.11\,/\,.782\,/\,.221 & 24.22\,/\,.776\,/\,.229 & 0.9 & 0.7 \\
Difix~\cite{wu2025difix3d}\mk{\ddag$\diamond$} & 19.66\,/\,.630\,/\,.274 & 23.54\,/\,.790\,/\,.163 & 24.85\,/\,.832\,/\,.135 & 23.66\,/\,.803\,/\,.149 & 22.48\,/\,.781\,/\,.159 & 483.4 & 12.4 \\
GeoQuery~\cite{cao2026geoquery}\mk{\ddag$\diamond$} & 19.82\,/\,.638\,/\,.282 & 23.60\,/\,.792\,/\,.167 & 24.88\,/\,.833\,/\,.138 & 23.48\,/\,.797\,/\,.160 & 22.40\,/\,.775\,/\,.171 & 444.7 & 13.7 \\
NeRFLiX~\cite{zhou2023nerflix}\mk{\S} & \underline{20.21}\,/\,\underline{.658}\,/\,.339 & \underline{24.84}\,/\,\underline{.815}\,/\,.192 & \underline{26.88}\,/\,\underline{.863}\,/\,.148 & \underline{25.90}\,/\,\underline{.836}\,/\,.179 & \underline{25.71}\,/\,.825\,/\,.197 & 80.3 & 6.5 \\
MaRINeR~\cite{bosiger2024mariner}\mk{\S} & 19.94\,/\,.631\,/\,\underline{.269} & 23.86\,/\,.788\,/\,\underline{.150} & 25.27\,/\,.833\,/\,\underline{.117} & 23.57\,/\,.790\,/\,\underline{.135} & 21.99\,/\,.750\,/\,.154 & 50.3 & 8.1 \\
IBGS~\cite{nguyen2025ibgs}\mk{\S} & 20.00\,/\,.616\,/\,.314 & 24.41\,/\,.794\,/\,.179 & 26.55\,/\,.857\,/\,.126 & 25.21\,/\,.831\,/\,.147 & 25.48\,/\,\underline{.843}\,/\,\underline{.139} & 20.0 & 2.6 \\
\textbf{\method{} (Ours)} & \textbf{20.81}\,/\,\textbf{.659}\,/\,\textbf{.258} & \textbf{25.83}\,/\,\textbf{.837}\,/\,\textbf{.127} & \textbf{28.28}\,/\,\textbf{.890}\,/\,\textbf{.089} & \textbf{27.79}\,/\,\textbf{.883}\,/\,\textbf{.093} & \textbf{28.75}\,/\,\textbf{.898}\,/\,\textbf{.084} & 8.2 & 4.5 \\
\bottomrule
\end{tabular}

\end{table*}
\begin{table*}[t]
\caption{\textbf{Other backbones, without retraining.} One \method network, trained on TokenGS renders only, enhances TokenGS and four unseen backbones on DL3DV-140, each at its own resolution and cameras (under its name, pred.\ cam.: its own, aligned at test time as in YoNoSplat~\cite{ye2026yonosplat}). P\,/\,S\,/\,L, gray row and view indices as in \cref{tab:main}. TokenGS at 12 and 24 views: its 6-view checkpoint. \method improves every backbone on all metrics at every view count.}
\label{tab:backbones}

\centering
\footnotesize
\setlength{\tabcolsep}{5pt}
\begin{tabular}{llccccc}
\toprule
Backbone & Method & 2 views & 4 views & 6 views & 12 views & 24 views \\
 & {\scriptsize\color{gray} input spacing (frames)} & {\scriptsize\color{gray} 47.8} & {\scriptsize\color{gray} 16.0} & {\scriptsize\color{gray} 9.6} & {\scriptsize\color{gray} 8.8} & {\scriptsize\color{gray} 6.4} \\
 & & {\scriptsize P\,/\,S\,/\,L} & {\scriptsize P\,/\,S\,/\,L} & {\scriptsize P\,/\,S\,/\,L} & {\scriptsize P\,/\,S\,/\,L} & {\scriptsize P\,/\,S\,/\,L} \\
\midrule
TokenGS~\cite{ren2026tokengs} & Render & 19.89\,/\,.624\,/\,.429 & 22.78\,/\,.731\,/\,.331 & 23.69\,/\,.759\,/\,.310 & 21.65\,/\,.676\,/\,.392 & 20.58\,/\,.632\,/\,.435 \\
{\scriptsize\itshape GT cam., $448{\times}256$} & \textbf{\method{} (Ours)} & \textbf{20.55}\,/\,\textbf{.639}\,/\,\textbf{.283} & \textbf{25.30}\,/\,\textbf{.812}\,/\,\textbf{.147} & \textbf{27.72}\,/\,\textbf{.871}\,/\,\textbf{.104} & \textbf{27.06}\,/\,\textbf{.850}\,/\,\textbf{.122} & \textbf{27.96}\,/\,\textbf{.865}\,/\,\textbf{.111} \\
\midrule
DepthSplat~\cite{xu2025depthsplat} & Render & 19.43\,/\,.627\,/\,.306 & 23.03\,/\,.780\,/\,.179 & 24.08\,/\,.819\,/\,.150 & 22.06\,/\,.763\,/\,.197 & 20.20\,/\,.707\,/\,.255 \\
{\scriptsize\itshape GT cam., $448{\times}256$} & \textbf{\method{} (Ours)} & \textbf{20.81}\,/\,\textbf{.659}\,/\,\textbf{.258} & \textbf{25.83}\,/\,\textbf{.837}\,/\,\textbf{.127} & \textbf{28.28}\,/\,\textbf{.890}\,/\,\textbf{.089} & \textbf{27.79}\,/\,\textbf{.883}\,/\,\textbf{.093} & \textbf{28.75}\,/\,\textbf{.898}\,/\,\textbf{.084} \\
\midrule
ReSplat~\cite{xu2026resplat}, init. & Render & 18.66\,/\,.584\,/\,.397 & 23.81\,/\,.784\,/\,.212 & 25.71\,/\,.838\,/\,.165 & 24.56\,/\,.811\,/\,.184 & 23.65\,/\,.800\,/\,.194 \\
{\scriptsize\itshape GT cam., $448{\times}256$} & \textbf{\method{} (Ours)} & \textbf{19.64}\,/\,\textbf{.604}\,/\,\textbf{.308} & \textbf{25.90}\,/\,\textbf{.836}\,/\,\textbf{.128} & \textbf{28.49}\,/\,\textbf{.893}\,/\,\textbf{.088} & \textbf{28.10}\,/\,\textbf{.887}\,/\,\textbf{.090} & \textbf{29.41}\,/\,\textbf{.907}\,/\,\textbf{.077} \\
\midrule
ReSplat, refined (4 it.) & Render & 18.69\,/\,.584\,/\,.399 & 23.95\,/\,.782\,/\,.212 & 25.75\,/\,.834\,/\,.165 & 25.70\,/\,.832\,/\,.164 & 25.34\,/\,.832\,/\,.166 \\
{\scriptsize\itshape GT cam., $448{\times}256$} & \textbf{\method{} (Ours)} & \textbf{19.63}\,/\,\textbf{.600}\,/\,\textbf{.314} & \textbf{25.92}\,/\,\textbf{.835}\,/\,\textbf{.129} & \textbf{28.51}\,/\,\textbf{.892}\,/\,\textbf{.089} & \textbf{28.36}\,/\,\textbf{.891}\,/\,\textbf{.087} & \textbf{29.75}\,/\,\textbf{.912}\,/\,\textbf{.074} \\  %
\midrule
YoNoSplat~\cite{ye2026yonosplat} & Render & 19.57\,/\,.585\,/\,.318 & 23.43\,/\,.768\,/\,.174 & 24.65\,/\,.814\,/\,.141 & 23.19\,/\,.768\,/\,.180 & 22.65\,/\,.758\,/\,.193 \\
{\scriptsize\itshape GT cam., $224^2$} & \textbf{\method{} (Ours)} & \textbf{20.55}\,/\,\textbf{.615}\,/\,\textbf{.270} & \textbf{25.87}\,/\,\textbf{.830}\,/\,\textbf{.120} & \textbf{28.21}\,/\,\textbf{.886}\,/\,\textbf{.084} & \textbf{27.74}\,/\,\textbf{.872}\,/\,\textbf{.093} & \textbf{29.00}\,/\,\textbf{.893}\,/\,\textbf{.080} \\
\midrule
AnySplat~\cite{jiang2025anysplat} & Render & 15.80\,/\,.484\,/\,.440 & 19.74\,/\,.632\,/\,.295 & 21.57\,/\,.696\,/\,.245 & 21.59\,/\,.706\,/\,.263 & 21.52\,/\,.701\,/\,.273 \\
{\scriptsize\itshape pred.\ cam., $448^2$} & \textbf{\method{} (Ours)} & \textbf{16.62}\,/\,\textbf{.508}\,/\,\textbf{.405} & \textbf{20.79}\,/\,\textbf{.660}\,/\,\textbf{.247} & \textbf{23.03}\,/\,\textbf{.735}\,/\,\textbf{.187} & \textbf{24.72}\,/\,\textbf{.788}\,/\,\textbf{.168} & \textbf{25.68}\,/\,\textbf{.807}\,/\,\textbf{.150} \\
\bottomrule
\end{tabular}
\end{table*}

Our experiments show that \method outperforms reference-based, geometry-guided and generative enhancers in PSNR on the same renders, and that a single network, trained once, is plug-and-play: without retraining, it improves renders of other feed-forward backbones, from more input views than seen in training, and on other datasets (\cref{sec:quantitative}).
It also recovers 2K and 4K detail from compact reconstructions, surpassing a model trained for high-resolution rendering.
\Cref{sec:qualitative} compares the enhanced images, \cref{sec:ablation} isolates the effects of the fusion components and of sampling the depth distribution, and \cref{sec:limitations} discusses limitations.
The appendix provides further quantitative results and computational costs (\cref{sec:supp_quant}), qualitative results (\cref{sec:supp_qual}), ablations (\cref{sec:supp_ablations}), and implementation details and baseline adaptations (\cref{sec:supp_details}).

\subsection{Experimental setup}
\label{sec:setup}

\noindent\textbf{Datasets.}
We train on DL3DV-10K~\cite{ling2024dl3dv} and evaluate on DL3DV-140 at $448{\times}256$, our main benchmark. With diverse real-world indoor and outdoor scenes, DL3DV is the most challenging of our three datasets.
For two, four and six input views, we use DepthSplat's evaluation index, whose targets are all frames among the first 50, and score only the frames that are not input views.
The 12- and 24-view evaluations on DL3DV-140 use YoNoSplat's index~\cite{ye2026yonosplat}, with eight target views per scene.
For DL3DV-140, we evaluate 140 scenes, or 139 when using YoNoSplat's data loader (\cref{tab:supp_data_details}).
RealEstate10K~\cite{zhou2018stereo} (real-estate videos) and ACID~\cite{liu2021infinite} (aerial coastline videos), the standard two-view benchmarks of feed-forward 3DGS, are unseen by \method and test its out-of-distribution generalization (two input views, pixelSplat's index~\cite{charatan2024pixelsplat}).
For 2K and 4K, we follow LGTM's protocol~\cite{lao2026lgtm}: DL3DV scenes with 2 input and 4 target views among the first 10 frames, JPEG-compressed frames, and targets cropped to $1920{\times}1024$ and $3840{\times}2048$.

\noindent\textbf{Metrics.}
We report PSNR, SSIM~\cite{wang2004ssim} and LPIPS~\cite{zhang2018lpips} on novel views, averaging over the target views of each scene and then over scenes.
PSNR and SSIM measure fidelity to the ground-truth view and thus penalize invented detail, and LPIPS measures perceptual similarity. At 2K and 4K, LPIPS is computed at 1024\,px, as in LGTM.

\noindent\textbf{Backbones.}
\method is a deterministic plug-in: it uses only a backbone's Gaussians, its render and its input views.
We use five frozen feed-forward models that differ in representation, cameras and resolution, each run as released.
TokenGS~\cite{ren2026tokengs}, on which \method is trained, decodes a fixed set of learned Gaussian tokens not tied to pixels ($448{\times}256$, ground-truth cameras).
DepthSplat~\cite{xu2025depthsplat} predicts pixel-aligned Gaussians from multi-view depth (its base model: the DL3DV model at $448{\times}256$, the RealEstate10K model at $256^2$, and the RealEstate10K+DL3DV model for 2K and 4K).
At 2K and 4K, it takes $448{\times}256$ input images, its DL3DV resolution. Its Gaussians, too thin at the target size, are rendered there at their input-size footprint with Mip-Splatting's 3D filter~\cite{yu2024mipsplatting}, while the input photos stay at full resolution. ReSplat~\cite{xu2026resplat} predicts initial Gaussians and refines them with learned updates; we enhance both the initial and the refined (4 iterations) renders ($448{\times}256$).
YoNoSplat~\cite{ye2026yonosplat} and AnySplat~\cite{jiang2025anysplat} are pose-free: they predict the Gaussians and the cameras from the images alone; we run YoNoSplat ($224^2$) with ground-truth cameras, and AnySplat ($448^2$, trained on mixed datasets) with its own.

\noindent\textbf{Training.} \label{sec:training}
We train \method from scratch on renders of a frozen 1{,}024-token TokenGS~\cite{ren2026tokengs} model, on 8{,}358 DL3DV-10K scenes disjoint from DL3DV-140, at $256{\times}256$: each sample has 2, 4 or 6 input views and four target views.
DL3DV-140 evaluation uses the larger 4{,}096-token checkpoints.
We train on TokenGS because its fixed, compact set of Gaussians makes it cheaper to store reconstructions of thousands of training scenes.
We optimize the loss of \cref{eq:loss} with AdamW (learning rate $4{\cdot}10^{-4}$, cosine schedule) for 60k steps with 8 scenes per batch.
Further training details are given in \cref{sec:supp_training}. %
All results except the ablations use this checkpoint, with no per-backbone, -dataset, -view-count or -resolution tuning.

\noindent\textbf{Baselines.} We compare \method against reference-based, geometry-guided and generative enhancers, as well as a non-learned blending baseline.
Where \method samples several depths per pixel, these methods match images, follow a single depth, or rely on a generative prior.
All methods perform the same task on the same inputs: given a frozen backbone's render of a target view and its input views, they produce an enhanced image in a single pass, without per-scene optimization or changing the Gaussians.
\emph{Reference-based enhancement}: NeRFLiX~\cite{zhou2023nerflix} aggregates features of nearby input views and MaRINeR~\cite{bosiger2024mariner} matches features of a reference image.
\emph{Geometry-guided retrieval}: IBGS~\cite{nguyen2025ibgs}, a per-scene 3DGS method, blends input-view colors on top of the render; we use its blending network as the enhancer.
These three are retrained for the task like \method, on TokenGS renders of the same DL3DV-10K scenes, and applied to the other backbones without retraining. \Cref{sec:supp_baselines} details how each is adapted.
\emph{Generative enhancement}: Difix~\cite{wu2025difix3d} (reference-conditioned)
and GeoQuery~\cite{cao2026geoquery}, which adds geometric guidance to a diffusion model. We evaluate both with their official weights (\ddag) as image enhancers with the input view nearest to the target as reference.
\emph{Non-learned blending}: Unstructured Lumigraph Rendering (ULR)~\cite{buehler2001ulr} blends up to three unoccluded input views closest in angle to the target ray, warped with the rendered depth (details in \cref{sec:supp_ulr}).
At 2K and 4K, we also compare with LGTM~\cite{lao2026lgtm}, which retrains DepthSplat at high resolution and attaches a learned texture to each Gaussian (numbers from its paper).

\subsection{Quantitative evaluation}
\label{sec:quantitative}
\label{sec:comparison}
\begin{figure*}[t]
  \centering
  \includegraphics[width=\textwidth]{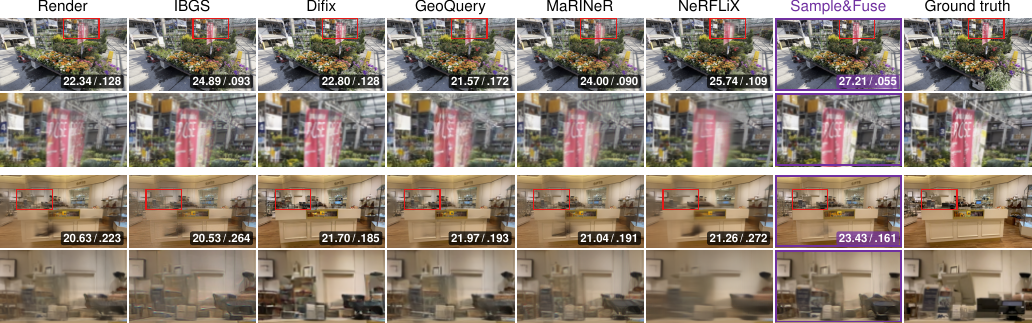}%
  \caption{\textbf{\method recovers input-view detail that other enhancers blur or distort.}
  We compare enhancements of DepthSplat renders on DL3DV-140 with 6 input views.
  Each method's full output is shown with its full-target PSNR\,/\,LPIPS and the marked region enlarged below.
  Top: \method recovers the characters on the hanging banner, which other enhancers blur or distort.
  Bottom: Difix invents a cabinet beside the register, while \method better preserves the original display.}
  \label{fig:qual_ds}
\end{figure*}

\noindent\textbf{Comparison with enhancers.}
On DepthSplat, which neither \method nor the three retrained enhancers saw in training, \method achieves the highest PSNR and SSIM and the lowest LPIPS at every view count (\cref{tab:main}).
With six input views, it exceeds the second-best enhancer on each metric, by 1.40\,dB in PSNR and .027 in SSIM, with 24\,\% lower LPIPS.
Its margin over every other enhancer widens as input views are added (in PSNR, from 0.60\,dB with two views to 1.40\,dB with six), so \method benefits more than they do from additional views.
Difix and GeoQuery add at most 0.8\,dB over the render at two to six views, against up to 4.2\,dB for \method, although their training data include some of the DL3DV-140 test scenes.
\method has 6.9\,M parameters and enhances a $448{\times}256$ target in 8.2\,ms on one H100.

\begin{table}[t]
\caption{\textbf{Generalization across datasets.} \method, NeRFLiX, MaRINeR and IBGS were trained on DL3DV TokenGS renders, Difix and GeoQuery use their official weights and ULR is not learned; all are applied without fine-tuning to DepthSplat~\cite{xu2025depthsplat} renders of RealEstate10K~\cite{zhou2018stereo} and ACID~\cite{liu2021infinite}: DepthSplat's released RE10K $256^2$ two-view model, ground-truth cameras, two input views (pixelSplat's index~\cite{charatan2024pixelsplat}; 6,474 RE10K and 1,595 ACID scenes). P\,/\,S\,/\,L: PSNR$\uparrow$\,/\,SSIM$\uparrow$\,/\,LPIPS$\downarrow$; best enhancer in bold, second underlined. \method has the best PSNR and LPIPS on both datasets.}
\label{tab:datasets_main}

\centering
\footnotesize
\resizebox{\columnwidth}{!}{%
\begin{tabular}{lcc}
\toprule
Method & RE10K & ACID \\
 & {\scriptsize P\,/\,S\,/\,L} & {\scriptsize P\,/\,S\,/\,L} \\
\midrule
Render & 27.25\,/\,.885\,/\,.117 & 28.26\,/\,.844\,/\,.145 \\
ULR~\cite{buehler2001ulr} & 27.24\,/\,.875\,/\,.143 & 28.99\,/\,.847\,/\,.153 \\
Difix~\cite{wu2025difix3d} & 26.68\,/\,.875\,/\,.131 & 27.46\,/\,.833\,/\,.165 \\  %
GeoQuery~\cite{cao2026geoquery} & 26.75\,/\,.876\,/\,.130 & 27.72\,/\,.833\,/\,.164 \\  %
MaRINeR~\cite{bosiger2024mariner} & 27.33\,/\,.878\,/\,\underline{.117} & 28.29\,/\,.836\,/\,\underline{.139} \\
IBGS~\cite{nguyen2025ibgs} & 27.90\,/\,.884\,/\,.124 & 29.07\,/\,.846\,/\,.144 \\  %
NeRFLiX~\cite{zhou2023nerflix} & \underline{28.04}\,/\,\textbf{.895}\,/\,.123 & \underline{29.17}\,/\,\textbf{.859}\,/\,.165 \\
\textbf{\method{} (Ours)} & \textbf{28.17}\,/\,\underline{.891}\,/\,\textbf{.111} & \textbf{29.44}\,/\,\underline{.856}\,/\,\textbf{.129} \\
\bottomrule
\end{tabular}}
\end{table}

\noindent\textbf{Plug-and-play across backbones.}
\label{sec:generalization}
We evaluate the same checkpoint on token-based, pixel-aligned and voxel-merged representations, with given or predicted cameras, each at the backbone's native resolution and camera protocol (\cref{tab:backbones}).
It improves all five backbones on every metric at every input-view count.
Across the four backbones unseen during training, six-view PSNR improves by 3.0\,dB on average and LPIPS drops by 24 to 47\,\%.
The gain is largest on DepthSplat (4.20\,dB), above that on TokenGS itself (4.03\,dB), so the network is not tied to its training backbone. The gain is smallest on AnySplat (1.46\,dB), the only backbone in \cref{tab:backbones} run with predicted cameras.
\method also enhances ReSplat's refined render (four learned update iterations): the refinement adds at most 0.14\,dB to the render at two to six views and 1.7\,dB at 24, and \method adds a further 2.8\,dB at six views and 4.4\,dB at 24.

\noindent\textbf{Input-view counts.}
\method remains effective beyond its training range of two to six input views.
Under the separate 12- and 24-view protocol, a harder setting whose inputs span about 97 and 147 frames against 48 at two to six views, its PSNR increases by 0.9 to 1.4\,dB from 12 to 24 views on every tested backbone, while the quality of their initial renders declines (\cref{tab:main,tab:backbones}): \method benefits from the additional input views even when the backbone does not.
At 24 views, its improvement over the renders ranges from 4.2 to 8.6\,dB; on DepthSplat, its margin over the best other enhancer grows from 1.89 to 3.04\,dB.
The fusion network processes at most three selected input views per target (\cref{sec:hyp}), so its candidate budget stays bounded as more input views become available.

\noindent\textbf{Unseen datasets.}
We apply every DL3DV-trained enhancer without fine-tuning to RealEstate10K and ACID (\cref{tab:datasets_main}).
On DepthSplat renders, \method has the best PSNR and LPIPS on both datasets, 0.13 and 0.27\,dB above NeRFLiX, which has the best SSIM (by .004 and .003); at $576^2$ (matching their training height), Difix and GeoQuery lower PSNR relative to the render on both datasets (by 0.50 to 0.80\,dB).
\method also improves the other backbones on both datasets on every metric.
Its PSNR gains of 0.92 to 1.97\,dB are comparable to its two-view gains on DL3DV (\cref{tab:backbones}), and LPIPS drops by up to 45\,\% (TokenGS on ACID).
These results show transfer across datasets and backbone training distributions without dataset-specific adaptation.

\begin{table}[!htb]
\caption{\textbf{Zero-shot high-resolution novel view synthesis.} DL3DV, two input views, LGTM's protocol~\cite{lao2026lgtm}. DS: DepthSplat; P\,/\,S\,/\,L: PSNR$\uparrow$\,/\,SSIM$\uparrow$\,/\,LPIPS$\downarrow$ (LPIPS at 1024\,px). Prim.: Gaussians ($^*$\,plus a texture each). \dag: high-resolution retraining, results from LGTM (same scenes); \ddag: released DS, run by us. \S: retrained on TokenGS renders; Difix/GeoQuery: official weights. DS and LGTM are shown for reference; best enhancer in bold, second underlined. OOM: out of memory on an 80\,GB H100. \method, trained at $256^2$ only, surpasses LGTM in PSNR and LPIPS even from 4.3$\times$ fewer Gaussians.}
\label{tab:lgtm_main}
\vspace{-1.5mm}%
\centering
\footnotesize
\setlength{\tabcolsep}{2.8pt}
\begin{tabular}{lccc}
\toprule
Method & Prim. & $1920{\times}1024$ & $3840{\times}2048$ \\
 & & {\scriptsize P\,/\,S\,/\,L} & {\scriptsize P\,/\,S\,/\,L} \\
\midrule
DS\mk{\dag} & 983k & 25.70\,/\,.826\,/\,.161 & 24.74\,/\,.801\,/\,.210 \\
+ LGTM\mk{\dag} & 983k$^*$ & 26.22\,/\,.832\,/\,.159 & 25.51\,/\,.827\,/\,.170 \\
\midrule
DS\mk{\ddag} & 229k & 21.88\,/\,.691\,/\,.311 & 21.82\,/\,.732\,/\,.325  \\
+ NeRFLiX\mk{\ddag\S} & 229k & \underline{25.56}\,/\,\underline{.827}\,/\,.163 & 24.79\,/\,\textbf{.831}\,/\,.183  \\
+ IBGS\mk{\ddag\S} & 229k & 25.48\,/\,.810\,/\,\underline{.153} & \underline{25.20}\,/\,.818\,/\,\underline{.168} \\
+ MaRINeR\mk{\ddag\S} & 229k & \multicolumn{1}{c}{OOM} & \multicolumn{1}{c}{OOM} \\
+ Difix~\cite{wu2025difix3d}\mk{\ddag} & 229k & 21.06\,/\,.658\,/\,.214 & \multicolumn{1}{c}{OOM} \\
+ GeoQuery~\cite{cao2026geoquery}\mk{\ddag} & 229k & 21.94\,/\,.696\,/\,.244 & \multicolumn{1}{c}{OOM} \\
+ \textbf{\method{} (Ours)}\mk{\ddag} & 229k & \textbf{26.38}\,/\,\textbf{.831}\,/\,\textbf{.131} & \textbf{25.94}\,/\,\underline{.830}\,/\,\textbf{.144}  \\
\bottomrule
\end{tabular}

\vspace{-2mm}%
\end{table}
\begin{table*}[t]   %
\begin{minipage}[t]{0.48\textwidth}  %
\caption{\textbf{Components.} TokenGS, DL3DV-140, 6 input views. Each row retrains \method with one change. $\Delta$: PSNR difference to the full model. $\le k$ views: at most $k$ selected input views per target (\cref{sec:hyp}). The fusion weights need the sampled colors: removing or shuffling them across samples costs the most.}
\label{tab:ablation_main}
\centering
\footnotesize
\setlength{\tabcolsep}{3pt}
\begin{tabular}{lcccc}
\toprule
Variant & PSNR$\uparrow$ & SSIM$\uparrow$ & LPIPS$\downarrow$ & $\Delta$ \\
\midrule
full model & 27.72 & .871 & .104 & -- \\
\midrule
\multicolumn{5}{l}{\emph{inputs}} \\
no visibility & 27.57 & .868 & .106 & -0.15 \\
\multicolumn{5}{l}{\emph{colors}} \\
shuffled across samples & 26.87 & .852 & .126 & -0.85 \\
none (geometry only) & 26.49 & .848 & .137 & -1.23 \\
\multicolumn{5}{l}{\emph{fusion}} \\
regress the color & 27.53 & .867 & .105 & -0.19 \\
no correction & 27.46 & .869 & .107 & -0.26 \\
\multicolumn{5}{l}{\emph{input views}} \\
$\le$1 view (vs $\le$3) & 26.88 & .851 & .118 & -0.84 \\
$\le$4 views & 27.74 & .871 & .104 & +0.02 \\
\bottomrule
\end{tabular}

\end{minipage}\hfill
\begin{minipage}[t]{0.48\textwidth}  %
\caption{\textbf{Depth sampling alternatives.} As in \cref{tab:ablation_main}, changing only the depths at which the input views are sampled. $q_p$: the depth at the $p$-th percentile of the compositing weights (full model: $q_{10}, q_{37}, q_{63}, q_{90}$). $\mu$: the expected depth. Three to five quantiles perform best.}
\label{tab:distribution_main}
\vspace{-1.5mm}%
\centering
\footnotesize
\setlength{\tabcolsep}{3pt}
\begin{tabular}{lcccc}
\toprule
Variant & PSNR$\uparrow$ & SSIM$\uparrow$ & LPIPS$\downarrow$ & $\Delta$ \\
\midrule
full (4 quantiles) & 27.72 & .871 & .104 & -- \\
\midrule
\multicolumn{5}{l}{\emph{which depths (4 per view)}} \\
narrow band, $q_{40}\dots q_{60}$ & 27.40 & .863 & .107 & -0.32 \\
log-uniform, $d_{0.1}\dots d_{0.9}$ & 27.60 & .867 & .107 & -0.12 \\
fixed width around $\mu$ & 27.06 & .854 & .114 & -0.66 \\
\multicolumn{5}{l}{\emph{number of depths}} \\
1: $\mu$ & 26.92 & .850 & .117 & -0.80 \\
1: $q_{50}$ & 27.24 & .858 & .110 & -0.48 \\
2: $q_{10}, q_{90}$ & 27.48 & .864 & .109 & -0.24 \\
3: $q_{10}, q_{50}, q_{90}$ & 27.66 & .869 & .105 & -0.06 \\
5: $q_{10}, q_{30}, q_{50}, q_{70}, q_{90}$ & 27.73 & .871 & .104 & +0.01 \\
\bottomrule
\end{tabular}

\end{minipage}
\end{table*}

\noindent\textbf{High resolution.}
\label{sec:highres}
\method recovers 4K detail from compact feed-forward reconstructions without high-resolution retraining (\cref{tab:lgtm_main}).
With 4.3$\times$ fewer primitives (229k against LGTM's 983k), it surpasses LGTM in PSNR and LPIPS at both resolutions, by 0.16 and 0.43\,dB at 2K and 4K, with 18 and 15\,\% lower LPIPS.
Among the enhancers that receive the same render and photos, \method has the best PSNR and LPIPS at both resolutions: its PSNR is 0.82\,dB above that of NeRFLiX at 2K and 0.74\,dB above that of IBGS at 4K, the strongest of them.
MaRINeR, Difix and GeoQuery exceed the memory of an 80\,GB H100 at the target size (MaRINeR at 2K and 4K, the diffusion models at 4K); at 2K, Difix lowers PSNR relative to the render and GeoQuery barely changes it.
These results show that image-space enhancement can recover high-resolution detail while keeping a compact Gaussian reconstruction and a checkpoint trained at $256{\times}256$.

\subsection{Qualitative evaluation}
\label{sec:qualitative}
\Cref{fig:qual_ds} shows that \method recovers fine detail, such as the characters on a banner, that the other enhancers blur or distort, while generative enhancers can invent content, such as Difix's cabinet beside the register.
\method fuses only colors sampled from the input views and the render, and its full-target PSNR is about 1.5\,dB above the best other enhancer in both examples.

\subsection{Ablations}
\label{sec:ablation}
All ablations retrain \method with one change and test it on TokenGS, DL3DV-140, 6 input views.

\noindent\textbf{Components.}
Appearance-conditioned weighting has the largest effect (\cref{tab:ablation_main}): predicting the weights from geometry cues alone costs 1.23\,dB, and shuffling the sampled colors across candidates costs 0.85\,dB.
Both variants change only what the weight network sees and still fuse the original sampled colors, so the weights depend on comparing the sampled colors.
Restricting sampling to one input view costs 0.84\,dB, while a fourth view gives a negligible improvement.
Regressing the color instead of copying it and removing the bounded correction cost 0.19 and 0.26\,dB, and removing visibility from both view selection and fusion costs 0.15\,dB.

\begin{figure}[t]
  \centering
  \includegraphics[width=\linewidth]{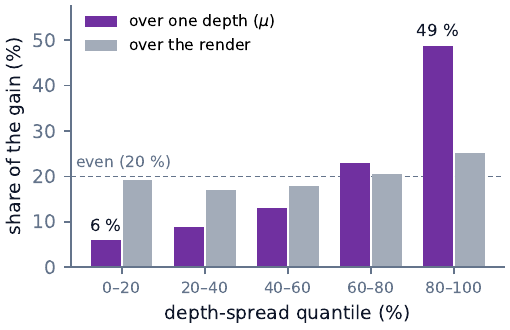}
  \caption{\textbf{Where the depth candidates help.}
  Share of \method's squared-error reduction per quintile of the depth spread $\log(d_{0.9}/d_{0.1})$ (TokenGS, DL3DV-140, 6 views), from concentrated (0--20\,\%) to spread (80--100\,\%) compositing weights.
  Purple: over one depth at $\mu$. Gray: over the render. Dashed: an even split. The widest-spread fifth holds half of the gain over one depth, while the gain over the render is spread more evenly.}
  \label{fig:supp_spread_share}
\end{figure}

\noindent\textbf{Depth sampling.}
\Cref{tab:distribution_main} isolates the effect of depth sampling.
Sampling at the expected depth $\mu$, as in depth-guided reprojection, or at the median reduces PSNR by 0.80 and 0.48\,dB, respectively.
The sampling range must follow the distribution: a narrow quantile band costs 0.32\,dB and fixed-width sampling around $\mu$ costs 0.66\,dB, whereas log-uniform sampling between $d_{0.1}$ and $d_{0.9}$ recovers most of the performance, and quantile sampling adds a further 0.12\,dB.
The gains concentrate where the distribution is wide: the 20\,\% of pixels with the widest distributions account for 49\,\% of the squared-error reduction over sampling at $\mu$ (\cref{fig:supp_spread_share}).
Applying an IBGS-style depth-consistency gate~\cite{nguyen2025ibgs} to sampling at $\mu$ further reduces PSNR by 0.87\,dB, a total of 1.67\,dB ($\tau=0.01$, the relative depth-disagreement tolerance; \cref{sec:supp_ablation_gate}).

\subsection{Limitations}
\label{sec:limitations}
\method can recover only details visible in the input views.
Regions without valid candidates remain close to the render, and gains decrease for targets far from the input views, particularly with two views.
It also depends on the reconstruction's geometry and cameras: PSNR gains are generally smaller on AnySplat, which uses predicted cameras (\cref{tab:backbones}).%

\FloatBarrier   %
\section{Conclusion}
\label{sec:conclusion}
We presented \method, a plug-and-play enhancer that recovers source-image detail while keeping the feed-forward Gaussian reconstruction frozen. It retrieves source colors at multiple depths from the compositing-weight distribution and learns to fuse them with the render. Trained once, it transfers across backbones, datasets and input-view counts, and recovers detail at up to 4K without high-resolution training. These results show that frozen Gaussian reconstructions retain useful depth information beyond a single rendered depth, enabling source-image evidence to recover detail lost in their initial renders.

{
    \small
    \bibliographystyle{ieeenat_fullname}
    \bibliography{main}

@String(CVPR= {IEEE Conf. Comput. Vis. Pattern Recog.})

@String(ICCV= {Int. Conf. Comput. Vis.})

@String(ECCV= {Eur. Conf. Comput. Vis.})

@String(NIPS= {Adv. Neural Inform. Process. Syst.})

@String(TOG= {ACM Trans. Graph.})

@String(TIP  = {IEEE Trans. Image Process.})

@String(ICLR = {Int. Conf. Learn. Represent.})

@String(CVPR  = {CVPR})

@String(ICCV  = {ICCV})

@String(ECCV  = {ECCV})

@String(NIPS  = {NeurIPS})

@String(TOG   = {ACM TOG})

@String(TIP   = {IEEE TIP})

@String(ICLR  = {ICLR})

@inproceedings{itkin2026globalsplat,
  title     = {{GlobalSplat}: Efficient Feed-Forward {3D} {Gaussian} Splatting via Global Scene Tokens},
  author    = {Itkin, Roni and Issachar, Noam and Keypur, Yehonatan and Chen, Xingyu and Chen, Anpei and Benaim, Sagie},
  booktitle = ECCV,
  pages     = {171--189},
  year      = {2026},
  doi       = {10.1007/978-3-032-37595-7_10}
}

@inproceedings{wang2026volsplat,
  title     = {{VolSplat}: Rethinking Feed-Forward {3D} {Gaussian} Splatting with Voxel-Aligned Prediction},
  author    = {Wang, Weijie and Chen, Yeqing and Zhang, Zeyu and Liu, Hengyu and Wang, Haoxiao and Feng, Zhiyuan and Qin, Wenkang and Chen, Feng and Bian, Jia-Wang and Zhu, Zheng and Chen, Donny Y. and Zhuang, Bohan},
  booktitle = ECCV,
  year      = {2026}
}

@article{jiang2025anysplat,
  title   = {{AnySplat}: Feed-forward {3D} {Gaussian} Splatting from Unconstrained Views},
  author  = {Jiang, Lihan and Mao, Yucheng and Xu, Linning and Lu, Tao and Ren, Kerui and Jin, Yichen and Xu, Xudong and Yu, Mulin and Pang, Jiangmiao and Zhao, Feng and Lin, Dahua and Dai, Bo},
  journal = TOG,
  note    = {SIGGRAPH Asia},
  year    = {2025}
}

@inproceedings{ye2026yonosplat,
  title     = {{YoNoSplat}: You Only Need One Model for Feedforward {3D} {Gaussian} Splatting},
  author    = {Ye, Botao and Chen, Boqi and Xu, Haofei and Barath, Daniel and Pollefeys, Marc},
  booktitle = ICLR,
  year      = {2026}
}

@inproceedings{xu2026resplat,
  title     = {{ReSplat}: Learning Recurrent {Gaussian} Splatting},
  author    = {Xu, Haofei and Barath, Daniel and Geiger, Andreas and Pollefeys, Marc},
  booktitle = ECCV,
  year      = {2026}
}

@inproceedings{wang2025zpressor,
  title     = {{ZPressor}: Bottleneck-Aware Compression for Scalable Feed-Forward {3DGS}},
  author    = {Wang, Weijie and Chen, Donny Y. and Zhang, Zeyu and Shi, Duochao and Liu, Akide and Zhuang, Bohan},
  booktitle = NIPS,
  year      = {2025}
}

@article{zhou2018stereo,
  title   = {Stereo Magnification: Learning View Synthesis using Multiplane Images},
  author  = {Zhou, Tinghui and Tucker, Richard and Flynn, John and Fyffe, Graham and Snavely, Noah},
  journal = TOG,
  volume  = {37},
  number  = {4},
  year    = {2018}
}

@inproceedings{liu2021infinite,
  title     = {Infinite Nature: Perpetual View Generation of Natural Scenes From a Single Image},
  author    = {Liu, Andrew and Tucker, Richard and Jampani, Varun and Makadia, Ameesh and Snavely, Noah and Kanazawa, Angjoo},
  booktitle = ICCV,
  year      = {2021}
}

@inproceedings{ling2024dl3dv,
  title     = {{DL3DV-10K}: A Large-Scale Scene Dataset for Deep Learning-based {3D} Vision},
  author    = {Ling, Lu and Sheng, Yichen and Tu, Zhi and Zhao, Wentian and Xin, Cheng and Wan, Kun and Yu, Lantao and Guo, Qianyu and Yu, Zixun and Lu, Yawen and Li, Xuanmao and Sun, Xingpeng and Ashok, Rohan and Mukherjee, Aniruddha and Kang, Hao and Kong, Xiangrui and Hua, Gang and Zhang, Tianyi and Benes, Bedrich and Bera, Aniket},
  booktitle = CVPR,
  pages     = {22160--22169},
  year      = {2024}
}

@inproceedings{zhang2018lpips,
  title     = {The Unreasonable Effectiveness of Deep Features as a Perceptual Metric},
  author    = {Zhang, Richard and Isola, Phillip and Efros, Alexei A. and Shechtman, Eli and Wang, Oliver},
  booktitle = CVPR,
  year      = {2018}
}

@article{wang2004ssim,
  title   = {Image Quality Assessment: From Error Visibility to Structural Similarity},
  author  = {Wang, Zhou and Bovik, Alan C. and Sheikh, Hamid R. and Simoncelli, Eero P.},
  journal = TIP,
  volume  = {13},
  number  = {4},
  pages   = {600--612},
  year    = {2004}
}

@article{bako2017kernel,
  title={Kernel-Predicting Convolutional Networks for Denoising {Monte Carlo} Renderings},
  author={Bako, Steve and Vogels, Thijs and McWilliams, Brian and Meyer, Mark and Nov{\'a}k, Jan and Harvill, Alex and Sen, Pradeep and DeRose, Tony and Rousselle, Fabrice},
  journal=TOG,
  volume={36},
  number={4},
  pages={97:1--97:14},
  year={2017}
}

@inproceedings{mildenhall2018burst,
  title={Burst Denoising with Kernel Prediction Networks},
  author={Mildenhall, Ben and Barron, Jonathan T. and Chen, Jiawen and Sharlet, Dillon and Ng, Ren and Carroll, Robert},
  booktitle=CVPR,
  pages={2502--2510},
  year={2018}
}

@article{hedman2018deepblending,
  title   = {Deep Blending for Free-Viewpoint Image-Based Rendering},
  author  = {Hedman, Peter and Philip, Julien and Price, True and Frahm, Jan-Michael and Drettakis, George and Brostow, Gabriel},
  journal = TOG,
  volume  = {37},
  number  = {6},
  pages   = {1--15},
  year    = {2018}
}

@inproceedings{harrer2023inovis,
  title     = {Inovis: Instant Novel-View Synthesis},
  author    = {Harrer, Mathias and Franke, Linus and Fink, Laura and Stamminger, Marc and Weyrich, Tim},
  booktitle = {SIGGRAPH Asia},
  pages     = {1--12},
  year      = {2023}
}

@article{kerbl3dgs,
  title   = {{3D} {Gaussian} Splatting for Real-Time Radiance Field Rendering},
  author  = {Kerbl, Bernhard and Kopanas, Georgios and Leimk{\"u}hler, Thomas and Drettakis, George},
  journal = TOG,
  volume  = {42},
  number  = {4},
  year    = {2023}
}

@inproceedings{charatan2024pixelsplat,
  title     = {{pixelSplat}: {3D} {Gaussian} Splats from Image Pairs for Scalable Generalizable {3D} Reconstruction},
  author    = {Charatan, David and Li, Sizhe Lester and Tagliasacchi, Andrea and Sitzmann, Vincent},
  booktitle = CVPR,
  year      = {2024}
}

@inproceedings{chen2024mvsplat,
  title     = {{MVSplat}: Efficient {3D} {Gaussian} Splatting from Sparse Multi-View Images},
  author    = {Chen, Yuedong and Xu, Haofei and Zheng, Chuanxia and Zhuang, Bohan and Pollefeys, Marc and Geiger, Andreas and Cham, Tat-Jen and Cai, Jianfei},
  booktitle = ECCV,
  year      = {2024}
}

@inproceedings{xu2025depthsplat,
  title     = {{DepthSplat}: Connecting {Gaussian} Splatting and Depth},
  author    = {Xu, Haofei and Peng, Songyou and Wang, Fangjinhua and Blum, Hermann and Barath, Daniel and Geiger, Andreas and Pollefeys, Marc},
  booktitle = CVPR,
  year      = {2025}
}

@inproceedings{buehler2001ulr,
  title     = {Unstructured Lumigraph Rendering},
  author    = {Buehler, Chris and Bosse, Michael and McMillan, Leonard and Gortler, Steven and Cohen, Michael},
  booktitle = {SIGGRAPH},
  pages     = {425--432},
  doi       = {10.1145/383259.383309},
  year      = {2001}
}

@inproceedings{riegler2020fvs,
  title     = {Free View Synthesis},
  author    = {Riegler, Gernot and Koltun, Vladlen},
  booktitle = ECCV,
  year      = {2020}
}

@inproceedings{riegler2021svs,
  title     = {Stable View Synthesis},
  author    = {Riegler, Gernot and Koltun, Vladlen},
  booktitle = CVPR,
  year      = {2021}
}

@inproceedings{wang2021ibrnet,
  title     = {{IBRNet}: Learning Multi-View Image-Based Rendering},
  author    = {Wang, Qianqian and Wang, Zhicheng and Genova, Kyle and Srinivasan, Pratul P. and Zhou, Howard and Barron, Jonathan T. and Martin-Brualla, Ricardo and Snavely, Noah and Funkhouser, Thomas},
  booktitle = CVPR,
  year      = {2021}
}

@inproceedings{nguyen2025ibgs,
  title     = {{IBGS}: Image-Based {Gaussian} Splatting},
  author    = {Nguyen, Hoang Chuong and Mao, Wei and Alvarez, Jose M. and Liu, Miaomiao},
  booktitle = NIPS,
  year      = {2025}
}

@inproceedings{tang2025hisplat,
  title     = {{HiSplat}: Hierarchical {3D} {Gaussian} Splatting for Generalizable Sparse-View Reconstruction},
  author    = {Tang, Shengji and Ye, Weicai and Ye, Peng and Lin, Weihao and Zhou, Yang and Chen, Tao and Ouyang, Wanli},
  booktitle = ICLR,
  year      = {2025}
}

@inproceedings{lim2026gada,
  title     = {{GADA}: Geometry-Aware Deformable Aggregation for Image-Based {Gaussian} Splatting},
  author    = {Lim, Siwoo and Yoon, Sunjae and Koo, Gwanhyeong and Yoo, Chang D.},
  booktitle = {ICML},
  series    = {PMLR},
  volume    = {306},
  pages     = {74053--74069},
  year      = {2026}
}

@inproceedings{wu2025difix3d,
  title     = {{Difix3D+}: Improving {3D} Reconstructions with Single-Step Diffusion Models},
  author    = {Wu, Jay Zhangjie and Zhang, Yuxuan and Turki, Haithem and Ren, Xuanchi and Gao, Jun and Shou, Mike Zheng and Fidler, Sanja and Gojcic, Zan and Ling, Huan},
  booktitle = CVPR,
  year      = {2025}
}

@inproceedings{zhou2023nerflix,
  title     = {{NeRFLiX}: High-Quality Neural View Synthesis by Learning a Degradation-Driven Inter-Viewpoint {MiXer}},
  author    = {Zhou, Kun and Li, Wenbo and Wang, Yi and Hu, Tao and Jiang, Nianjuan and Han, Xiaoguang and Lu, Jiangbo},
  booktitle = CVPR,
  pages     = {12363--12374},
  year      = {2023}
}

@inproceedings{cao2026geoquery,
  title     = {{GeoQuery}: Geometry-Query Diffusion for Sparse-View Reconstruction},
  author    = {Cao, Xiao and Li, Yuze and Zhang, Youmin and Song, Jiayu and Yan, Cheng and Li, Wen and Duan, Lixin},
  booktitle = {SIGGRAPH},
  year      = {2026}
}

@inproceedings{bosiger2024mariner,
  title     = {{MaRINeR}: Enhancing Novel Views by Matching Rendered Images with Nearby References},
  author    = {B{\"o}siger, Lukas and Dusmanu, Mihai and Pollefeys, Marc and Bauer, Zuria},
  booktitle = ECCV,
  pages     = {76--94},
  year      = {2024},
  doi       = {10.1007/978-3-031-72673-6_5}
}

@inproceedings{debevec1996facade,
  title     = {Modeling and Rendering Architecture from Photographs: A Hybrid Geometry- and Image-Based Approach},
  author    = {Debevec, Paul E. and Taylor, Camillo J. and Malik, Jitendra},
  booktitle = {SIGGRAPH},
  pages     = {11--20},
  doi       = {10.1145/237170.237191},
  year      = {1996}
}

@book{kang2006ibr,
  title     = {Image-Based Rendering},
  author    = {Kang, Sing Bing and Li, Yin and Tong, Xin and Shum, Heung-Yeung},
  publisher = {Now Publishers},
  series    = {Foundations and Trends in Computer Graphics and Vision},
  year      = {2006}
}

@inproceedings{cao2022fwd,
  title     = {{FWD}: Real-time Novel View Synthesis with Forward Warping and Depth},
  author    = {Cao, Ang and Rockwell, Chris and Johnson, Justin},
  booktitle = CVPR,
  pages     = {15692--15703},
  year      = {2022}
}

@inproceedings{ren2026tokengs,
  title     = {{TokenGS}: Decoupling {3D} {Gaussian} Prediction from Pixels with Learnable Tokens},
  author    = {Ren, Jiawei and Tyszkiewicz, Michal Jan and Huang, Jiahui and Gojcic, Zan},
  booktitle = {CVPR},
  year      = {2026}
}

@inproceedings{mildenhall2020nerf,
  title     = {{NeRF}: Representing Scenes as Neural Radiance Fields for View Synthesis},
  author    = {Mildenhall, Ben and Srinivasan, Pratul P. and Tancik, Matthew and Barron, Jonathan T. and Ramamoorthi, Ravi and Ng, Ren},
  booktitle = ECCV,
  year      = {2020}
}

@inproceedings{varma2023gnt,
  title     = {Is Attention All That {NeRF} Needs?},
  author    = {T, Mukund Varma and Wang, Peihao and Chen, Xuxi and Chen, Tianlong and Venugopalan, Subhashini and Wang, Zhangyang},
  booktitle = ICLR,
  year      = {2023}
}

@inproceedings{suhail2022gpnr,
  title     = {Generalizable Patch-Based Neural Rendering},
  author    = {Suhail, Mohammed and Esteves, Carlos and Sigal, Leonid and Makadia, Ameesh},
  booktitle = ECCV,
  year      = {2022}
}

@inproceedings{lin2022enerf,
  title     = {Efficient Neural Radiance Fields for Interactive Free-viewpoint Video},
  author    = {Lin, Haotong and Peng, Sida and Xu, Zhen and Yan, Yunzhi and Shuai, Qing and Bao, Hujun and Zhou, Xiaowei},
  booktitle = {SIGGRAPH Asia},
  doi       = {10.1145/3550469.3555376},
  year      = {2022}
}

@inproceedings{liu2024gsenhancer,
  title     = {{3DGS-Enhancer}: Enhancing Unbounded {3D} {Gaussian} Splatting with View-consistent {2D} Diffusion Priors},
  author    = {Liu, Xi and Zhou, Chaoyi and Huang, Siyu},
  booktitle = NIPS,
  year      = {2024}
}

@inproceedings{chao2025texturedgaussians,
  title     = {Textured {Gaussians} for Enhanced {3D} Scene Appearance Modeling},
  author    = {Chao, Brian and Tseng, Hung-Yu and Porzi, Lorenzo and Gao, Chen and Li, Tuotuo and Li, Qinbo and Saraf, Ayush and Huang, Jia-Bin and Kopf, Johannes and Wetzstein, Gordon and Kim, Changil},
  booktitle = CVPR,
  year      = {2025}
}

@inproceedings{rong2025gstex,
  title     = {{GStex}: Per-Primitive Texturing of {2D} {Gaussian} Splatting for Decoupled Appearance and Geometry Modeling},
  author    = {Rong, Victor and Chen, Jingxiang and Bahmani, Sherwin and Kutulakos, Kiriakos N. and Lindell, David B.},
  booktitle = {WACV},
  year      = {2025}
}

@inproceedings{lao2026lgtm,
  title     = {Less {Gaussians}, Texture More: {4K} Feed-Forward Textured Splatting},
  author    = {Lao, Yixing and Bai, Xuyang and Wu, Xiaoyang and Yan, Nuoyuan and Luo, Zixin and Fang, Tian and Nahmias, Jean-Daniel and Tsin, Yanghai and Li, Shiwei and Zhao, Hengshuang},
  booktitle = {ICLR},
  year      = {2026}
}

@inproceedings{chen2024g3r,
  title     = {{G3R}: Gradient Guided Generalizable Reconstruction},
  author    = {Chen, Yun and Wang, Jingkang and Yang, Ze and Manivasagam, Sivabalan and Urtasun, Raquel},
  booktitle = ECCV,
  year      = {2024}
}

@article{pearl2026learn2splat,
  title   = {{Learn2Splat}: Extending the Horizon of Learned {3DGS} Optimization},
  author  = {Pearl, Naama and Esposito, Stefano and Xu, Haofei and Peleg, Amit and Gscho{\ss}mann, Patricia and Porzi, Lorenzo and Kontschieder, Peter and Pons-Moll, Gerard and Geiger, Andreas},
  journal = {arXiv preprint arXiv:2605.15760},
  year    = {2026}
}

@article{park2026deltasplat,
  title   = {{DeltaSplat}: Iterative {Gaussian} Refinement for Pose-Free Feed-Forward {3D} {Gaussian} Splatting},
  author  = {Park, Chanung and Song, Seunghyeon and Lee, Joo Chan and Park, Eunbyung and Ko, Jong Hwan},
  journal = {arXiv preprint arXiv:2610.09853},
  year    = {2026}
}

@inproceedings{flynn2016deepstereo,
  title     = {{DeepStereo}: Learning to Predict New Views From the World's Imagery},
  author    = {Flynn, John and Neulander, Ivan and Philbin, James and Snavely, Noah},
  booktitle = CVPR,
  year      = {2016}
}

@inproceedings{yu2024mipsplatting,
  title     = {{Mip-Splatting}: Alias-free {3D} {Gaussian} Splatting},
  author    = {Yu, Zehao and Chen, Anpei and Huang, Binbin and Sattler, Torsten and Geiger, Andreas},
  booktitle = {CVPR},
  year      = {2024}
}

@inproceedings{ye2025noposplat,
  title     = {No Pose, No Problem: Surprisingly Simple {3D} {Gaussian} Splats from Sparse Unposed Images},
  author    = {Ye, Botao and Liu, Sifei and Xu, Haofei and Li, Xueting and Pollefeys, Marc and Yang, Ming-Hsuan and Peng, Songyou},
  booktitle = {ICLR},
  year      = {2025}
}

@inproceedings{flowr,
  title   = {{FlowR}: Flowing from Sparse to Dense {3D} Reconstructions},
  author  = {Fischer, Tobias and Rota Bul{\`o}, Samuel and Yang, Yung-Hsu and Keetha, Nikhil and Porzi, Lorenzo and M{\"u}ller, Norman and Schwarz, Katja and Luiten, Jonathon and Pollefeys, Marc and Kontschieder, Peter},
  booktitle = ICCV,
  pages   = {27702--27712},
  year    = {2025}
}

@inproceedings{gsfixer,
  title   = {{GSFixer}: Improving {3D} {Gaussian} Splatting with Reference-Guided Video Diffusion Priors},
  author  = {Yin, Xingyilang and Zhang, Qi and Chang, Jiahao and Feng, Ying and Fan, Qingnan and Yang, Xi and Pun, Chi-Man and Zhang, Huaqi and Cun, Xiaodong},
  booktitle = {ICML},
  year    = {2026}
}

@inproceedings{artifixer,
  title   = {{ArtiFixer}: Enhancing and Extending {3D} Reconstruction with Auto-Regressive Diffusion Models},
  author  = {de Lutio, Riccardo and Fischer, Tobias and Chang, Yen-Yu and Zhang, Yuxuan and Wu, Jay Zhangjie and Ren, Xuanchi and Shen, Tianchang and Tothova, Katarina and Gojcic, Zan and Turki, Haithem},
  booktitle = {SIGGRAPH},
  doi     = {10.1145/3799902.3811060},
  year    = {2026}
}

@inproceedings{yoon2024gmt,
  title     = {{GMT}: Enhancing Generalizable Neural Rendering via Geometry-Driven Multi-Reference Texture Transfer},
  author    = {Yoon, Youngho and Jang, Hyun-Kurl and Yoon, Kuk-Jin},
  booktitle = ECCV,
  year      = {2024}
}

@inproceedings{catleychandar2024roguenerf,
  title     = {{RoGUENeRF}: A Robust Geometry-Consistent Universal Enhancer for {NeRF}},
  author    = {Catley-Chandar, Sibi and Shaw, Richard and Slabaugh, Gregory and P{\'e}rez-Pellitero, Eduardo},
  booktitle = ECCV,
  year      = {2024}
}

@article{mildenhall2019llff,
  title   = {Local Light Field Fusion: Practical View Synthesis with Prescriptive Sampling Guidelines},
  author  = {Mildenhall, Ben and Srinivasan, Pratul P. and Ortiz-Cayon, Rodrigo and Kalantari, Nima Khademi and Ramamoorthi, Ravi and Ng, Ren and Kar, Abhishek},
  journal = TOG,
  volume  = {38},
  number  = {4},
  year    = {2019}
}
}

\clearpage
\onecolumn
\renewcommand{\suppcolw}{0.62\linewidth}
\let\supporiginaltable\table
\let\suppendoriginaltable\endtable
\renewenvironment{table}[1][]{\supporiginaltable[!htbp]}{\suppendoriginaltable}
\renewenvironment{table*}[1][]{\supporiginaltable[!htbp]}{\suppendoriginaltable}
\renewcommand{\topfraction}{0.95}\renewcommand{\textfraction}{0.05}\renewcommand{\floatpagefraction}{0.85}\renewcommand{\dbltopfraction}{0.95}\renewcommand{\dblfloatpagefraction}{0.85}\setcounter{topnumber}{4}\setcounter{totalnumber}{6}
\appendix
\setcounter{table}{0}\setcounter{figure}{0}\setcounter{equation}{0}
\renewcommand{\thesection}{\Alph{section}}
\renewcommand{\thetable}{S\arabic{table}}\renewcommand{\theHtable}{S\arabic{table}}
\renewcommand{\thefigure}{S\arabic{figure}}\renewcommand{\theHfigure}{S\arabic{figure}}
\renewcommand{\theequation}{S\arabic{equation}}\renewcommand{\theHequation}{S\arabic{equation}}
\providecommand{\tc}{\textcolor{red}{--}}
\providecommand{\mk}[1]{\textsuperscript{#1}}
\providecommand{\psl}{\tc\,/\,\tc\,/\,\tc}
\providecommand{\dpsl}{$\pm$\tc\,/\,$\pm$\tc\,/\,$\pm$\tc}
\providecommand{\rankbox}[2]{{\setlength{\fboxsep}{0.8pt}\colorbox{#1}{#2}}}
\providecommand{\first}[1]{\rankbox{red!30}{#1}}
\providecommand{\second}[1]{\rankbox{orange!30}{#1}}
\providecommand{\third}[1]{\rankbox{yellow!40}{#1}}
\clearpage

\section*{Appendix}
This appendix extends the experiments of \cref{sec:experiments} and provides the details needed to reproduce the method and comparisons.
\Cref{sec:supp_quant} evaluates enhancement across additional backbones, datasets and input-view settings, compares related novel-view synthesis baselines, and reports computational cost.
\Cref{sec:supp_qual} presents qualitative comparisons, including at 4K, with failure cases in \cref{sec:supp_limitations}.
\Cref{sec:supp_ablations} extends the ablations of \cref{sec:ablation} to visibility and fusion components.
\Cref{sec:supp_details} provides the data, baseline protocols, architecture, training recipe and retrieval conventions needed to reproduce the experiments.
\section{Extended quantitative results}
\label{sec:supp_quant}
\subsection{Comparison with other enhancers}
\label{sec:supp_enhancers}
\label{sec:supp_results}
\begin{table*}[!tbp]
\caption{\textbf{Enhancer comparisons across backbones.} DL3DV-140~\cite{ling2024dl3dv}, 2--24 input views. \method and the \S\ baselines are trained on TokenGS~\cite{ren2026tokengs} renders (first block) and applied without retraining to ReSplat~\cite{xu2026resplat} before and after refinement, YoNoSplat and AnySplat. The gray row reports input spacing; cameras and view indices follow \mainref{tab:backbones,sec:setup}. P\,/\,S\,/\,L: PSNR$\uparrow$\,/\,SSIM$\uparrow$\,/\,LPIPS$\downarrow$. Per reconstruction setting, metric, and view count, \textbf{best} and \underline{second-best} among the enhancers, ULR excluded (ties share it). \ddag: official weights; $\diamond$: training data include some DL3DV-140 test scenes. Baseline inputs and protocols: \cref{tab:attributes,sec:supp_baselines}.}
\label{tab:backbones_enh}
\label{tab:main_tokengs}%
\centering
\footnotesize
\begin{tabular*}{\linewidth}{@{\extracolsep{\fill}}l*{5}{r@{\,/\,}r@{\,/\,}r}@{}}
\toprule
Method & \multicolumn{3}{c}{2 views} & \multicolumn{3}{c}{4 views} & \multicolumn{3}{c}{6 views} & \multicolumn{3}{c}{12 views} & \multicolumn{3}{c}{24 views} \\
 & P$\uparrow$ & S$\uparrow$ & L$\downarrow$ & P$\uparrow$ & S$\uparrow$ & L$\downarrow$ & P$\uparrow$ & S$\uparrow$ & L$\downarrow$ & P$\uparrow$ & S$\uparrow$ & L$\downarrow$ & P$\uparrow$ & S$\uparrow$ & L$\downarrow$ \\
\multicolumn{1}{@{}l}{{\scriptsize\color{gray} input spacing (frames)}} & \multicolumn{3}{c}{{\scriptsize\color{gray} 47.8}} & \multicolumn{3}{c}{{\scriptsize\color{gray} 16.0}} & \multicolumn{3}{c}{{\scriptsize\color{gray} 9.6}} & \multicolumn{3}{c}{{\scriptsize\color{gray} 8.8}} & \multicolumn{3}{c}{{\scriptsize\color{gray} 6.4}} \\
\midrule
\multicolumn{16}{@{}l}{\textbf{TokenGS} {\small(training backbone; GT cameras, $448{\times}256$)}} \\
\midrule
Render & 19.89 & .624 & .429 & 22.78 & .731 & .331 & 23.69 & .759 & .310 & 21.65 & .676 & .392 & 20.58 & .632 & .435 \\
ULR~\cite{buehler2001ulr} & 19.73 & .598 & .395 & 23.16 & .732 & .272 & 24.73 & .784 & .227 & 23.14 & .725 & .278 & 23.37 & .733 & .267 \\
Difix~\cite{wu2025difix3d}\mk{\ddag$\diamond$} & 19.05 & .592 & .311 & 22.42 & .732 & .203 & 23.68 & .773 & .172 & 21.79 & .691 & .223 & 20.91 & .650 & .245 \\
GeoQuery~\cite{cao2026geoquery}\mk{\ddag$\diamond$} & 19.64 & .616 & .347 & 22.98 & .744 & .244 & 24.19 & .781 & .215 & 22.58 & .717 & .244 & 21.99 & .694 & .250 \\
NeRFLiX~\cite{zhou2023nerflix}\mk{\S} & \underline{20.46} & \textbf{.653} & .403 & \underline{24.71} & \underline{.798} & .239 & \underline{26.70} & \underline{.849} & .184 & \underline{25.44} & \underline{.811} & .223 & \underline{25.84} & \underline{.817} & .215 \\
MaRINeR~\cite{bosiger2024mariner}\mk{\S} & 20.15 & .619 & \underline{.291} & 23.73 & .759 & \underline{.174} & 25.11 & .803 & \underline{.138} & 22.93 & .719 & .205 & 21.92 & .679 & .233 \\
IBGS~\cite{nguyen2025ibgs}\mk{\S} & 20.27 & .625 & .322 & 24.30 & .777 & .190 & 26.24 & .833 & .144 & 25.20 & .798 & \underline{.173} & 25.65 & .808 & \underline{.165} \\
\textbf{\method{} (Ours)} & \textbf{20.55} & \underline{.639} & \textbf{.283} & \textbf{25.30} & \textbf{.812} & \textbf{.147} & \textbf{27.72} & \textbf{.871} & \textbf{.104} & \textbf{27.06} & \textbf{.850} & \textbf{.122} & \textbf{27.96} & \textbf{.865} & \textbf{.111} \\
\midrule
\multicolumn{16}{@{}l}{\textbf{ReSplat, initial} {\small(GT cameras, $448{\times}256$)}} \\
\midrule
Render & 18.66 & .584 & .397 & 23.81 & .784 & .212 & 25.71 & .838 & .165 & 24.56 & .811 & .184 & 23.65 & .800 & .194 \\
ULR~\cite{buehler2001ulr} & 18.66 & .563 & .404 & 23.85 & .769 & .233 & 25.90 & .831 & .185 & 25.42 & .822 & .190 & 26.12 & .843 & .175 \\
Difix~\cite{wu2025difix3d}\mk{\ddag$\diamond$} & 18.52 & .572 & .326 & 23.84 & .789 & .167 & 25.74 & .844 & .133 & 24.97 & .826 & .141 & 24.85 & .829 & .137 \\
GeoQuery~\cite{cao2026geoquery}\mk{\ddag$\diamond$} & 18.84 & .589 & .348 & 24.11 & .794 & .181 & 26.01 & .846 & .143 & 25.13 & .825 & .157 & 24.75 & .825 & .156 \\
NeRFLiX~\cite{zhou2023nerflix}\mk{\S} & \underline{19.30} & \textbf{.616} & .404 & \underline{25.26} & \underline{.823} & .195 & \underline{27.67} & \underline{.878} & .142 & \underline{27.20} & \underline{.868} & .150 & \underline{27.96} & \underline{.884} & .136 \\
MaRINeR~\cite{bosiger2024mariner}\mk{\S} & 19.09 & .590 & \underline{.312} & 24.56 & .801 & \underline{.143} & 26.61 & .856 & \underline{.105} & 25.72 & .836 & \underline{.112} & 25.36 & .837 & \underline{.108} \\
IBGS~\cite{nguyen2025ibgs}\mk{\S} & 18.89 & .567 & .378 & 24.21 & .779 & .204 & 26.58 & .848 & .142 & 26.59 & .852 & .128 & 27.44 & .875 & .110 \\
\textbf{\method{} (Ours)} & \textbf{19.64} & \underline{.604} & \textbf{.308} & \textbf{25.90} & \textbf{.836} & \textbf{.128} & \textbf{28.49} & \textbf{.893} & \textbf{.088} & \textbf{28.10} & \textbf{.887} & \textbf{.090} & \textbf{29.41} & \textbf{.907} & \textbf{.077} \\
\midrule
\multicolumn{16}{@{}l}{\textbf{ReSplat, refined (4 iterations)} {\small(GT cameras, $448{\times}256$)}} \\
\midrule
Render & 18.69 & .584 & .399 & 23.95 & .782 & .212 & 25.75 & .834 & .165 & 25.70 & .832 & .164 & 25.34 & .832 & .166 \\
ULR~\cite{buehler2001ulr} & 18.65 & .558 & .413 & 23.76 & .764 & .237 & 25.73 & .825 & .190 & 25.44 & .818 & .193 & 26.34 & .845 & .173 \\
Difix~\cite{wu2025difix3d}\mk{\ddag$\diamond$} & 18.56 & .573 & \underline{.326} & 23.84 & .787 & .167 & 25.67 & .841 & .134 & 25.58 & .838 & .135 & 25.93 & .849 & .128 \\
GeoQuery~\cite{cao2026geoquery}\mk{\ddag$\diamond$} & 18.88 & .588 & .349 & 24.19 & .793 & .180 & 26.01 & .844 & .142 & 25.88 & .840 & .145 & 26.05 & .848 & .138 \\
NeRFLiX~\cite{zhou2023nerflix}\mk{\S} & \underline{19.34} & \textbf{.613} & .416 & \underline{25.27} & \underline{.820} & .198 & \underline{27.61} & \underline{.875} & .144 & \underline{27.53} & \underline{.872} & .145 & \underline{28.59} & \underline{.892} & .126 \\
MaRINeR~\cite{bosiger2024mariner}\mk{\S} & 19.12 & .589 & \textbf{.314} & 24.63 & .800 & \underline{.144} & 26.63 & .855 & \underline{.105} & 26.45 & .849 & \underline{.105} & 26.74 & .861 & \underline{.097} \\
IBGS~\cite{nguyen2025ibgs}\mk{\S} & 18.83 & .563 & .381 & 24.17 & .776 & .205 & 26.53 & .845 & .144 & 27.00 & .857 & .124 & 28.03 & .881 & .106 \\
\textbf{\method{} (Ours)} & \textbf{19.63} & \underline{.600} & \textbf{.314} & \textbf{25.92} & \textbf{.835} & \textbf{.129} & \textbf{28.51} & \textbf{.892} & \textbf{.089} & \textbf{28.36} & \textbf{.891} & \textbf{.087} & \textbf{29.75} & \textbf{.912} & \textbf{.074} \\
\midrule
\multicolumn{16}{@{}l}{\textbf{YoNoSplat} {\small(GT cameras, $224^2$)}} \\
\midrule
Render & 19.57 & .585 & .318 & 23.43 & .768 & .174 & 24.65 & .814 & .141 & 23.19 & .768 & .180 & 22.65 & .758 & .193 \\
ULR~\cite{buehler2001ulr} & 19.17 & .544 & .362 & 22.98 & .720 & .233 & 24.45 & .775 & .196 & 23.15 & .730 & .240 & 23.89 & .754 & .228 \\
Difix~\cite{wu2025difix3d}\mk{\ddag$\diamond$} & 19.31 & .582 & .287 & 23.60 & .780 & .152 & 25.09 & .830 & .122 & 24.23 & .803 & .136 & 24.27 & .809 & .133 \\
GeoQuery~\cite{cao2026geoquery}\mk{\ddag$\diamond$} & 19.62 & .591 & .301 & 23.80 & .781 & .162 & 25.18 & .828 & .131 & 24.13 & .796 & .151 & 23.98 & .799 & .149 \\
NeRFLiX~\cite{zhou2023nerflix}\mk{\S} & \underline{20.14} & \underline{.610} & .370 & 24.76 & .794 & .206 & 26.67 & .847 & .158 & 25.66 & .815 & .191 & 26.43 & .832 & .178 \\
MaRINeR~\cite{bosiger2024mariner}\mk{\S} & 19.78 & .584 & \underline{.279} & 23.93 & .773 & \underline{.141} & 25.40 & .824 & .107 & 24.24 & .788 & .126 & 24.14 & .790 & .123 \\
IBGS~\cite{nguyen2025ibgs}\mk{\S} & 20.07 & .585 & .297 & \underline{24.93} & \underline{.798} & .144 & \underline{26.95} & \underline{.857} & \underline{.105} & \underline{26.33} & \underline{.840} & \underline{.118} & \underline{27.27} & \underline{.861} & \underline{.108} \\
\textbf{\method{} (Ours)} & \textbf{20.55} & \textbf{.615} & \textbf{.270} & \textbf{25.87} & \textbf{.830} & \textbf{.120} & \textbf{28.21} & \textbf{.886} & \textbf{.084} & \textbf{27.74} & \textbf{.872} & \textbf{.093} & \textbf{29.00} & \textbf{.893} & \textbf{.080} \\
\midrule
\multicolumn{16}{@{}l}{\textbf{AnySplat} {\small(predicted cameras, $448^2$)}} \\
\midrule
Render & 15.80 & .484 & .440 & 19.74 & .632 & .295 & 21.57 & .696 & .245 & 21.59 & .706 & .263 & 21.52 & .701 & .273 \\
ULR~\cite{buehler2001ulr} & 15.96 & .487 & .449 & 20.11 & .635 & .317 & 22.27 & .708 & .261 & 23.10 & .734 & .273 & 23.85 & .752 & .259 \\
Difix~\cite{wu2025difix3d}\mk{\ddag$\diamond$} & 15.94 & .490 & .409 & 19.93 & .637 & .269 & 21.81 & .702 & .221 & 22.22 & .722 & .219 & 22.38 & .722 & .216 \\
GeoQuery~\cite{cao2026geoquery}\mk{\ddag$\diamond$} & 15.99 & .495 & .415 & 20.06 & .644 & .270 & 22.01 & .709 & .220 & 22.42 & .729 & .220 & 22.65 & .731 & .217 \\
NeRFLiX~\cite{zhou2023nerflix}\mk{\S} & 15.95 & \textbf{.516} & .428 & 20.33 & \textbf{.668} & .275 & \underline{22.66} & \textbf{.741} & .217 & 24.17 & \textbf{.790} & .211 & 25.12 & \textbf{.809} & .198 \\
MaRINeR~\cite{bosiger2024mariner}\mk{\S} & \underline{16.29} & \underline{.508} & \textbf{.399} & 20.25 & .650 & \underline{.254} & 22.20 & .716 & .201 & 22.54 & .735 & .202 & 22.64 & .735 & .198 \\
IBGS~\cite{nguyen2025ibgs}\mk{\S} & 16.10 & .499 & .418 & \underline{20.37} & .652 & .261 & \underline{22.66} & .727 & \underline{.200} & \underline{24.18} & .776 & \underline{.184} & \underline{25.21} & .796 & \underline{.167} \\
\textbf{\method{} (Ours)} & \textbf{16.62} & \underline{.508} & \underline{.405} & \textbf{20.79} & \underline{.660} & \textbf{.247} & \textbf{23.03} & \underline{.735} & \textbf{.187} & \textbf{24.72} & \underline{.788} & \textbf{.168} & \textbf{25.68} & \underline{.807} & \textbf{.150} \\
\bottomrule
\end{tabular*}
\end{table*}%
\Cref{tab:backbones_enh} extends \mainref{tab:main,tab:backbones} to all enhancers in five reconstruction settings with 2--24 input views. \method and the retrained baselines are trained on TokenGS and applied without retraining to ReSplat before and after refinement, YoNoSplat and AnySplat. \method leads PSNR in all 25 settings, by 0.09--2.12\,dB over the next enhancer, and has the best or tied-best LPIPS in all but one (AnySplat, two views, where MaRINeR leads). NeRFLiX has higher SSIM on AnySplat and at two views on TokenGS and ReSplat, by at most .014.
\subsection{Additional datasets and settings}
\label{sec:supp_datasets}

\paragraph{Effect of input-view overlap.}
To quantify how enhancement gains vary with the overlap between the two input views, we use NoPoSplat's RealEstate10K evaluation index~\cite{ye2025noposplat}. The index groups input-view pairs by their geometric overlap and samples three target frames between the input frames. We retain its published small-, medium- and large-overlap groups and exclude targets that coincide with an input frame.

\Cref{tab:re10k_overlap} evaluates DepthSplat, comparing each enhanced image with its backbone render. Checkpoint, image-resolution and camera conventions are given in \cref{sec:supp_re10k_protocol}. \method improves every metric in every group. Its PSNR gain increases with input-view overlap, from 0.56 to 1.01\,dB. Enhancement remains beneficial even for small-overlap pairs, while the larger gains occur when the input views share more scene content.
\begin{table*}[t]
\caption{\textbf{Enhancement gains by input-view overlap.} DepthSplat at $256{\times}256$ on RealEstate10K, NoPoSplat's evaluation index~\cite{ye2025noposplat}: 5{,}601 input-view pairs in its published small-, medium- and large-overlap groups (1{,}403\,/\,2{,}568\,/\,1{,}630 pairs). Each pair has two input views and three indexed targets; targets that coincide with an input view are excluded (434 pairs have one). Checkpoint, image preparation and cameras: \cref{sec:supp_re10k_protocol}. Enhancement is compared with the DepthSplat render at the same crop and resolution. Render row: PSNR\,/\,SSIM\,/\,LPIPS; ``+'' row: its difference from that render ($\Delta$PSNR\,/\,$\Delta$SSIM\,/\,$\Delta$LPIPS).}
\label{tab:re10k_overlap}
\centering
\footnotesize
\setlength{\tabcolsep}{3pt}
\resizebox{\linewidth}{!}{\begin{tabular}{llcccc}
\toprule
Backbone & Method & Small overlap & Medium overlap & Large overlap & Average \\
 &  & {\scriptsize PSNR$\uparrow$\,/\,SSIM$\uparrow$\,/\,LPIPS$\downarrow$} & {\scriptsize PSNR$\uparrow$\,/\,SSIM$\uparrow$\,/\,LPIPS$\downarrow$} & {\scriptsize PSNR$\uparrow$\,/\,SSIM$\uparrow$\,/\,LPIPS$\downarrow$} & {\scriptsize PSNR$\uparrow$\,/\,SSIM$\uparrow$\,/\,LPIPS$\downarrow$} \\
\midrule
DepthSplat & Render & 22.52\,/\,.788\,/\,.200 & 25.11\,/\,.845\,/\,.150 & 28.07\,/\,.895\,/\,.108 & 25.32\,/\,.845\,/\,.150 \\
{\scriptsize $256{\times}256$} & + \textbf{\method} & \textbf{+0.56\,/\,+.003\,/\,$-$.006} & \textbf{+0.83\,/\,+.006\,/\,$-$.007} & \textbf{+1.01\,/\,+.007\,/\,$-$.007} & \textbf{+0.82\,/\,+.005\,/\,$-$.007} \\
\bottomrule
\end{tabular}}

\end{table*}

\paragraph{RealEstate10K and ACID across backbones.}
We test whether the same model trained on DL3DV TokenGS renders can enhance other datasets and backbones without fine-tuning. \Cref{tab:supp_datasets_backbones} extends \mainref{tab:datasets_main} to TokenGS and AnySplat alongside DepthSplat on RealEstate10K and ACID.
\method improves all three backbones over their renders on every metric on both datasets, showing that the enhancement gains persist beyond its training dataset and backbone.
\begin{table}[t]
\caption{\textbf{Generalization across datasets and backbones.} \mainref{tab:datasets_main} extended to TokenGS and AnySplat alongside DepthSplat. \method, trained on DL3DV TokenGS renders only, enhances RealEstate10K~\cite{zhou2018stereo} and ACID~\cite{liu2021infinite} renders without fine-tuning. Two input views (pixelSplat's index~\cite{charatan2024pixelsplat}). Image resolution is shown below each backbone. Checkpoints, image preparation and cameras: \cref{sec:supp_re10k_protocol}. Each enhancement is compared with its own render at the same crop and resolution. P\,/\,S\,/\,L: PSNR$\uparrow$\,/\,SSIM$\uparrow$\,/\,LPIPS$\downarrow$.}
\label{tab:supp_datasets_backbones}

\centering
\footnotesize
\setlength{\tabcolsep}{2pt}
\resizebox{\suppcolw}{!}{%
\begin{tabular}{llcc}
\toprule
Backbone & Method & RE10K & ACID \\
 & & {\scriptsize P\,/\,S\,/\,L} & {\scriptsize P\,/\,S\,/\,L} \\
\midrule
DepthSplat~\cite{xu2025depthsplat} & Render & 27.25\,/\,.885\,/\,.117 & 28.26\,/\,.844\,/\,.145 \\
{\scriptsize $256{\times}256$} & \textbf{\method{} (Ours)} & \textbf{28.17}\,/\,\textbf{.891}\,/\,\textbf{.111} & \textbf{29.44}\,/\,\textbf{.856}\,/\,\textbf{.129} \\
\midrule
TokenGS~\cite{ren2026tokengs} & Render & 25.42\,/\,.854\,/\,.206 & 27.72\,/\,.829\,/\,.255 \\
{\scriptsize $448{\times}256$} & \textbf{\method{} (Ours)} & \textbf{26.70}\,/\,\textbf{.872}\,/\,\textbf{.141} & \textbf{29.69}\,/\,\textbf{.859}\,/\,\textbf{.139} \\
\midrule
AnySplat~\cite{jiang2025anysplat} & Render & 23.27\,/\,.799\,/\,.224 & 25.36\,/\,.771\,/\,.240 \\
{\scriptsize $448{\times}448$} & \textbf{\method{} (Ours)} & \textbf{24.60}\,/\,\textbf{.818}\,/\,\textbf{.198} & \textbf{26.61}\,/\,\textbf{.791}\,/\,\textbf{.211} \\
\bottomrule
\end{tabular}}
\end{table}

\subsection{Comparison with related novel-view synthesis baselines}
\label{sec:supp_ibr}

We compare with IBRNet~\cite{wang2021ibrnet} and GNT~\cite{varma2023gnt}, which also aggregate source-view evidence along rays but synthesize images from scratch. \method instead retrieves source colors at a few quantiles of the compositing weights of a frozen 3DGS~\cite{kerbl3dgs} and fuses them with its render; training and evaluation details are given in \cref{sec:supp_baselines}.

\Cref{tab:supp_nvs} reports the results on DL3DV-140. All three IBRNet rows remain below the DepthSplat render, including the trained variant using our depths and selected views. Fine-tuning GNT improves PSNR at every view count; at six views it reaches 24.40\,dB, slightly above the render's 24.08\,dB, but with lower SSIM and higher LPIPS. Enhancing that render with \method reaches 28.28\,dB. \method has higher PSNR and SSIM and lower LPIPS than these baselines in every comparison.

GNT synthesizes each target from scratch in about 1.5--2.1\,s, with source features cached across targets, whereas \method adds 8.2\,ms to the backbone's render (\cref{tab:cost}).
\begin{table}[t]
\caption{\textbf{Related novel-view synthesis baselines.} DL3DV-140, 140 scenes, $448{\times}256$, with DepthSplat and the same input photos and target views as \mainref{tab:main}. Released: published weights, no further training. Trained: from random initialization, 60k steps on our DL3DV training scenes. Fine-tuned: from the released weights, 60k further steps on the same scenes and views as \method. Sampling, training and depth-bound details: \cref{sec:supp_baselines}. P/S/L: PSNR$\uparrow$/SSIM$\uparrow$/LPIPS$\downarrow$.}
\label{tab:supp_nvs}
\label{tab:ibrnet}
\label{tab:gnt}
\centering
\small
\setlength{\tabcolsep}{5pt}
\begin{tabular}{lccc}
\toprule
Method & 2 views & 4 views & 6 views \\
 & {\scriptsize P\,/\,S\,/\,L} & {\scriptsize P\,/\,S\,/\,L} & {\scriptsize P\,/\,S\,/\,L} \\
\midrule
DepthSplat render & 19.43\,/\,.627\,/\,.306 & 23.03\,/\,.780\,/\,.179 & 24.08\,/\,.819\,/\,.150 \\
\midrule
IBRNet, released & 16.86\,/\,.498\,/\,.521 & 20.93\,/\,.682\,/\,.353 & 23.23\,/\,.762\,/\,.277 \\
IBRNet, trained (its sampling, backbone bounds) & 18.19\,/\,.556\,/\,.487 & 21.53\,/\,.690\,/\,.370 & 22.85\,/\,.735\,/\,.333 \\
IBRNet, trained (our depths and views) & 18.15\,/\,.559\,/\,.456 & 21.28\,/\,.692\,/\,.362 & 22.50\,/\,.733\,/\,.332 \\
\midrule
GNT, released & 16.41\,/\,.437\,/\,.525 & 20.12\,/\,.634\,/\,.378 & 22.50\,/\,.728\,/\,.300 \\
GNT, fine-tuned & 18.16\,/\,.541\,/\,.502 & 22.14\,/\,.710\,/\,.337 & 24.40\,/\,.787\,/\,.263 \\
\midrule
\textbf{\method{} (Ours)} & \textbf{20.81}\,/\,\textbf{.659}\,/\,\textbf{.258} & \textbf{25.83}\,/\,\textbf{.837}\,/\,\textbf{.127} & \textbf{28.28}\,/\,\textbf{.890}\,/\,\textbf{.089} \\
\bottomrule
\end{tabular}
\end{table}
\subsection{Computational cost}
\label{sec:supp_computational_cost}
\label{sec:supp_cost_res}
\label{sec:supp_4k_resources}
\Cref{tab:cost} compares the model size, runtime overhead per target,
and peak GPU memory above the backbone across enhancers in the
main evaluation setting (TokenGS, $448{\times}256$, six input views;
protocol in \cref{sec:supp_cost_protocol}).
\method has 6.9\,M parameters and adds 8.2\,ms per target,
the lowest runtime overhead among learned enhancers (20--483\,ms);
only the non-learned ULR is faster (0.9\,ms).
Because \method and the \S\ enhancers are small, many targets fit in one call;
we apply the same batch of eight targets to all of them, so the comparison is fair.
With one target per call for every method, the absolute times increase
(\method: 13.2\,ms), but the ranking is unchanged.

\begin{table}[t]
\caption{\textbf{Computational cost.}
DL3DV-140, TokenGS, six input views, $448{\times}256$, one H100;
Difix and GeoQuery at their $1024{\times}576$ training resolution,
the setting of their \mainref{tab:main} results (\cref{sec:supp_baselines}).
IBGS's decoder is widened to match \method's parameter count (\cref{sec:supp_baselines}).
Overhead: additional runtime per target above the backbone.
Batched: eight targets per call for the enhancers whose size allows it;
Single: one target per call for every method.
FPS: targets per second, including rendering.
Peak memory: peak allocated GPU memory above the backbone,
reported per call (Batched: at the batch sizes in \cref{sec:supp_cost_protocol}),
without normalization by the number of targets.
Per column, \textbf{best} and \underline{second-best}
among learned enhancers; gray: the non-learned ULR blend.
\Cref{sec:supp_cost_protocol} details the measurement protocol.}%
\label{tab:cost}
\centering
\footnotesize
\setlength{\tabcolsep}{3pt}
\resizebox{\suppcolw}{!}{%
\begin{tabular}{lccccccc}
\toprule
 & & & \multicolumn{2}{c}{Overhead (ms)} & & \multicolumn{2}{c}{Memory (GB)} \\
\cmidrule(lr){4-5}\cmidrule(l){7-8}
Method & Params (M) & GFLOPs & Batched & Single & FPS & Batched & Single \\
\midrule
\textcolor{gray}{ULR~\cite{buehler2001ulr}} & \textcolor{gray}{0} & \textcolor{gray}{--} & \textcolor{gray}{0.9} & \textcolor{gray}{4.1} & \textcolor{gray}{900} & \textcolor{gray}{0.7} & \textcolor{gray}{0.1} \\
Difix~\cite{wu2025difix3d}\mk{\ddag$\diamond$} & 1291 & 22299 & 483.4 & 483.4 & 2.1 & 12.4 & 12.4 \\
GeoQuery~\cite{cao2026geoquery}\mk{\ddag$\diamond$} & 1295 & 22688 & 444.7 & 444.7 & 2.2 & 13.7 & 13.7 \\
NeRFLiX~\cite{zhou2023nerflix}\mk{\S} & 35.19 & 3241 & 80.3 & 95.4 & 12.4 & 6.5 & 1.0 \\
MaRINeR~\cite{bosiger2024mariner}\mk{\S} & \textbf{3.73} & \underline{763} & 50.3 & 67.8 & 19.8 & 8.1 & 1.1 \\
IBGS~\cite{nguyen2025ibgs}\mk{\S} & \underline{6.90} & 1584 & \underline{20.0} & \underline{25.4} & \underline{49.5} & \textbf{2.6} & \textbf{0.4} \\
\textbf{\method} & \underline{6.90} & \textbf{481} & \textbf{8.2} & \textbf{13.2} & \textbf{119} & \underline{4.5} & \underline{0.7} \\
\bottomrule
\end{tabular}}
\end{table}

Because \method samples and fuses source colors at every target
pixel, we also evaluate how its computational cost scales with
output resolution in the high-resolution setting of
\mainref{tab:lgtm_main}.
\Cref{tab:supp_cost_res_tgs_simple} increases the target resolution
to $3840{\times}2048$ while keeping the reconstruction, trained
network, and two input views fixed.
We use the same runtime and memory definitions as in
\cref{sec:supp_cost_protocol}.
At 4K, fused kernels and \texttt{torch.compile} reduce runtime
from 621 to 197\,ms and peak memory from 35.4 to 14.7\,GB,
with PSNR within 0.01\,dB of the default implementation.

\begin{table}[t]
\caption{\textbf{Cost of \method as the output resolution grows.} DepthSplat with two input views, as in \mainref{tab:lgtm_main}, on one H100. Runtime overhead per target and peak GPU memory above the backbone use the definitions in \cref{sec:supp_cost_protocol}. Time and memory use 8, 8, 4 and 1 targets per call at the four resolutions, respectively (time per target, memory per call); \cref{tab:cost} also reports one target per call for every enhancer. Optimized: fused kernels and \texttt{torch.compile}.}
\label{tab:supp_cost_res_tgs_simple}
\centering
\small
\setlength{\tabcolsep}{4pt}
\begin{tabular*}{\linewidth}{@{\extracolsep{\fill}}lrrrr@{}}
\toprule
 & \multicolumn{2}{c}{Default} & \multicolumn{2}{c}{Optimized} \\
\cmidrule(lr){2-3}\cmidrule(l){4-5}
Target resolution & Time (ms) & Memory (GB) & Time (ms) & Memory (GB) \\
\midrule
$256{\times}256$   & 8.0 & 2.4  & 5.5 & 1.0 \\
$448{\times}256$   & 10.8 & 4.1 & 6.6 & 1.7 \\
$1920{\times}1024$ & 116 & 35.4 & 42  & 14.3 \\
$3840{\times}2048$ & 621 & 35.4 & 197 & 14.7 \\
\bottomrule
\end{tabular*}
\end{table}%
\FloatBarrier
\section{Qualitative results}
\label{sec:supp_qual}
\begin{figure*}[p]
\centering
\setlength{\tabcolsep}{0.5pt}\renewcommand{\arraystretch}{0.6}
\begin{tabular}{cccccccccc}
 & {\scriptsize Render} & {\scriptsize ULR} & {\scriptsize Difix} & {\scriptsize GeoQuery} & {\scriptsize NeRFLiX} & {\scriptsize MaRINeR} & {\scriptsize IBGS} & {\scriptsize \textbf{\method}} & {\scriptsize GT} \\
\includegraphics[height=0.0902\linewidth]{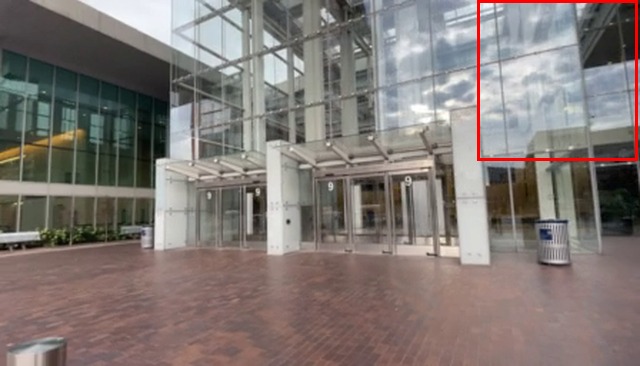} & \includegraphics[width=0.0902\linewidth]{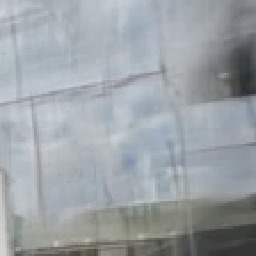} & \includegraphics[width=0.0902\linewidth]{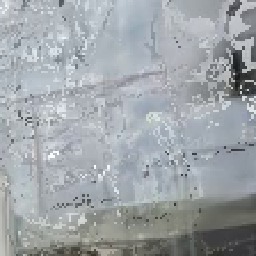} & \includegraphics[width=0.0902\linewidth]{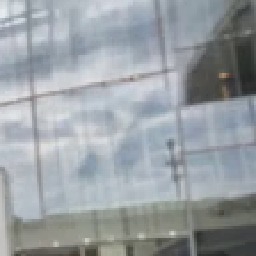} & \includegraphics[width=0.0902\linewidth]{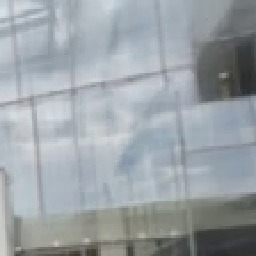} & \includegraphics[width=0.0902\linewidth]{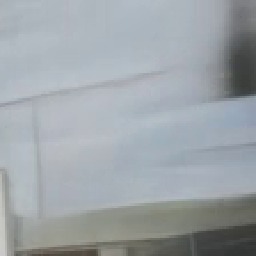} & \includegraphics[width=0.0902\linewidth]{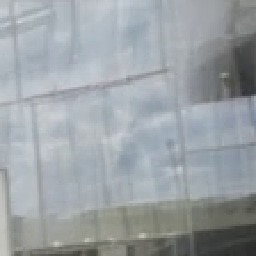} & \includegraphics[width=0.0902\linewidth]{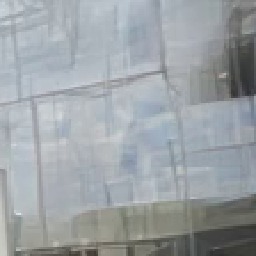} & \includegraphics[width=0.0902\linewidth]{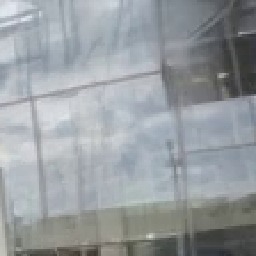} & \includegraphics[width=0.0902\linewidth]{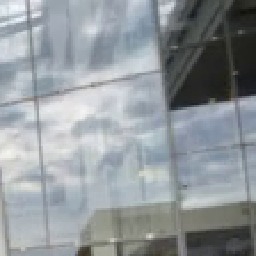} \\[-1pt]
{\scriptsize {\scriptsize 6 input views}} & {\scriptsize 19.52} & {\scriptsize 18.82} & {\scriptsize 19.99} & {\scriptsize 20.03} & {\scriptsize 19.91} & {\scriptsize 19.78} & {\scriptsize 19.86} & {\scriptsize \textbf{21.12}} & {\scriptsize } \\[1pt]
\includegraphics[height=0.0902\linewidth]{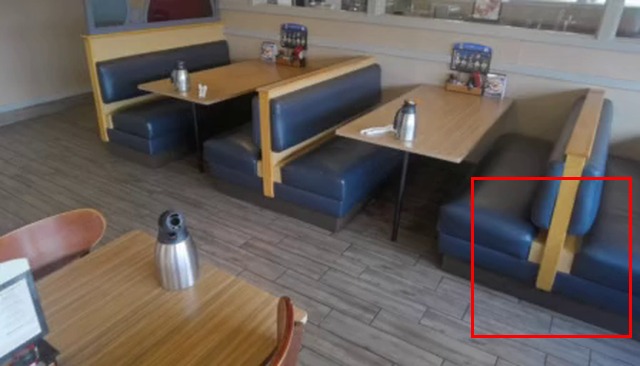} & \includegraphics[width=0.0902\linewidth]{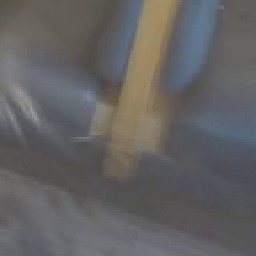} & \includegraphics[width=0.0902\linewidth]{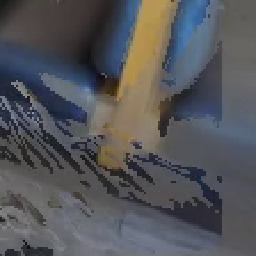} & \includegraphics[width=0.0902\linewidth]{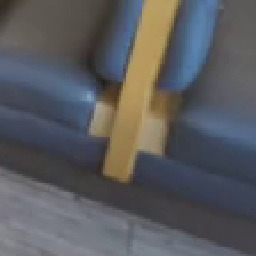} & \includegraphics[width=0.0902\linewidth]{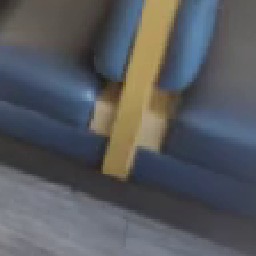} & \includegraphics[width=0.0902\linewidth]{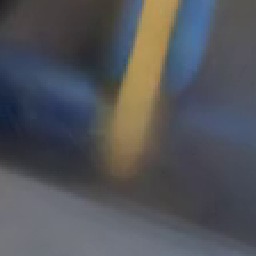} & \includegraphics[width=0.0902\linewidth]{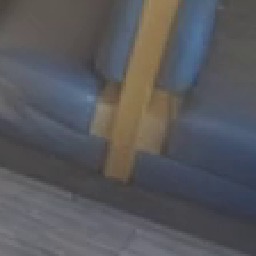} & \includegraphics[width=0.0902\linewidth]{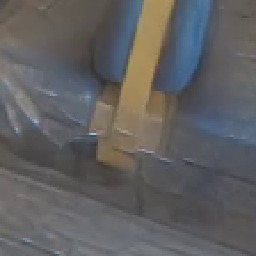} & \includegraphics[width=0.0902\linewidth]{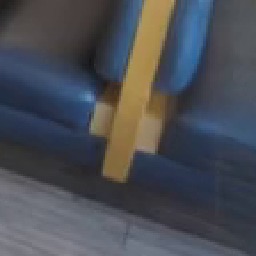} & \includegraphics[width=0.0902\linewidth]{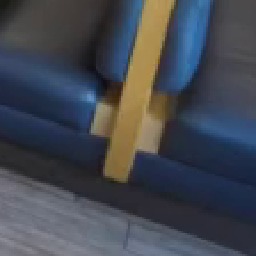} \\[-1pt]
{\scriptsize {\scriptsize 24 input views}} & {\scriptsize 19.14} & {\scriptsize 20.52} & {\scriptsize 23.43} & {\scriptsize 23.91} & {\scriptsize 26.84} & {\scriptsize 21.40} & {\scriptsize 21.31} & {\scriptsize \textbf{30.02}} & {\scriptsize } \\[1pt]
\includegraphics[height=0.0902\linewidth]{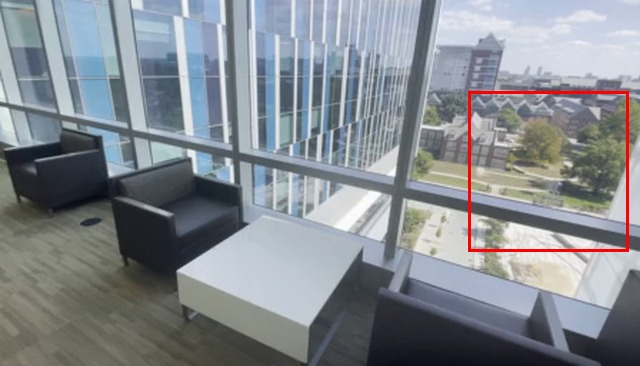} & \includegraphics[width=0.0902\linewidth]{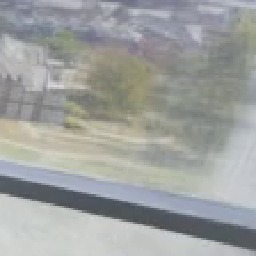} & \includegraphics[width=0.0902\linewidth]{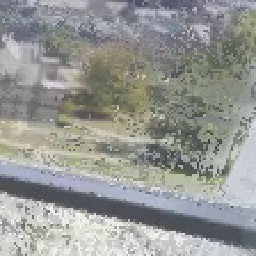} & \includegraphics[width=0.0902\linewidth]{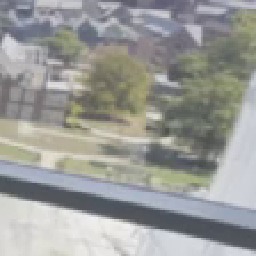} & \includegraphics[width=0.0902\linewidth]{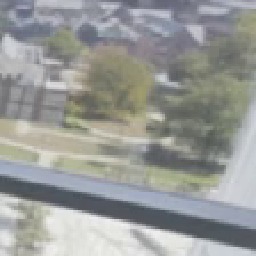} & \includegraphics[width=0.0902\linewidth]{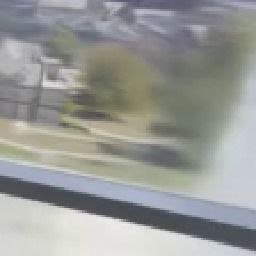} & \includegraphics[width=0.0902\linewidth]{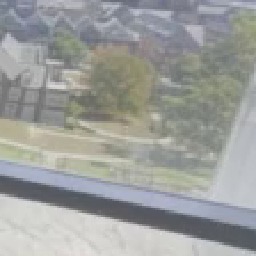} & \includegraphics[width=0.0902\linewidth]{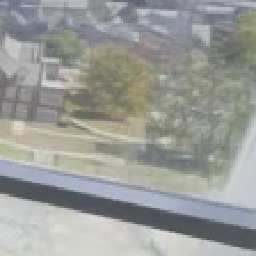} & \includegraphics[width=0.0902\linewidth]{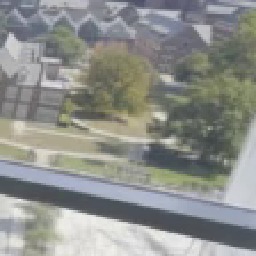} & \includegraphics[width=0.0902\linewidth]{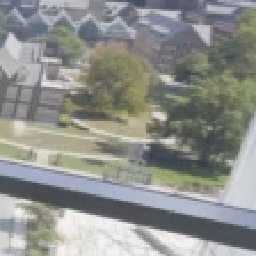} \\[-1pt]
{\scriptsize {\scriptsize 24 input views}} & {\scriptsize 20.75} & {\scriptsize 22.35} & {\scriptsize 22.42} & {\scriptsize 22.96} & {\scriptsize 23.59} & {\scriptsize 22.02} & {\scriptsize 23.61} & {\scriptsize \textbf{28.63}} & {\scriptsize } \\[1pt]
\includegraphics[height=0.0902\linewidth]{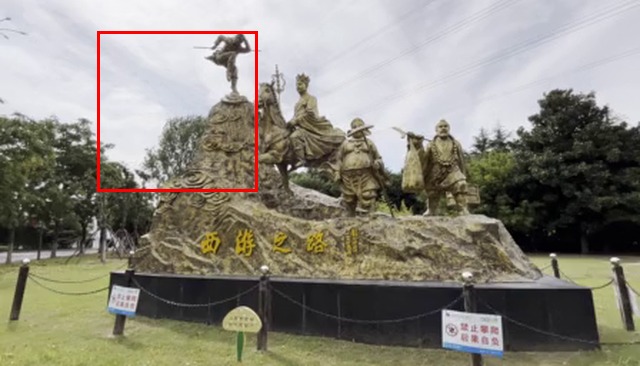} & \includegraphics[width=0.0902\linewidth]{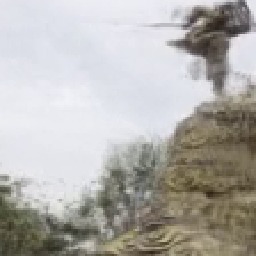} & \includegraphics[width=0.0902\linewidth]{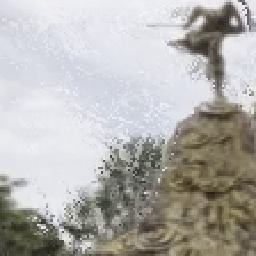} & \includegraphics[width=0.0902\linewidth]{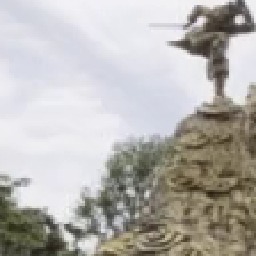} & \includegraphics[width=0.0902\linewidth]{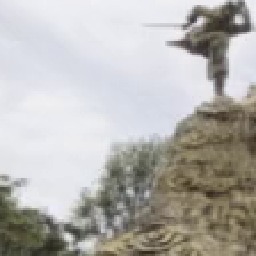} & \includegraphics[width=0.0902\linewidth]{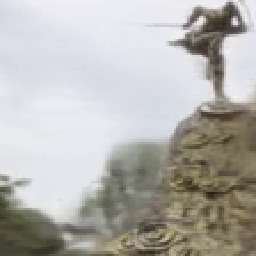} & \includegraphics[width=0.0902\linewidth]{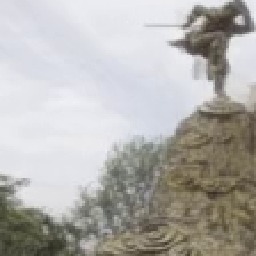} & \includegraphics[width=0.0902\linewidth]{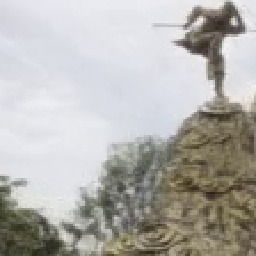} & \includegraphics[width=0.0902\linewidth]{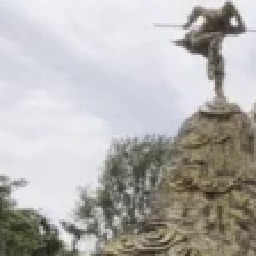} & \includegraphics[width=0.0902\linewidth]{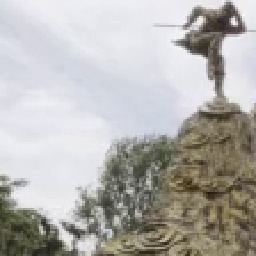} \\[-1pt]
{\scriptsize {\scriptsize 24 input views}} & {\scriptsize 22.01} & {\scriptsize 26.53} & {\scriptsize 23.68} & {\scriptsize 24.09} & {\scriptsize 26.83} & {\scriptsize 23.74} & {\scriptsize 28.91} & {\scriptsize \textbf{32.81}} & {\scriptsize } \\[1pt]
\includegraphics[height=0.0902\linewidth]{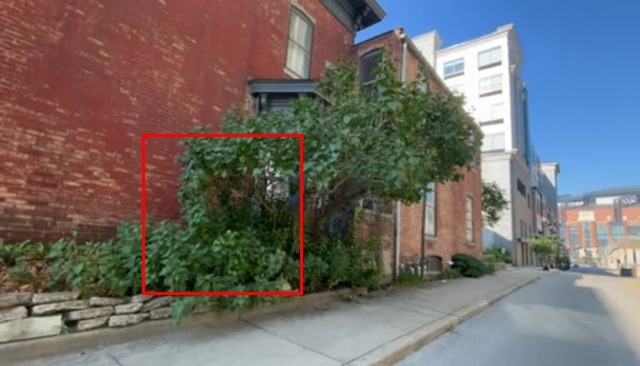} & \includegraphics[width=0.0902\linewidth]{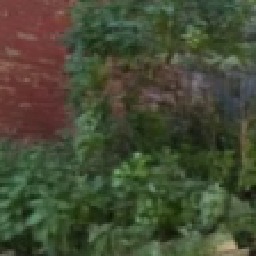} & \includegraphics[width=0.0902\linewidth]{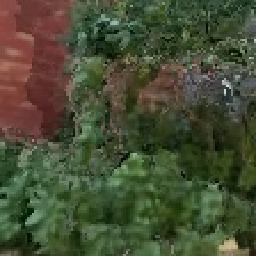} & \includegraphics[width=0.0902\linewidth]{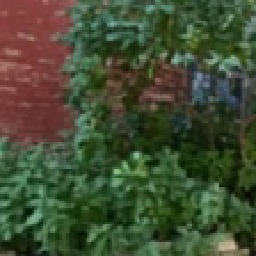} & \includegraphics[width=0.0902\linewidth]{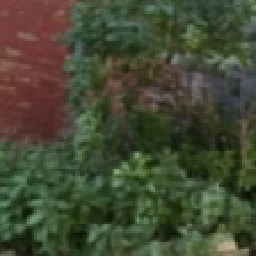} & \includegraphics[width=0.0902\linewidth]{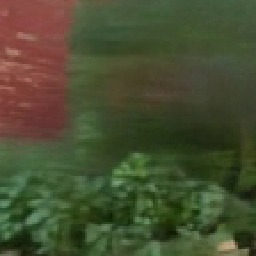} & \includegraphics[width=0.0902\linewidth]{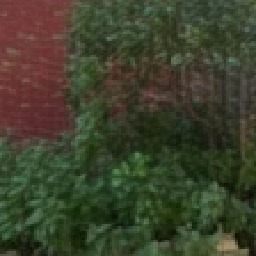} & \includegraphics[width=0.0902\linewidth]{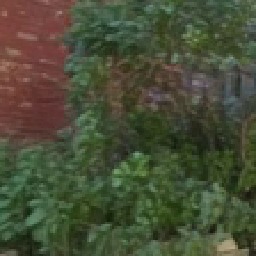} & \includegraphics[width=0.0902\linewidth]{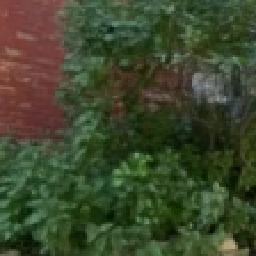} & \includegraphics[width=0.0902\linewidth]{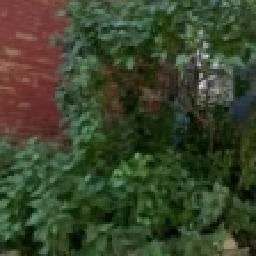} \\[-1pt]
{\scriptsize {\scriptsize 6 input views}} & {\scriptsize 21.52} & {\scriptsize 20.02} & {\scriptsize 21.10} & {\scriptsize 21.63} & {\scriptsize 22.29} & {\scriptsize 22.42} & {\scriptsize 21.41} & {\scriptsize \textbf{23.30}} & {\scriptsize } \\[1pt]
\includegraphics[height=0.0902\linewidth]{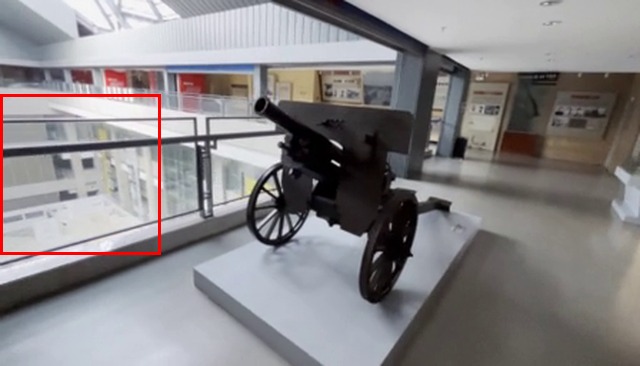} & \includegraphics[width=0.0902\linewidth]{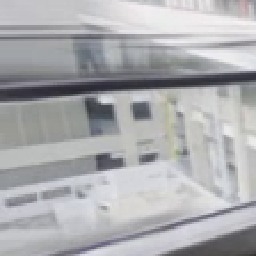} & \includegraphics[width=0.0902\linewidth]{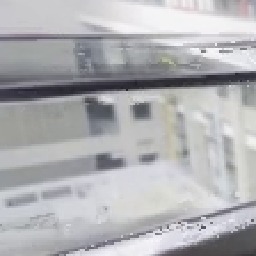} & \includegraphics[width=0.0902\linewidth]{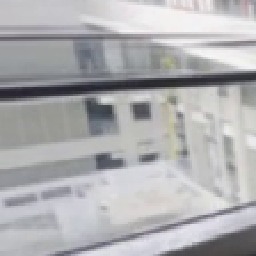} & \includegraphics[width=0.0902\linewidth]{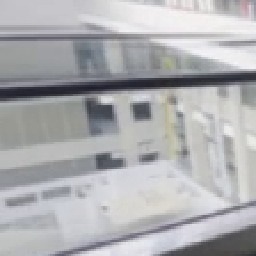} & \includegraphics[width=0.0902\linewidth]{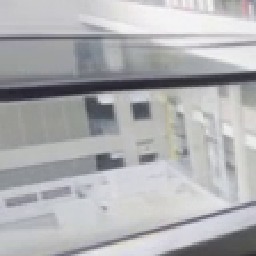} & \includegraphics[width=0.0902\linewidth]{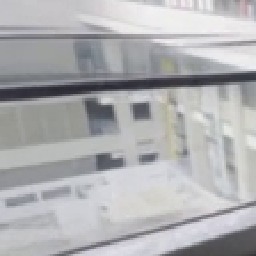} & \includegraphics[width=0.0902\linewidth]{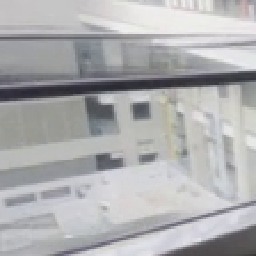} & \includegraphics[width=0.0902\linewidth]{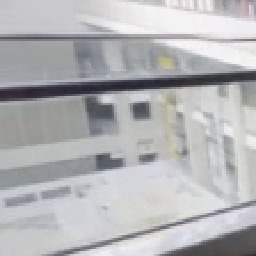} & \includegraphics[width=0.0902\linewidth]{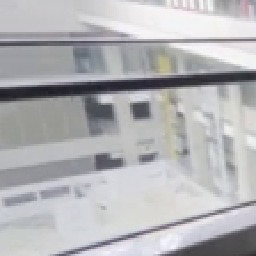} \\[-1pt]
{\scriptsize {\scriptsize 6 input views}} & {\scriptsize 25.98} & {\scriptsize 25.65} & {\scriptsize 26.88} & {\scriptsize 27.13} & {\scriptsize 28.13} & {\scriptsize 27.26} & {\scriptsize 27.84} & {\scriptsize \textbf{30.37}} & {\scriptsize } \\[1pt]
\includegraphics[height=0.0902\linewidth]{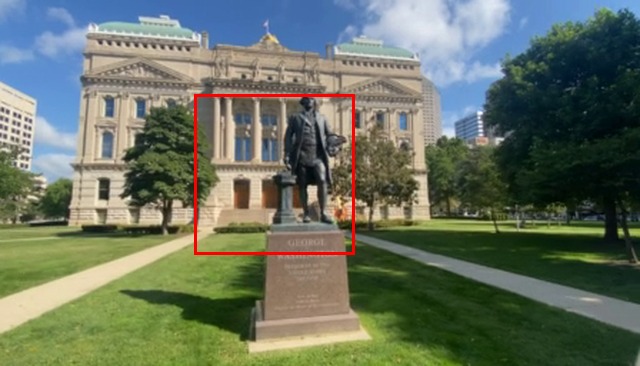} & \includegraphics[width=0.0902\linewidth]{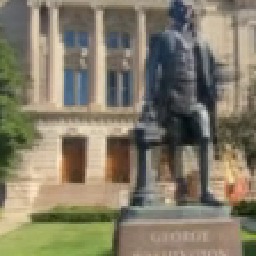} & \includegraphics[width=0.0902\linewidth]{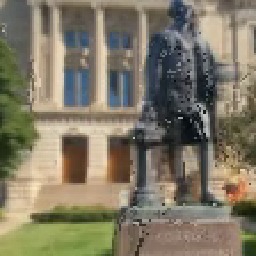} & \includegraphics[width=0.0902\linewidth]{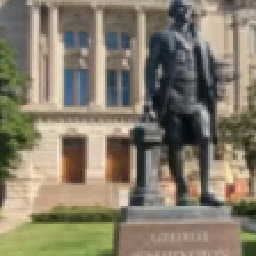} & \includegraphics[width=0.0902\linewidth]{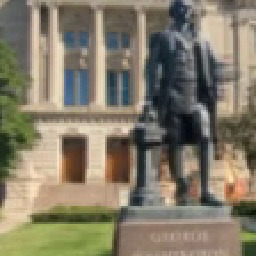} & \includegraphics[width=0.0902\linewidth]{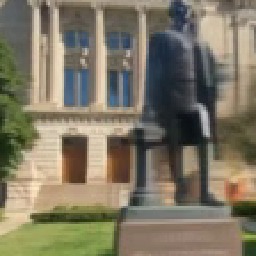} & \includegraphics[width=0.0902\linewidth]{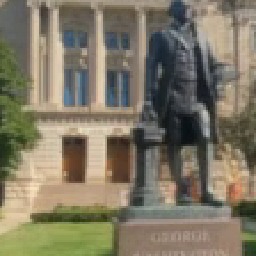} & \includegraphics[width=0.0902\linewidth]{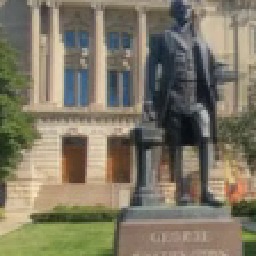} & \includegraphics[width=0.0902\linewidth]{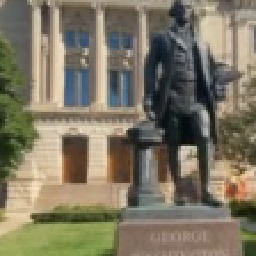} & \includegraphics[width=0.0902\linewidth]{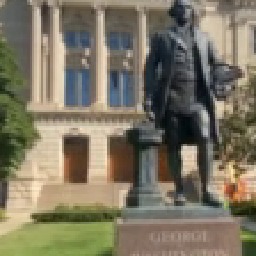} \\[-1pt]
{\scriptsize {\scriptsize 6 input views}} & {\scriptsize 24.20} & {\scriptsize 25.05} & {\scriptsize 24.12} & {\scriptsize 24.66} & {\scriptsize 26.44} & {\scriptsize 24.86} & {\scriptsize 25.25} & {\scriptsize \textbf{27.65}} & {\scriptsize } \\[1pt]
\end{tabular}
\caption{\textbf{Comparison with enhancers on DL3DV-140.} DepthSplat (released
weights) from 6 or 24 input views, $448{\times}256$. Per scene: the ground-truth frame with the zoom box (left) and the box
for every method, at the scene's middle target frame. Numbers: PSNR of that frame.}
\label{fig:supp_qual_ds}
\end{figure*}

\begin{figure*}[p]
\centering
\setlength{\tabcolsep}{0.5pt}\renewcommand{\arraystretch}{0.6}
\begin{tabular}{cccccccccc}
 & {\scriptsize Render} & {\scriptsize ULR} & {\scriptsize Difix} & {\scriptsize GeoQuery} & {\scriptsize NeRFLiX} & {\scriptsize MaRINeR} & {\scriptsize IBGS} & {\scriptsize \textbf{\method}} & {\scriptsize GT} \\
\includegraphics[height=0.0902\linewidth]{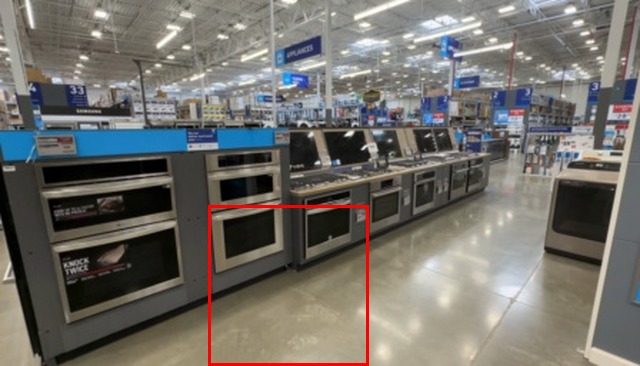} & \includegraphics[width=0.0902\linewidth]{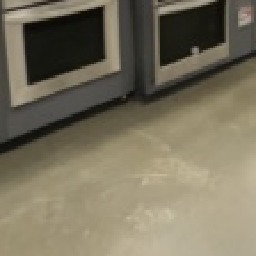} & \includegraphics[width=0.0902\linewidth]{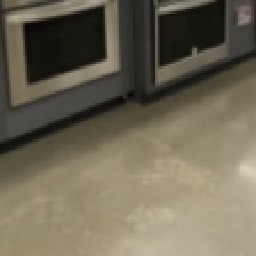} & \includegraphics[width=0.0902\linewidth]{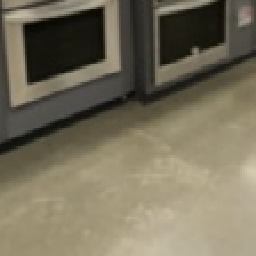} & \includegraphics[width=0.0902\linewidth]{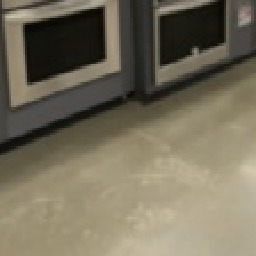} & \includegraphics[width=0.0902\linewidth]{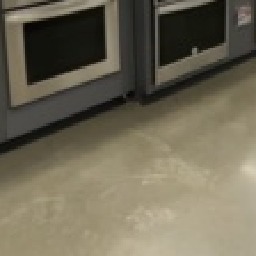} & \includegraphics[width=0.0902\linewidth]{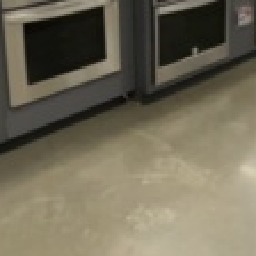} & \includegraphics[width=0.0902\linewidth]{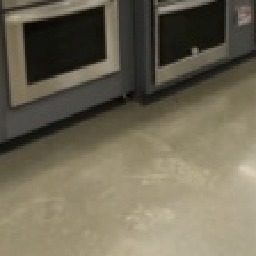} & \includegraphics[width=0.0902\linewidth]{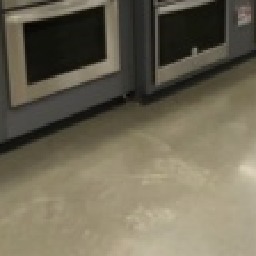} & \includegraphics[width=0.0902\linewidth]{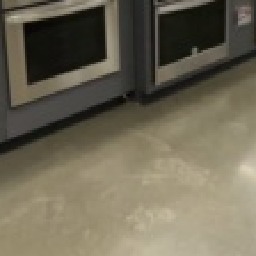} \\[-1pt]
{\scriptsize } & {\scriptsize 24.58} & {\scriptsize 33.31} & {\scriptsize 25.59} & {\scriptsize 26.14} & {\scriptsize 34.15} & {\scriptsize 29.26} & {\scriptsize 34.96} & {\scriptsize \textbf{37.42}} & {\scriptsize } \\[1pt]
\includegraphics[height=0.0902\linewidth]{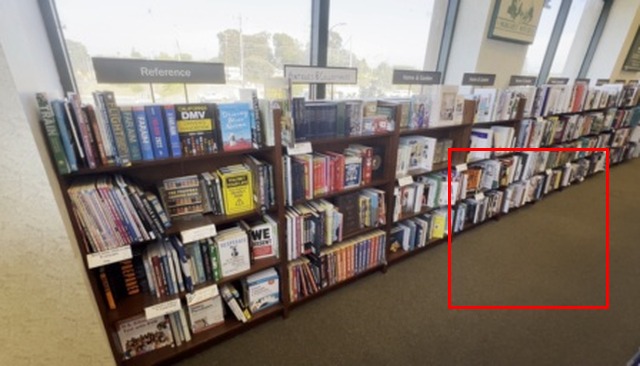} & \includegraphics[width=0.0902\linewidth]{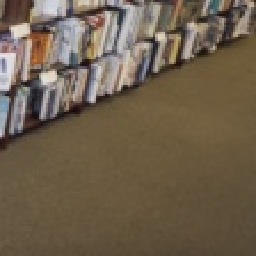} & \includegraphics[width=0.0902\linewidth]{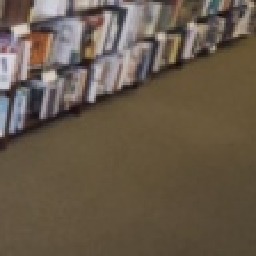} & \includegraphics[width=0.0902\linewidth]{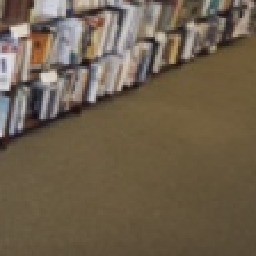} & \includegraphics[width=0.0902\linewidth]{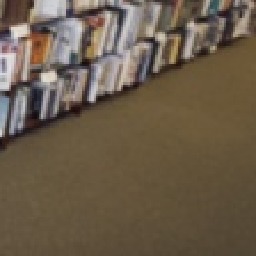} & \includegraphics[width=0.0902\linewidth]{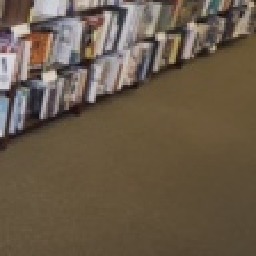} & \includegraphics[width=0.0902\linewidth]{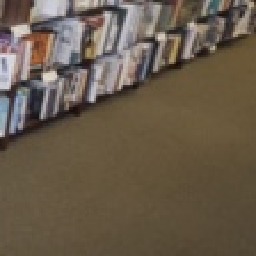} & \includegraphics[width=0.0902\linewidth]{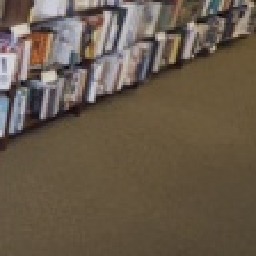} & \includegraphics[width=0.0902\linewidth]{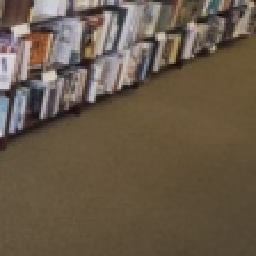} & \includegraphics[width=0.0902\linewidth]{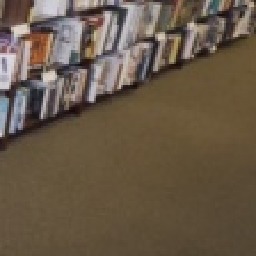} \\[-1pt]
{\scriptsize } & {\scriptsize 26.82} & {\scriptsize 28.99} & {\scriptsize 27.11} & {\scriptsize 28.07} & {\scriptsize 32.27} & {\scriptsize 30.30} & {\scriptsize 32.26} & {\scriptsize \textbf{35.45}} & {\scriptsize } \\[1pt]
\includegraphics[height=0.0902\linewidth]{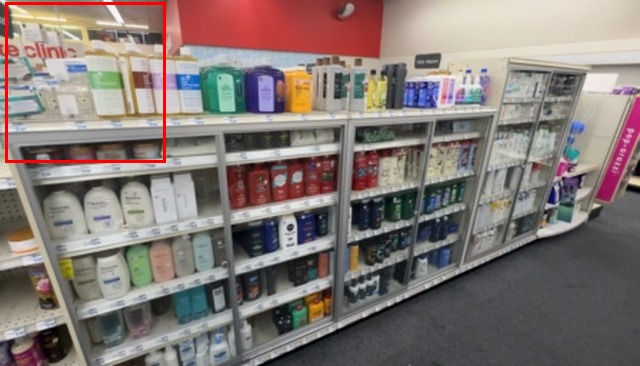} & \includegraphics[width=0.0902\linewidth]{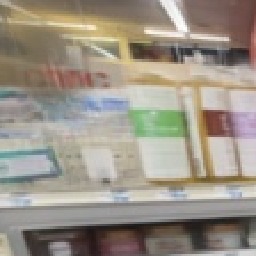} & \includegraphics[width=0.0902\linewidth]{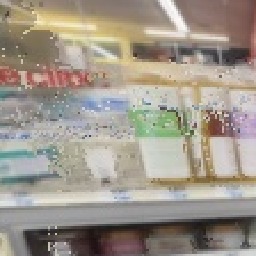} & \includegraphics[width=0.0902\linewidth]{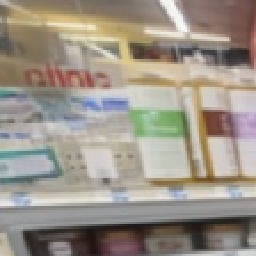} & \includegraphics[width=0.0902\linewidth]{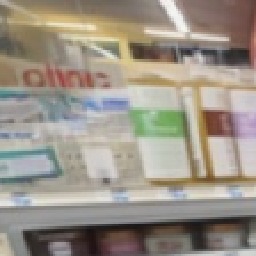} & \includegraphics[width=0.0902\linewidth]{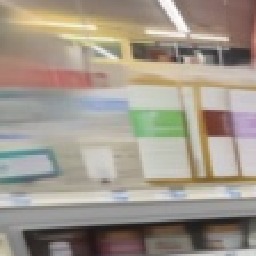} & \includegraphics[width=0.0902\linewidth]{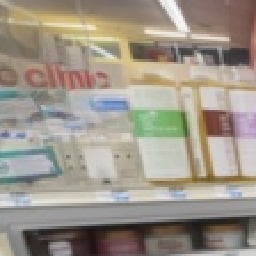} & \includegraphics[width=0.0902\linewidth]{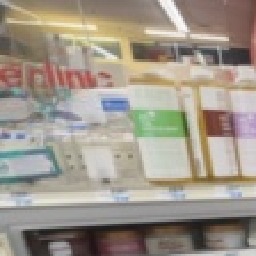} & \includegraphics[width=0.0902\linewidth]{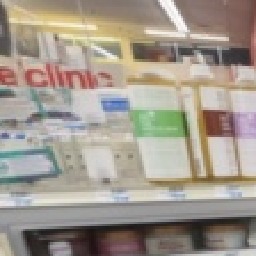} & \includegraphics[width=0.0902\linewidth]{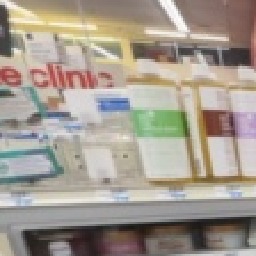} \\[-1pt]
{\scriptsize } & {\scriptsize 26.70} & {\scriptsize 26.45} & {\scriptsize 27.47} & {\scriptsize 27.16} & {\scriptsize 29.32} & {\scriptsize 28.83} & {\scriptsize 30.20} & {\scriptsize \textbf{32.31}} & {\scriptsize } \\[1pt]
\includegraphics[height=0.0902\linewidth]{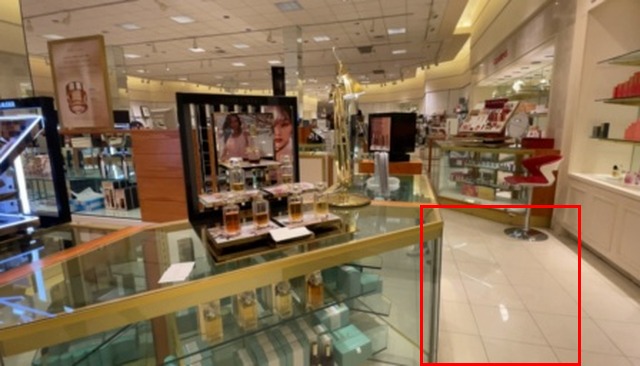} & \includegraphics[width=0.0902\linewidth]{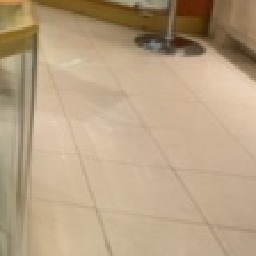} & \includegraphics[width=0.0902\linewidth]{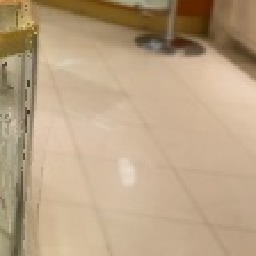} & \includegraphics[width=0.0902\linewidth]{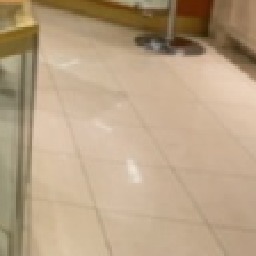} & \includegraphics[width=0.0902\linewidth]{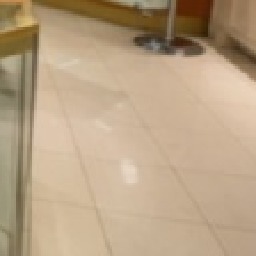} & \includegraphics[width=0.0902\linewidth]{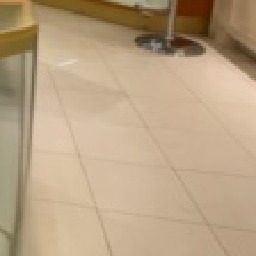} & \includegraphics[width=0.0902\linewidth]{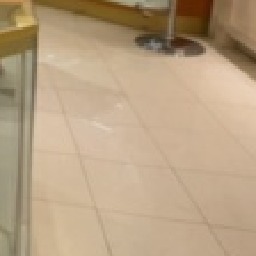} & \includegraphics[width=0.0902\linewidth]{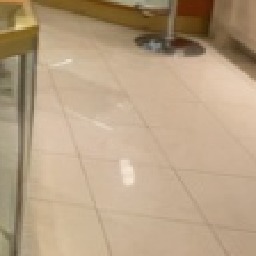} & \includegraphics[width=0.0902\linewidth]{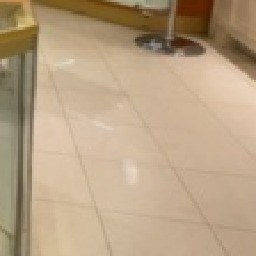} & \includegraphics[width=0.0902\linewidth]{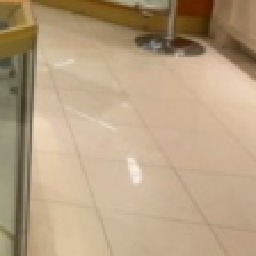} \\[-1pt]
{\scriptsize } & {\scriptsize 23.29} & {\scriptsize 24.00} & {\scriptsize 24.75} & {\scriptsize 24.81} & {\scriptsize 25.89} & {\scriptsize 24.78} & {\scriptsize 25.78} & {\scriptsize \textbf{27.56}} & {\scriptsize } \\[1pt]
\includegraphics[height=0.0902\linewidth]{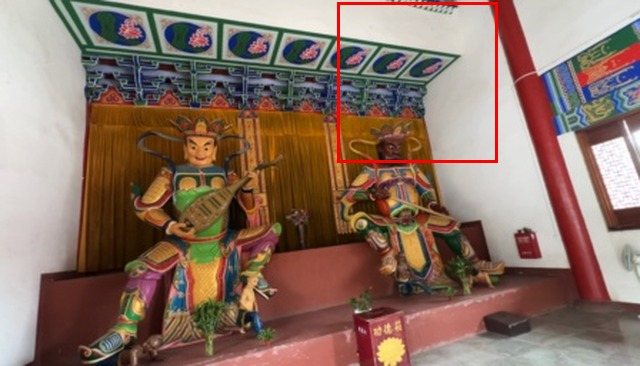} & \includegraphics[width=0.0902\linewidth]{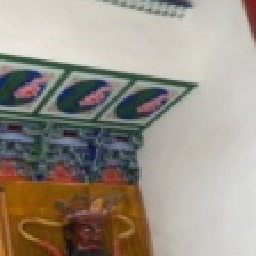} & \includegraphics[width=0.0902\linewidth]{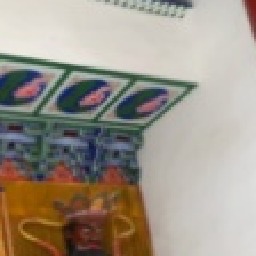} & \includegraphics[width=0.0902\linewidth]{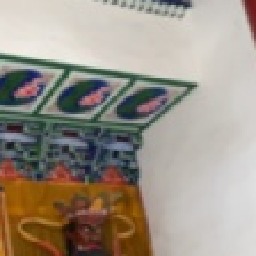} & \includegraphics[width=0.0902\linewidth]{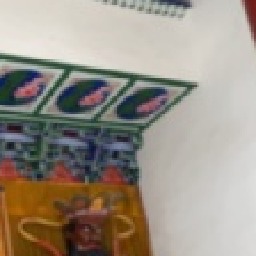} & \includegraphics[width=0.0902\linewidth]{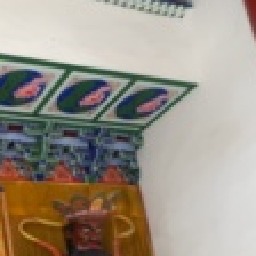} & \includegraphics[width=0.0902\linewidth]{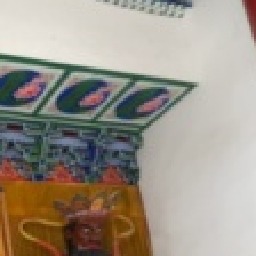} & \includegraphics[width=0.0902\linewidth]{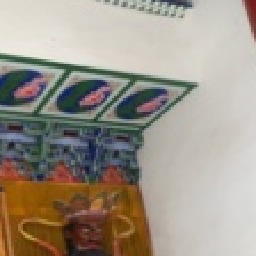} & \includegraphics[width=0.0902\linewidth]{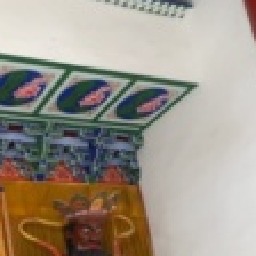} & \includegraphics[width=0.0902\linewidth]{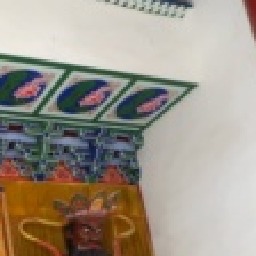} \\[-1pt]
{\scriptsize } & {\scriptsize 30.45} & {\scriptsize 35.34} & {\scriptsize 29.66} & {\scriptsize 29.45} & {\scriptsize 36.65} & {\scriptsize 31.53} & {\scriptsize 35.81} & {\scriptsize \textbf{38.39}} & {\scriptsize } \\[1pt]
\includegraphics[height=0.0902\linewidth]{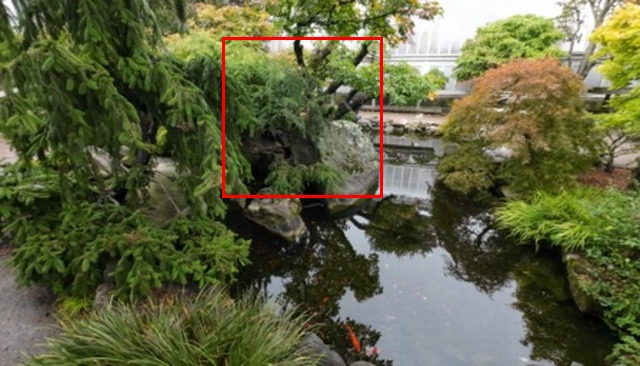} & \includegraphics[width=0.0902\linewidth]{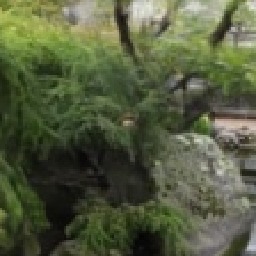} & \includegraphics[width=0.0902\linewidth]{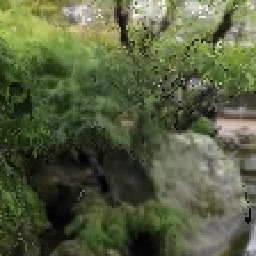} & \includegraphics[width=0.0902\linewidth]{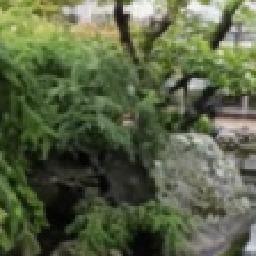} & \includegraphics[width=0.0902\linewidth]{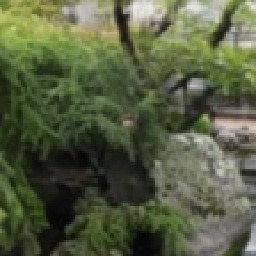} & \includegraphics[width=0.0902\linewidth]{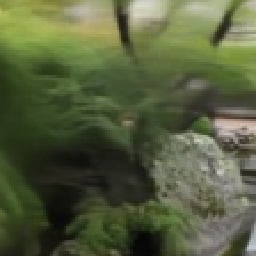} & \includegraphics[width=0.0902\linewidth]{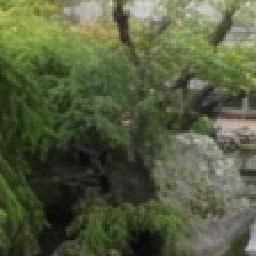} & \includegraphics[width=0.0902\linewidth]{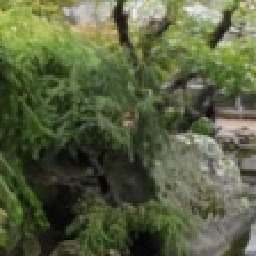} & \includegraphics[width=0.0902\linewidth]{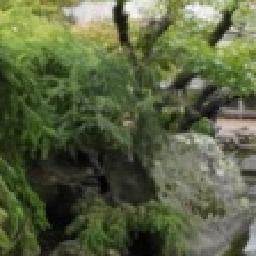} & \includegraphics[width=0.0902\linewidth]{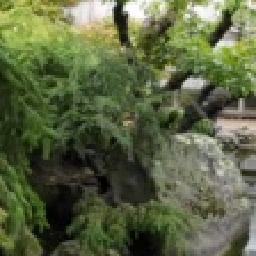} \\[-1pt]
{\scriptsize } & {\scriptsize 21.07} & {\scriptsize 20.96} & {\scriptsize 21.65} & {\scriptsize 21.76} & {\scriptsize 21.40} & {\scriptsize 21.57} & {\scriptsize 22.69} & {\scriptsize \textbf{23.72}} & {\scriptsize } \\[1pt]
\end{tabular}
\caption{\textbf{Further comparisons with enhancers.} Other DL3DV-140 test scenes, DepthSplat
from 6 input views, $448{\times}256$, one target frame each. Layout as in \cref{fig:supp_qual_ds}; numbers: PSNR of the
frame.}
\label{fig:supp_qual_img}
\end{figure*}

\begin{figure*}[p]
\centering
\setlength{\tabcolsep}{0.5pt}\renewcommand{\arraystretch}{0.6}
\begin{tabular}{ccccccc}
 & {\scriptsize Render} & {\scriptsize ULR} & {\scriptsize NeRFLiX} & {\scriptsize IBGS} & {\scriptsize \textbf{\method}} & {\scriptsize GT} \\
\includegraphics[height=0.1190\linewidth]{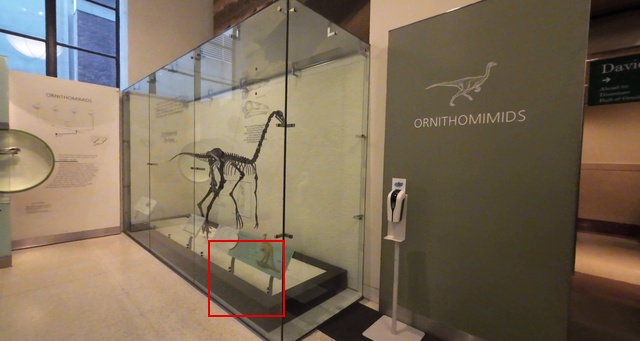} & \includegraphics[width=0.1190\linewidth]{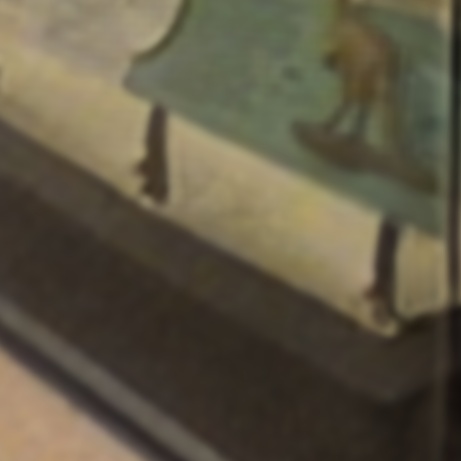} & \includegraphics[width=0.1190\linewidth]{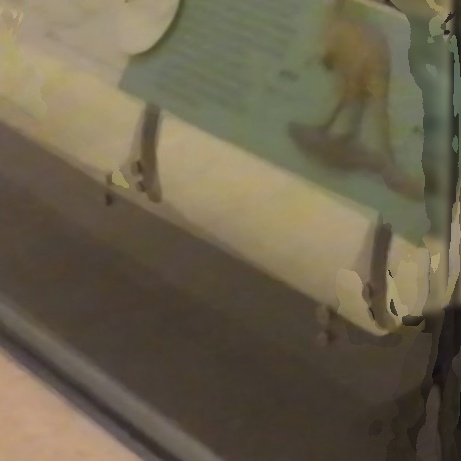} & \includegraphics[width=0.1190\linewidth]{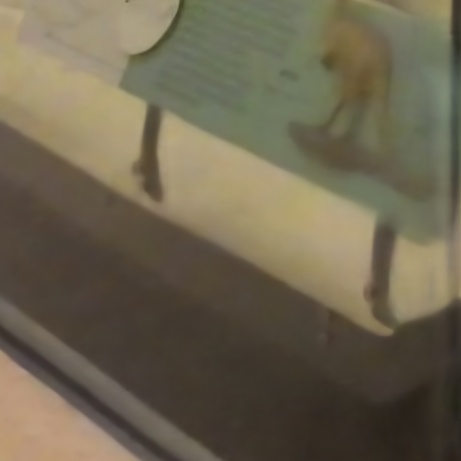} & \includegraphics[width=0.1190\linewidth]{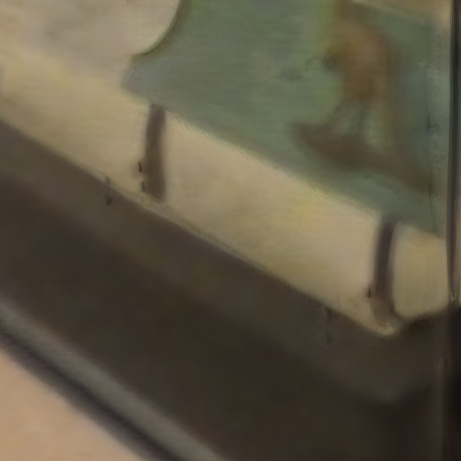} & \includegraphics[width=0.1190\linewidth]{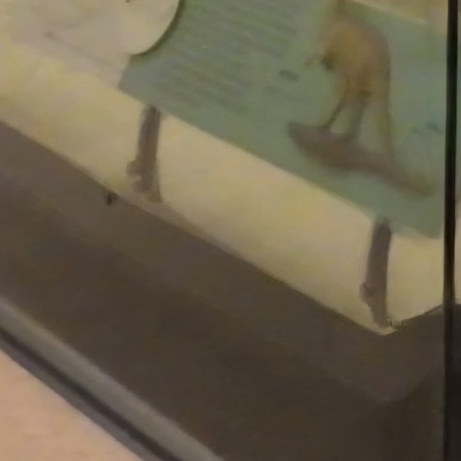} & \includegraphics[width=0.1190\linewidth]{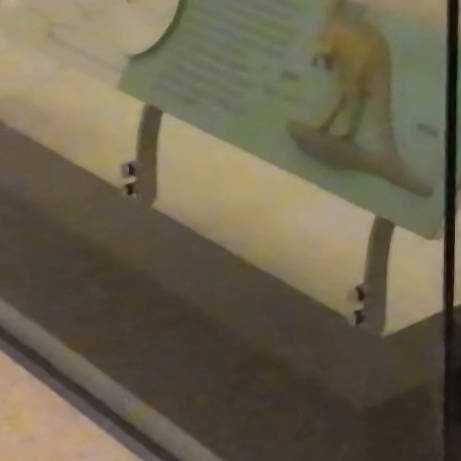} \\[-1pt]
{\scriptsize } & {\scriptsize 24.73} & {\scriptsize 27.11} & {\scriptsize 27.17} & {\scriptsize 25.54} & {\scriptsize \textbf{28.85}} & {\scriptsize } \\[1pt]
\includegraphics[height=0.1190\linewidth]{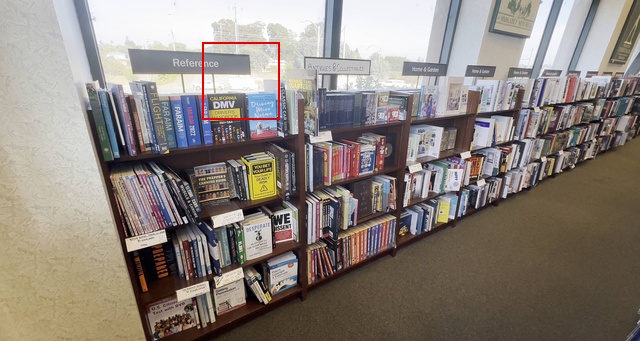} & \includegraphics[width=0.1190\linewidth]{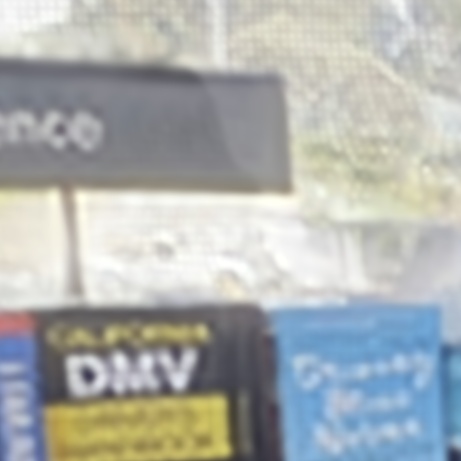} & \includegraphics[width=0.1190\linewidth]{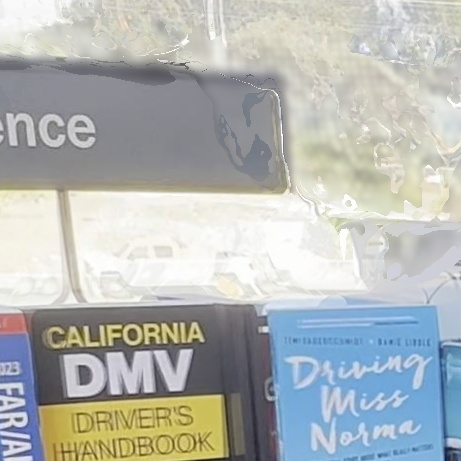} & \includegraphics[width=0.1190\linewidth]{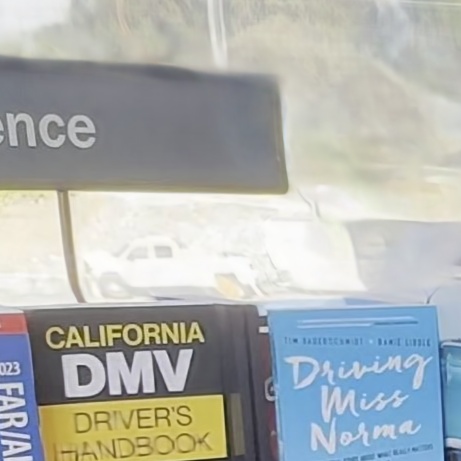} & \includegraphics[width=0.1190\linewidth]{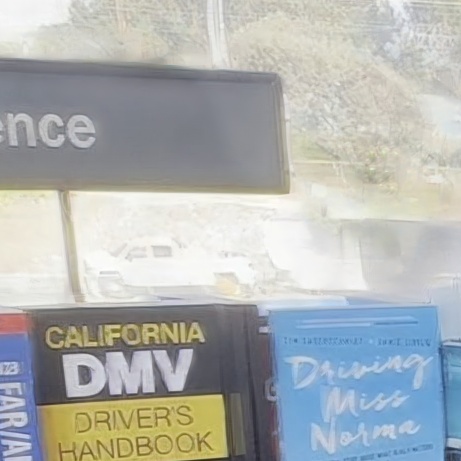} & \includegraphics[width=0.1190\linewidth]{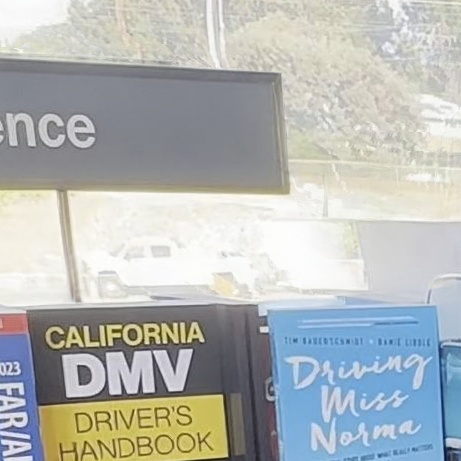} & \includegraphics[width=0.1190\linewidth]{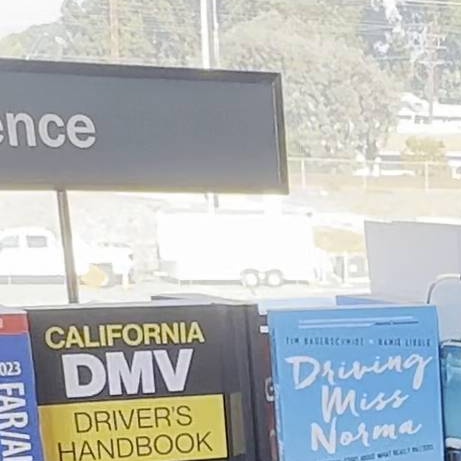} \\[-1pt]
{\scriptsize } & {\scriptsize 20.70} & {\scriptsize 24.31} & {\scriptsize 25.25} & {\scriptsize 23.52} & {\scriptsize \textbf{25.59}} & {\scriptsize } \\[1pt]
\includegraphics[height=0.1190\linewidth]{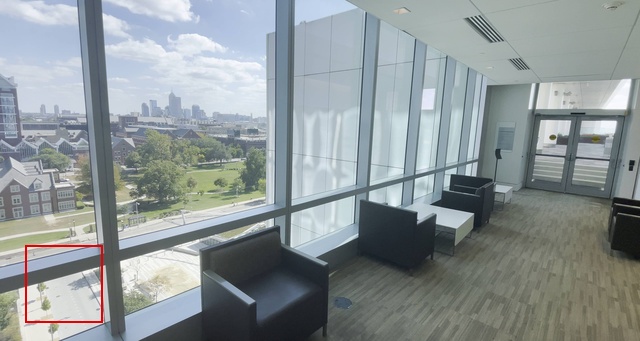} & \includegraphics[width=0.1190\linewidth]{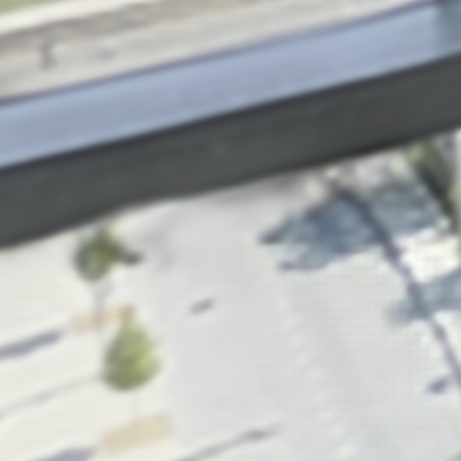} & \includegraphics[width=0.1190\linewidth]{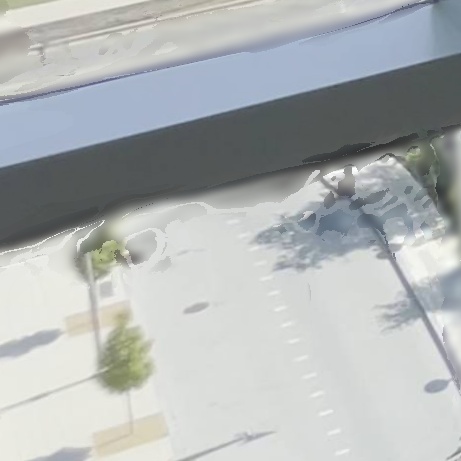} & \includegraphics[width=0.1190\linewidth]{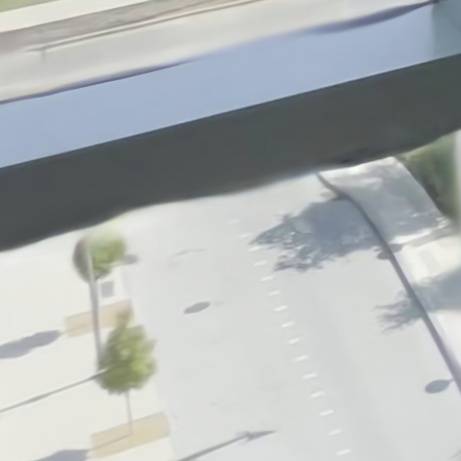} & \includegraphics[width=0.1190\linewidth]{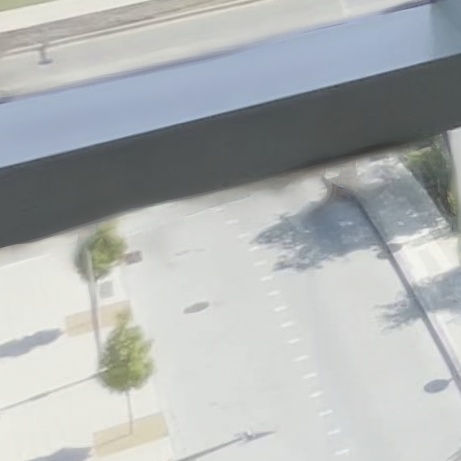} & \includegraphics[width=0.1190\linewidth]{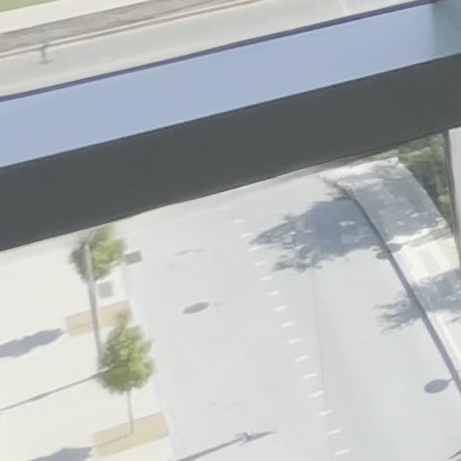} & \includegraphics[width=0.1190\linewidth]{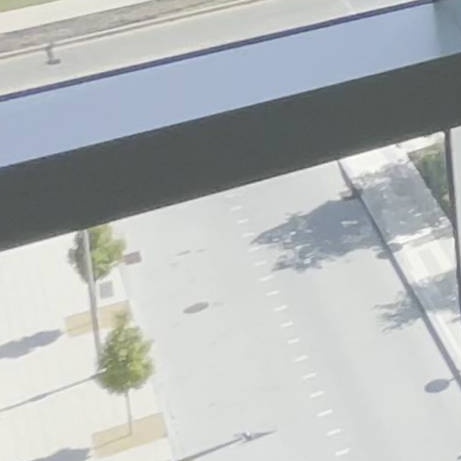} \\[-1pt]
{\scriptsize } & {\scriptsize 25.24} & {\scriptsize 28.40} & {\scriptsize 28.03} & {\scriptsize 28.79} & {\scriptsize \textbf{30.21}} & {\scriptsize } \\[1pt]
\end{tabular}
\caption{\textbf{Enhancement at 4K.} LGTM's 4K protocol, 2 input views, DepthSplat with
229k Gaussians rendered at $3840{\times}2048$; MaRINeR, Difix and GeoQuery run out of GPU memory at this size. Zoom
boxes at full resolution, at the middle target frame of each scene; numbers: PSNR of that frame.}
\label{fig:supp_qual_4k}
\end{figure*}

\Cref{fig:supp_qual_ds,fig:supp_qual_img,fig:supp_qual_4k} compare the enhancers qualitatively: on DL3DV-140 with 6 and 24 input views (\cref{fig:supp_qual_ds}), on further DL3DV-140 scenes (\cref{fig:supp_qual_img}) and at 4K (\cref{fig:supp_qual_4k}). Each row shows one scene: the full ground-truth frame with a zoom box, and the region inside the box for every method; numbers are the PSNR of the frame shown.

\clearpage
\subsection{Failure cases}
\label{sec:supp_limitations}
\begin{figure*}[!h]
\centering
\setlength{\tabcolsep}{0.5pt}\renewcommand{\arraystretch}{0.6}
\begin{tabular}{cccccccccc}
 & {\scriptsize Render} & {\scriptsize ULR} & {\scriptsize Difix} & {\scriptsize GeoQuery} & {\scriptsize NeRFLiX} & {\scriptsize MaRINeR} & {\scriptsize IBGS} & {\scriptsize \textbf{\method}} & {\scriptsize GT} \\
\includegraphics[height=0.0902\linewidth]{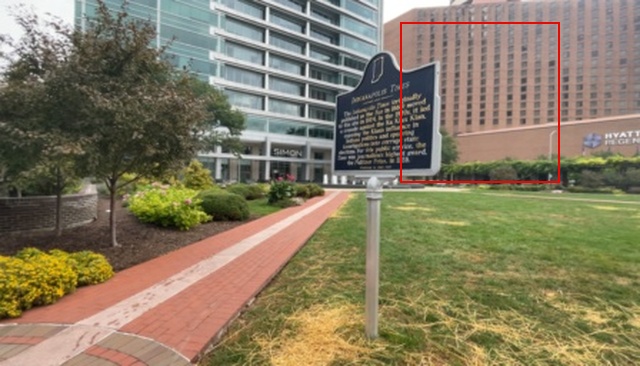} & \includegraphics[width=0.0902\linewidth]{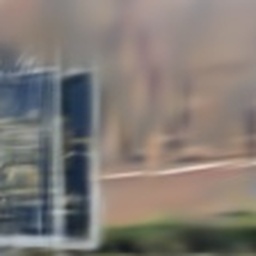} & \includegraphics[width=0.0902\linewidth]{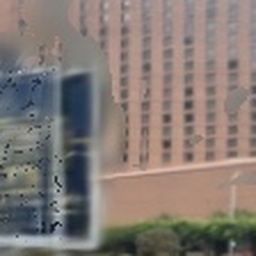} & \includegraphics[width=0.0902\linewidth]{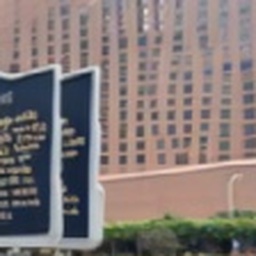} & \includegraphics[width=0.0902\linewidth]{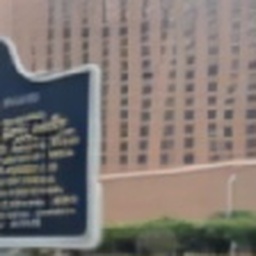} & \includegraphics[width=0.0902\linewidth]{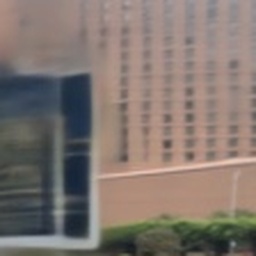} & \includegraphics[width=0.0902\linewidth]{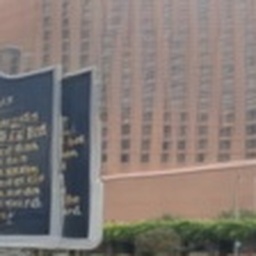} & \includegraphics[width=0.0902\linewidth]{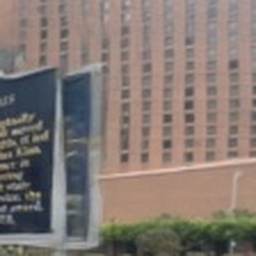} & \includegraphics[width=0.0902\linewidth]{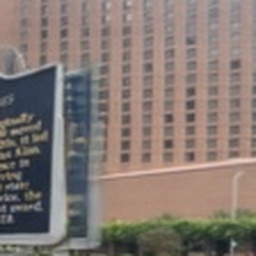} & \includegraphics[width=0.0902\linewidth]{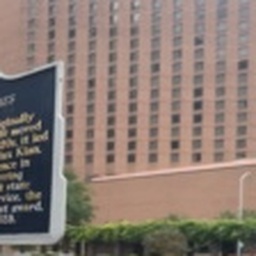} \\
{\scriptsize 6 input views} & {\scriptsize 18.21} & {\scriptsize 19.54} & {\scriptsize 17.12} & {\scriptsize 18.67} & {\scriptsize 21.46} & {\scriptsize 18.64} & {\scriptsize 21.78} & {\scriptsize \textbf{22.62}} & {\scriptsize } \\[1pt]
\includegraphics[height=0.0902\linewidth]{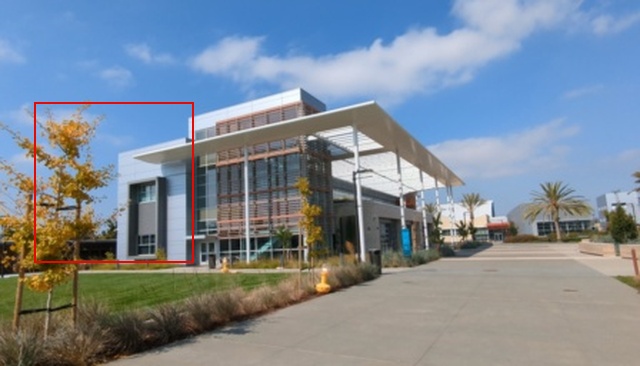} & \includegraphics[width=0.0902\linewidth]{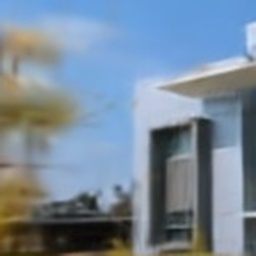} & \includegraphics[width=0.0902\linewidth]{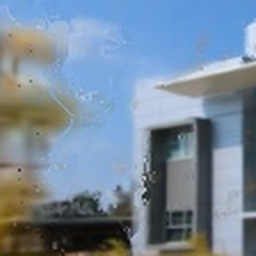} & \includegraphics[width=0.0902\linewidth]{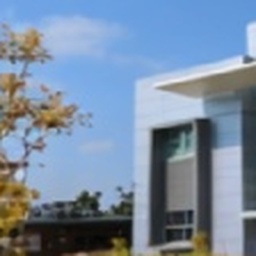} & \includegraphics[width=0.0902\linewidth]{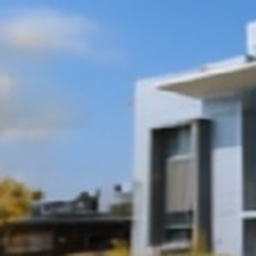} & \includegraphics[width=0.0902\linewidth]{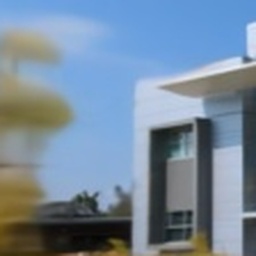} & \includegraphics[width=0.0902\linewidth]{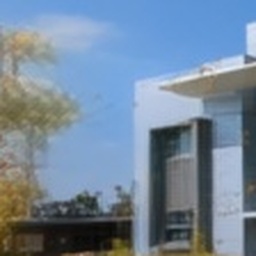} & \includegraphics[width=0.0902\linewidth]{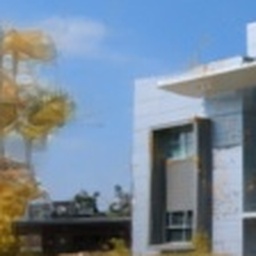} & \includegraphics[width=0.0902\linewidth]{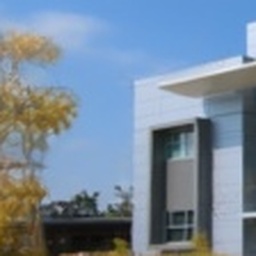} & \includegraphics[width=0.0902\linewidth]{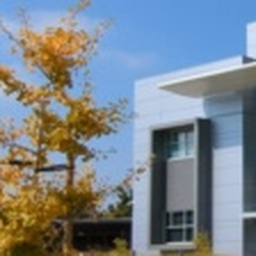} \\
{\scriptsize 6 input views} & {\scriptsize 23.15} & {\scriptsize 23.35} & {\scriptsize 22.22} & {\scriptsize 22.77} & {\scriptsize 23.96} & {\scriptsize 23.29} & {\scriptsize 23.64} & {\scriptsize \textbf{24.22}} & {\scriptsize } \\[1pt]
\end{tabular}
\caption{\textbf{Failure cases.} DL3DV-140, TokenGS from 6 input views, $448{\times}256$. Layout as in \cref{fig:supp_qual_ds}; numbers: PSNR of the frame. Top: the sign's edge is doubled where foreground and background depths mix along the ray. Bottom: thin foliage stays blurred; only Difix sharpens it, with generated detail and the lowest PSNR.}
\label{fig:supp_fail}
\end{figure*}

\Cref{fig:supp_fail} shows two frames where \method leaves visible errors, although its PSNR is the highest among the enhancers. On the sign, the rendered depth distribution mixes the sign and the building behind it, and the fused colors double the sign's edge. On the tree, no sampled candidate resolves the thin foliage, which stays blurred. Further limitations are discussed in \mainref{sec:limitations}.

\FloatBarrier
\section{Further ablations}
\label{sec:supp_ablations}
\label{sec:supp_tables}

\subsection{Hard depth-consistency gating}
\label{sec:supp_ablation_gate}

We test whether hard depth-consistency filtering can replace the soft visibility supplied to our fusion network. A hard filter rejects candidates whose depths disagree with the source view's rendered depth; our method instead provides a continuous visibility cue when predicting fusion weights. We adopt the depth-consistency test used by IBGS~\cite{nguyen2025ibgs} and replace only our visibility mechanism, keeping the remaining model unchanged (\cref{tab:supp_gate}). A candidate at depth $z_{i,k}$ in source camera $i$, where that view renders the expected depth $D_i(u_{i,k})$, is kept, with visibility 1, only if
\begin{equation}
  \frac{\lvert D_i(u_{i,k})-z_{i,k}\rvert}{D_i(u_{i,k})+z_{i,k}}\le\tau,
  \label{eq:supp_gate}
\end{equation}
and is discarded otherwise (IBGS's Eq.~16; the render is always kept).
IBGS uses $\tau=0.001$; for our adapted IBGS baseline, we choose $\tau=0.01$, which performs better than the original threshold (\cref{sec:supp_baselines}).
Each column compares against its own soft-visibility model: the full model with four quantiles, and the model trained with a single depth at $\mu$.

\paragraph{Inference-time gating.}
We evaluate IBGS-style depth-consistency gating at its original threshold, $\tau=0.001$, and at the relaxed threshold, $\tau=0.01$, used for our adapted IBGS baseline. Applying either gate at inference reduces performance relative to soft visibility. Retraining with $\tau=0.01$ recovers part of the loss, but remains below the corresponding soft-visibility model.

\paragraph{Retraining with the gate.}
To test whether the loss arises from changing visibility only at inference, we train two separate models from scratch with the gate ($\tau=0.01$) in place of soft visibility: one uses four spread quantiles, and the other uses a single depth at $\mu$.
Relative to inference-only gating at the same threshold ($\tau=0.01$), retraining narrows the gap to each model's soft-visibility reference but does not close it: $-0.41$\,dB for the single depth and $-1.57$\,dB for four quantiles. At $\tau=0.01$, four quantiles fall below one depth.
These results show that the depth-consistency gate used by our adapted IBGS baseline is less effective than soft visibility in this setting.
\begin{table}[t]
\caption{\textbf{IBGS-style depth-consistency gating.} TokenGS, DL3DV-140, six input views; PSNR$\uparrow$\,/\,SSIM$\uparrow$\,/\,LPIPS$\downarrow$. The columns use four spread quantiles or one depth at $\mu$, each with its own soft-visibility reference. \emph{Gate at inference}: soft visibility is replaced by the gate of \cref{eq:supp_gate} without retraining. \emph{Gate in training}: two separate models, one per column, are trained from scratch for 60k steps with the gate at $\tau=0.01$, the threshold used for our adapted IBGS baseline (original IBGS: $\tau=0.001$).}
\label{tab:supp_gate}
\centering
\small
\begin{tabular}{lcc}
\toprule
 & 4 quantiles (full) & 1 depth at $\mu$ \\
\midrule
soft visibility (\method) & \textbf{27.72\,/\,.871\,/\,.104} & 26.92\,/\,.850\,/\,.117 \\
\midrule
\multicolumn{3}{l}{\emph{gate at inference}} \\
$\tau=0.001$ & 21.98\,/\,.596\,/\,.424 & 24.30\,/\,.768\,/\,.260 \\
$\tau=0.01$  & 24.21\,/\,.776\,/\,.233 & 26.05\,/\,.826\,/\,.160 \\
\midrule
\multicolumn{3}{l}{\emph{gate in training}} \\
$\tau=0.01$, retrained & 26.15\,/\,.831\,/\,.141 & 26.51\,/\,.837\,/\,.132 \\
\bottomrule
\end{tabular}
\end{table}

\subsection{Model components}
\label{sec:supp_ablation_color}
\label{sec:supp_ablation_components}
We test whether color-conditioned fusion weights remain useful with fewer input views, and how much the render and viewing-angle cue contribute. \Cref{tab:inputs_ablation} extends the component ablations of \mainref{tab:ablation_main} to two and four input views and additional components. Each variant is trained from scratch with one change.

To test the role of the sampled colors as network inputs, we remove them from the inputs of the network that predicts the fusion weights and the correction, or shuffle them across candidates, leaving the candidate colors used in the final blend unchanged. Removing colors and shuffling them reduce PSNR by 0.39 and 0.21\,dB at two views, respectively, and by 0.92 and 0.62\,dB at four. The losses grow with the number of views, as at six (\mainref{tab:ablation_main}). These results support predicting fusion weights from each sampled color together with its geometric cues, even with only two input views.
The render's color as a weight input contributes less (0.06--0.08\,dB). Keeping the render as a fusion candidate gains 0.11--0.19\,dB, most with two views; the viewing-angle cue adds at most 0.03\,dB.

We also test how sensitive source selection is to its visibility threshold. Source ranking (\cref{sec:supp_retrieval}) counts a view's vote only where the expected-depth point is visible from it, $v_i^D(u)\ge0.5$. Looser thresholds cost little: $v_i^D\ge0.25$ and $v_i^D\ge0$ lose 0.02 and 0.07\,dB at six views ($v_i^D\ge0$ is lower on 116 of the 140 scenes) and 0.01 and 0.04\,dB at four, and all three agree within 0.01\,dB at two views, with few views to choose from. Applying the two thresholds at inference to the trained full model gives the same ordering ($-$0.01 and $-$0.06\,dB at six views). The default threshold performs best, but performance changes little over the tested thresholds.
\begin{table*}[t]
\caption{\textbf{Further component ablations.} DL3DV-140, TokenGS, $448{\times}256$, extending \mainref{tab:ablation_main} to two and four input views and further components. Each variant changes one component and is trained from scratch. Full model: PSNR\,/\,SSIM\,/\,LPIPS; other rows: their paired difference to it over the 140 scenes. The network-input rows change only the inputs of the network that predicts the fusion weights and the correction; the colors used in the final blend are unchanged. Source ranking: a view votes for a target pixel only where the expected-depth point's estimated transmittance from it is at least the threshold (\cref{sec:supp_retrieval}); the full model uses $v_i^D\ge0.5$.}
\label{tab:inputs_ablation}
\label{tab:colour}%
\label{tab:ablation}%
\centering
\footnotesize
\setlength{\tabcolsep}{2.5pt}
\begin{tabular}{lccc}
\toprule
Variant & 2 views & 4 views & 6 views \\
 & {\scriptsize PSNR$\uparrow$\,/\,SSIM$\uparrow$\,/\,LPIPS$\downarrow$} & {\scriptsize PSNR$\uparrow$\,/\,SSIM$\uparrow$\,/\,LPIPS$\downarrow$} & {\scriptsize PSNR$\uparrow$\,/\,SSIM$\uparrow$\,/\,LPIPS$\downarrow$} \\
\midrule
\textbf{full model} & 20.55\,/\,.639\,/\,.283 & 25.30\,/\,.812\,/\,.147 & 27.72\,/\,.871\,/\,.104 \\
\midrule
\multicolumn{4}{@{}l}{\emph{network inputs}} \\
no render color & $-$0.06\,/\,$-$.003\,/\,+.002 & $-$0.08\,/\,$-$.002\,/\,+.001 & $-$0.07\,/\,$-$.001\,/\,+.001 \\
sampled colors shuffled across candidates & $-$0.21\,/\,$-$.009\,/\,+.023 & $-$0.62\,/\,$-$.019\,/\,+.024 & $-$0.85\,/\,$-$.019\,/\,+.022 \\
no color (geometry and visibility only) & $-$0.39\,/\,$-$.010\,/\,+.040 & $-$0.92\,/\,$-$.022\,/\,+.036 & $-$1.23\,/\,$-$.023\,/\,+.033 \\
\midrule
\multicolumn{4}{@{}l}{\emph{fusion candidates and cues}} \\
no render row (render not a candidate) & $-$0.19\,/\,$-$.007\,/\,+.009 & $-$0.15\,/\,$-$.003\,/\,+.004 & $-$0.11\,/\,$-$.002\,/\,+.002 \\
no viewing-angle cue & 0.00\,/\,.000\,/\,+.001 & $-$0.02\,/\,.000\,/\,+.001 & $-$0.03\,/\,.000\,/\,.000 \\
\midrule
\multicolumn{4}{@{}l}{\emph{source ranking threshold}} \\
$v_i^D\ge0.25$ & 0.00\,/\,.000\,/\,.000 & $-$0.01\,/\,.000\,/\,.000 & $-$0.02\,/\,.000\,/\,.000 \\
$v_i^D\ge0$ & 0.00\,/\,.000\,/\,.000 & $-$0.04\,/\,$-$.001\,/\,.000 & $-$0.07\,/\,$-$.001\,/\,.000 \\
\bottomrule
\end{tabular}
\end{table*}

\FloatBarrier
\FloatBarrier
\section{Experimental details}
\label{sec:supp_details}
\subsection{Dataset details}
\label{sec:supp_data_details}
\Cref{tab:supp_data_details} lists every dataset, split and evaluation index used in this paper. \method is trained on DL3DV-10K scenes disjoint from DL3DV-140. Except for the ablations, all evaluations of \method reuse this checkpoint. On DL3DV-140, the targets are scored only on frames that are not input views. The other backbones run at their own resolutions (\mainref{tab:backbones}), and every enhancer returns an image at the resolution of the render it enhances (Difix and GeoQuery run internally at a higher resolution, \cref{sec:supp_baselines}).

\begin{table*}[t]
\caption{\textbf{Datasets, splits and evaluation indices.} Scenes: the number evaluated (or trained on). YoNoSplat's loader skips one lower-resolution scene, leaving 139 scenes. We use this loader for YoNoSplat and AnySplat throughout, and for all backbones at 12 and 24 views. Targets: number of target views per scene for DL3DV, and per input pair for RealEstate10K and ACID. Input spacing on DL3DV-140, the mean gap between consecutive input views in frames: 47.8, 16.0, 9.6, 8.8 and 6.4 for 2, 4, 6, 12 and 24 views. High resolution: the same 129 scenes at 2K and 4K, using the scene list produced by LGTM's released evaluation code.}
\label{tab:supp_data_details}
\centering
\footnotesize
\setlength{\tabcolsep}{4pt}
\begin{tabular}{@{}lllcccl@{}}
\toprule
Dataset & Use & Index & Scenes & Input views & Targets & Resolution \\
\midrule
DL3DV-10K~\cite{ling2024dl3dv} & training\,/\,validation & TokenGS's sampler (\cref{sec:supp_training}) & 8{,}358\,/\,64 & 2, 4, 6 & 4 & $256^2$ \\
\midrule
DL3DV-140~\cite{ling2024dl3dv} & main benchmark & DepthSplat's~\cite{xu2025depthsplat} & 140\textsuperscript{*} & 2\,/\,4\,/\,6 & 48\,/\,46\,/\,44 & $448{\times}256$ \\
 & & YoNoSplat's~\cite{ye2026yonosplat} & 139 distinct & 12\,/\,24 & 8 & $448{\times}256$ \\
 & high resolution & LGTM's~\cite{lao2026lgtm} & 129 & 2 & 4 & $1920{\times}1024$, $3840{\times}2048$ \\
\midrule
RealEstate10K~\cite{zhou2018stereo} & generalization & pixelSplat's~\cite{charatan2024pixelsplat} & 6{,}474 & 2 & 3 & per backbone \\
 & input-view overlap & NoPoSplat's~\cite{ye2025noposplat} & 5{,}601 pairs & 2 & 3\textsuperscript{\dag} & per backbone \\
ACID~\cite{liu2021infinite} & generalization & pixelSplat's~\cite{charatan2024pixelsplat} & 1{,}595 & 2 & 3 & per backbone \\
\bottomrule
\end{tabular}
\par\smallskip
{\raggedright
\textsuperscript{*}139 scenes for YoNoSplat and AnySplat.\par
\textsuperscript{\dag}Two targets are scored for the 434 input pairs with input--target overlap.\par}
\end{table*}

\paragraph{Checkpoints for RealEstate10K and ACID.}
\label{sec:supp_re10k_protocol}
The overlap experiment uses DepthSplat's released two-view RealEstate10K base model at $256{\times}256$; the cross-dataset evaluation also uses TokenGS's released DL3DV-trained two-view model at $448{\times}256$ and AnySplat's released model at $448{\times}448$. The official TokenGS release does not provide a RealEstate10K-specific checkpoint, so its renders here also test backbone transfer across datasets. DepthSplat and TokenGS use ground-truth cameras; AnySplat predicts cameras, with the target cameras aligned at test time as in \mainref{tab:backbones}. \method uses its single DL3DV-trained checkpoint without fine-tuning.

\paragraph{Image preparation and ground truth.}
The RealEstate10K test chunks contain JPEG frames at $640{\times}360$; $256{\times}256$ is DepthSplat's evaluation resolution. TokenGS center-crops these frames to $630{\times}360$ and downsamples them to $448{\times}256$. AnySplat resizes the short side to 448 pixels and center-crops to $448{\times}448$, which includes some upsampling of the original frames. For each backbone, the source photos and ground-truth targets undergo the same image preparation, and the render and enhanced output are scored against the same target image at that resolution. Thus the higher-resolution targets are derived from the stored frames, rather than from preprocessed $256{\times}256$ images. The different checkpoints, crops and resolutions mean that the tables measure enhancement relative to each backbone's own render.

\paragraph{Overlap groups and target selection.}
NoPoSplat's index estimates geometric overlap between the two input views: the fraction of rays from each view whose projections intersect the other image, taking the smaller fraction of the two directions. This estimate does not test occlusion. We use its published small-, medium- and large-overlap groups and its three indexed target frames, sampled between the input frame positions. Targets that coincide with an input frame are excluded from scoring; this affects 434 of the 5{,}601 input-view pairs.
\subsection{Baseline implementations and evaluation protocols}
\label{sec:supp_baselines}
\Cref{tab:attributes} summarizes, for every enhancer, whether it is generative, which geometry it uses and what its network receives.
The retrained enhancers (NeRFLiX, MaRINeR and IBGS) see the same training data as \method: renders of the frozen TokenGS on the same 8{,}358 DL3DV-10K scenes at $256^2$. Like \method, they are applied to other backbones without retraining.
Difix and GeoQuery use their official weights, and ULR needs no training.
\begin{table*}[t]
\caption{\textbf{Enhancers compared.} Each enhancer receives the same backbone render and input views. References are drawn only from those input views. \ddag: official weights, whose training data include some DL3DV-140 test scenes; \S: trained in our setting on the same TokenGS renders for the same 60k steps as \method (fine-tuned from released weights where available; losses and learning rates in \cref{sec:supp_baselines}), then applied to other backbones without retraining, like \method.}
\label{tab:attributes}
\centering
\small
\setlength{\tabcolsep}{5pt}
\begin{tabular}{lcll}
\toprule
Method & Generative & Geometry used & Inputs to the network \\
\midrule
Difix\mk{\ddag} & \checkmark & -- & render + reference (diffusion latents) \\
GeoQuery\mk{\ddag} & \checkmark & reference depth (MVS; 3DGS in our setting) & render + reference + its depth \\
NeRFLiX\mk{\S} & -- & 3DGS rendered depth (reference warping) & render + 2 depth-warped reference images \\
MaRINeR\mk{\S} & -- & -- (feature matching) & render + reference (VGG features) \\
IBGS\mk{\S} & -- & 3DGS median depth, depth test & source colors at the points \\
\textbf{\method} & -- & 3DGS depth distribution + visibility & render + source colors at 4 depths \\
\bottomrule
\end{tabular}

\end{table*}

\paragraph{NeRFLiX.}
NeRFLiX is fine-tuned from its released weights for 60k steps with its own loss, keeping its inter-viewpoint mixer. Its two references are the input views with the nearest camera centers, warped into the target view through the rendered depth; we use a learning rate of $2\times10^{-5}$, since runs at $2\times10^{-4}$ and runs without reference warping diverged.
\paragraph{MaRINeR.}
MaRINeR keeps its network and two refinement iterations and is fine-tuned from its released weights with our loss and schedule, without its adversarial stage; its single reference is the input view that \method's view selection ranks first.
\paragraph{Released vs fine-tuned weights.}
To ensure that fine-tuning on our data does not weaken NeRFLiX and MaRINeR, \cref{tab:supp_released} also evaluates their released weights zero-shot on the same TokenGS renders as \cref{tab:main_tokengs}.
MaRINeR's released weights fall below the render in PSNR and SSIM; fine-tuning improves every metric at every view count (+2.3 to +3.5\,dB).
For NeRFLiX, fine-tuning improves PSNR (+0.3 to +1.6\,dB) and SSIM at every view count, while the released weights keep a lower LPIPS at two views.
Since the fine-tuned versions have the higher PSNR in every setting, we report them in all other tables.

\begin{table}[t]
\caption{\textbf{Released vs fine-tuned NeRFLiX and MaRINeR.} DL3DV-140, TokenGS, 2--6 input views; PSNR\,$\uparrow$\,/\,SSIM\,$\uparrow$\,/\,LPIPS\,$\downarrow$.
Released: the authors' weights, zero-shot. Fine-tuned: the \S\ rows of \cref{tab:main_tokengs}. Both NeRFLiX versions use the same two references and inter-viewpoint mixer; the fine-tuned version additionally receives references pre-warped through rendered depth.}
\label{tab:supp_released}
\centering
\footnotesize
\setlength{\tabcolsep}{3pt}
\begin{tabular}{lccc}
\toprule
Method & 2 views & 4 views & 6 views \\
\midrule
Render & 19.89\,/\,.624\,/\,.429 & 22.78\,/\,.731\,/\,.331 & 23.69\,/\,.759\,/\,.310 \\
NeRFLiX, released & 20.19\,/\,.643\,/\,.385 & 23.72\,/\,.773\,/\,.254 & 25.09\,/\,.813\,/\,.215 \\
NeRFLiX, fine-tuned & 20.46\,/\,.653\,/\,.403 & 24.71\,/\,.798\,/\,.239 & 26.70\,/\,.849\,/\,.184 \\
MaRINeR, released & 17.86\,/\,.563\,/\,.357 & 20.63\,/\,.690\,/\,.234 & 21.64\,/\,.731\,/\,.197 \\
MaRINeR, fine-tuned & 20.15\,/\,.619\,/\,.291 & 23.73\,/\,.759\,/\,.174 & 25.11\,/\,.803\,/\,.138 \\
\bottomrule
\end{tabular}
\end{table}

\paragraph{IBGS.}
IBGS~\cite{nguyen2025ibgs} is a per-scene method: it optimizes 3DGS for each scene and blends input-view colors on top of the render. As in \cref{sec:setup}, we use only its blending network as an enhancer, built from its released code and trained across scenes on TokenGS renders with our loss and schedule (\S\ in all tables). It uses four intersections near the median depth and the four nearest input views, keeping at most three per pixel via its depth test, and predicts a residual color from their color and ray differences. Since feed-forward Gaussians have no learned normal, we use each Gaussian's shortest axis and relax the depth-test threshold from 0.001 to 0.01 (the original value rejects every input view at 74\,\% of pixels with six views). With the same 64-channel decoder and training setup, $\tau=0.01$ improves PSNR over $\tau=0.001$ by 0.22, 0.78, and 1.28\,dB at two, four, and six views, respectively (TokenGS, DL3DV-140), with higher SSIM and lower LPIPS. Its decoder is widened to 328 channels to match \method's 6.9\,M parameters (\cref{tab:cost}).

\paragraph{Difix and GeoQuery.}
Difix and GeoQuery run with their official weights. We evaluate each at both the render's resolution and a higher resolution: their $1024{\times}576$ training resolution for TokenGS and DepthSplat on DL3DV, and $576{\times}576$ on ACID and RealEstate10K, which keeps the square renders' aspect ratio at the same 576-pixel height. For the additional backbones in \cref{tab:backbones_enh}, we use $1024{\times}576$ for ReSplat and $576{\times}576$ for the square YoNoSplat and AnySplat renders. The render and reference are bicubic-upsampled to this size, and the output is area-downsampled back to the render's resolution. We report the higher-resolution results, which score better for both methods. Each uses the nearest input view as its reference; GeoQuery also receives the backbone's rendered depth at that view in place of its MVS depth, marked invalid (zero, as GeoQuery treats missing MVS depth) where the accumulated opacity is at most 0.5, since the rendered depth is unreliable where the 3DGS renders no surface.

\paragraph{ULR.}\label{sec:supp_ulr}
Unstructured Lumigraph Rendering (ULR)~\cite{buehler2001ulr} is the non-learned blending baseline. ULR blends the source views whose rays are closest in angle to the target ray, through a geometric proxy; its original renderer has no visibility test.

To compare it with \method on equal terms, we implement a strengthened ULR-style blend on the same inputs: the backbone's render and expected depth, the input views, and the backbone's rendered depth at each input view. We deviate from the original ULR in two ways: we add a depth-based visibility test and an extra $1/\theta_i$ angular factor. Both give geometry-only blending its best chance, so that the comparison isolates what learning adds beyond what the geometric signal already provides. Each target pixel's expected depth is back-projected to a point and projected into every input view; a view is eligible if the point lands inside it, in front of its camera, and within 3\,\% of its rendered depth there. We blend up to three eligible views, those whose rays to the point are closest in angle $\theta$ to the target ray, with weights $w_i \propto (1-\theta_i/\theta_{\mathrm{next}})/\theta_i$, where $\theta_{\mathrm{next}}$ is the angle of the next eligible view (no penalty when there is none). The factor $1-\theta_i/\theta_{\mathrm{next}}$ is ULR's angular weight; the added $1/\theta_i$ favors the view closest in angle. With ULR's original weight alone, ULR scores lower ($-0.8$\,dB on DL3DV at 6 views with DepthSplat), so we report the stronger variant. Pixels with no eligible view keep the render; a target never uses its own frame.

\paragraph{Methods not compared.}
Some related methods fall outside this evaluation: GMT~\cite{yoon2024gmt}, GADA~\cite{lim2026gada} and RoGUENeRF~\cite{catleychandar2024roguenerf} lack usable released implementations, and 3DGS-Enhancer~\cite{liu2024gsenhancer} and FlowR~\cite{flowr} optimize the reconstruction per scene. ArtiFixer~\cite{artifixer} and GSFixer~\cite{gsfixer} restore entire render trajectories with large video diffusion models (Wan~2.1 and CogVideoX) within per-scene pipelines that re-optimize the reconstruction on the generated views, and ArtiFixer also aims to generate plausible content in unobserved regions. We represent generative enhancement with Difix~\cite{wu2025difix3d} and GeoQuery~\cite{cao2026geoquery}, which, like \method, enhance each target from the input views in a single pass. We compare IBRNet and GNT separately in \cref{sec:supp_ibr}.

\paragraph{IBRNet implementation.}
The three IBRNet rows of \cref{tab:ibrnet} separate training data from sampling: the released row tests IBRNet as published, the first trained row tests it after training on our data, and the second gives it \method's depths and input views, testing whether retrieving source colors at these depths suffices without the render, which IBRNet never sees.
All three use the official feature network and ray transformer with the unmodified source-view projection and volume rendering.
The released checkpoint is evaluated zero-shot with IBRNet's LLFF~\cite{mildenhall2019llff} settings: 64 samples uniform in inverse depth and 64 importance samples, the fine network's output, every input view as a source, and the clip-level depth bounds used for GNT (\cref{sec:supp_gnt_bounds}).
The first trained variant keeps this sampling, with per-ray near and far bounds at the 10\,\% and 90\,\% compositing-weight quantiles divided and multiplied by 1.25, and the backbone's scene bounds where the render is empty.
The second variant runs only the coarse network at our four depth quantiles, on our (at most three) selected input views.
Both are trained from random initialization for 60{,}000 steps on the same scenes, input views and targets as \method, with TokenGS geometry in training and the evaluated backbone's at test time, our optimizer and schedule (\cref{tab:training_recipe}) at IBRNet's learning rate of $5\times10^{-4}$, and IBRNet's loss, the color MSE of its coarse and fine outputs, on 4{,}096 random rays per step, since full $256^2$ targets with 128 samples per ray do not fit in memory.
IBRNet's loss mask, which requires more than eight samples seen by two views, is dropped for both, since no ray passes it with four samples and every pixel is scored at test time.

\paragraph{GNT implementation.}
We evaluate GNT's released generalization checkpoint zero-shot and after 60{,}000 fine-tuning steps on our DL3DV training scenes, using the same scene and view sampler as \method. GNT receives source images and camera parameters, without an initial rendered image. Training minimizes color MSE on 2{,}048 random rays per step from one scene and four target frames at $448\times256$. Evaluation uses 64 samples per ray and all provided input views.

\paragraph{Depth bounds for GNT.}\label{sec:supp_gnt_bounds}
Both variants use clip-level LLFF-style~\cite{mildenhall2019llff} bounds derived from released COLMAP reconstructions, with the same rule at training and test time. Training uses DL3DV-10K COLMAP; evaluation uses the official DL3DV-10K-Benchmark COLMAP for all 140 scenes. For each frame, we compute near and far bounds from the 0.1 and 99.9 percentiles of the depths of its SfM points. Frames whose near bound is below $0.1$ times the clip's median near bound, or whose far bound exceeds ten times its median far bound, are excluded. The remaining minimum near and maximum far bounds are multiplied by 0.9 and 1.6, respectively, and scaled by 0.15 into TokenGS's coordinate frame.
These bounds use released SfM geometry rather than geometry predicted solely from the provided input photos.

\paragraph{High-resolution evaluation protocol.}\label{sec:supp_highres_protocol}
The following protocol is used for the high-resolution evaluation in \mainref{sec:highres} (\mainref{tab:lgtm_main}), including native target-size renders and the footprint filter.
\par\nopagebreak[4]
\noindent\textbf{Data and inputs.} All blocks use LGTM's test set~\cite{lao2026lgtm}, using frames at $3840{\times}2160$, JPEG-compressed at quality 70 as in its pipeline. DepthSplat predicts one primitive per input pixel in each of the two views: 983{,}040 at $960{\times}512$, or 229{,}376 at $448{\times}256$ (23\,\% of the former). LGTM adds a $2{\times}2$ texture at 2K or a $4{\times}4$ texture at 4K to each primitive; its primitive count follows directly from the pixel-aligned $960{\times}512$ grid reported by LGTM~\cite{lao2026lgtm}. As in LGTM, input photos and targets are resized and center-cropped to the target size (full resolution at 4K, downsampled at 2K); \method is not retrained at high resolution, while LGTM is trained for each backbone.

\noindent\textbf{Rendering.} The renders rasterize the Gaussians directly at the evaluated size. To prevent the thin Gaussians from leaving holes, we keep their input-size footprint using Mip-Splatting's 3D filter~\cite{yu2024mipsplatting}:
\begin{equation}
  \Sigma' = \Sigma + \sigma_{\mathrm{filter}}^2 I,
  \qquad
  \sigma_{\mathrm{filter}}^2 = 0.3\,\frac{z^2}{f_{\mathrm{src}}^2}
  \left(1-\frac{1}{s^2}\right).
  \label{eq:supp_footprint}
\end{equation}
Here, $\Sigma$ is the Gaussian covariance, $z$ and $f_{\mathrm{src}}$ are its depth and focal length in the source view at the input size, and $s$ is the ratio of the target size to the input size. LPIPS is evaluated at 1024\,px, as in LGTM.

\paragraph{Cost measurement protocol.}\label{sec:supp_cost_protocol}
\Cref{tab:cost_protocol} specifies the hardware, software, warm-up, timing and scope of each measurement in \cref{tab:cost}.
\begin{table}[t]
\centering
\small
\setlength{\tabcolsep}{4pt}
\caption{\textbf{How the cost in \cref{tab:cost} is measured.}}
\label{tab:cost_protocol}
\begin{tabular}{@{}l>{\raggedright\arraybackslash}p{0.68\linewidth}@{}}
\toprule
Setting & Value \\
\midrule
\multicolumn{2}{@{}l}{\emph{Setup}} \\
GPU & one NVIDIA H100 (80\,GB HBM3), no other job on it \\
Software & PyTorch 2.7 (CUDA 12.6); Difix and GeoQuery in their own environments, PyTorch 2.4 (CUDA 12.1) \\
Input & first DL3DV-140 test scene, TokenGS, 6 input views, $448{\times}256$ \\
Execution & eager (no \texttt{torch.compile}), no gradients; TF32 on for cuDNN convolutions, off for matrix multiplication \\
Precision & each method in its training precision: bf16 autocast for \method and the \S\ enhancers, fp32 for Difix and GeoQuery \\
Batch & Batched: 8 targets per call, time divided by 8; Difix and GeoQuery: one target per call. Single: one target per call for every method \\
\midrule
\multicolumn{2}{@{}l}{\emph{Timing}} \\
Warm-up & 3 calls, not timed \\
Measurement & median wall-clock time of 10 calls, with the GPU synchronized before and after each call \\
Overhead & the enhancer's input preparation from the frozen backbone (\eg our candidates, 1.5\,ms) plus its network. Difix and GeoQuery: one diffusion step including the bicubic upsampling to $1024{\times}576$ and the area downsampling back \\
ULR & no network; the blend of up to three input views per pixel (\cref{sec:supp_ulr}); one, two or three views give the same 0.9\,ms and 0.7\,GB \\
Not included & the backbone: its render (0.21\,ms per target) and its scene encoding (34\,ms per scene) \\
FPS & $1000\,/\,(\text{overhead} + 0.21\,\text{ms})$: targets per second, render included \\
\midrule
\multicolumn{2}{@{}l}{\emph{Size, compute and memory}} \\
Parameters & learned parameters of the enhancer, all modules included (Difix and GeoQuery: U-Net, VAE, text encoder and, for GeoQuery, its geometry modules) \\
GFLOPs & the network's forward pass per target, counted by PyTorch's \texttt{FlopCounterMode} (one multiply-add = 2 FLOPs) \\
Peak memory & Peak allocated GPU memory above the resident backbone
and its outputs, including enhancer weights, prepared inputs and the source visibility profiles,
persistent and temporary allocations, in GB ($10^9$ bytes).
Memory is reported per call at the batch sizes above, without
normalization by the number of targets. \\
\bottomrule
\end{tabular}
\end{table}
\FloatBarrier
\subsection{Architecture details}
\label{sec:supp_arch}

\begin{figure*}[!htb]
  \centering
  \includegraphics[width=\textwidth]{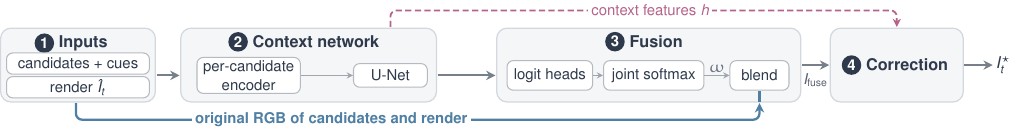}%
  \caption{\textbf{\method architecture overview.}
  (1)~Inputs: the candidates and their cues, sampled as in
  \mainref{fig:method}, and the initial render.
  (2)~A per-candidate encoder embeds each candidate, and a U-Net turns the
  stacked candidate features into context features~$h$.
  (3)~Logit heads, conditioned on~$h$, score every candidate and the
  render; one joint softmax gives weights~$\omega$ that blend the original
  RGB of the candidates and the render at the same target pixel
  into~$I_{\mathrm{fuse}}$.
  (4)~A correction head, conditioned on~$h$ and~$I_{\mathrm{fuse}}$, predicts a
  bounded color correction, which is added to give~$I_t^\star$.
  The paragraphs below detail stages (1)--(4); \cref{tab:supp_layers} lists the layers and channel sizes.}
  \label{fig:supp_arch}
\end{figure*}

The model of \mainref{sec:blend} is described in four stages, numbered as in
\cref{fig:supp_arch}: (1)~inputs, (2)~a context network, (3)~fusion, and
(4)~a correction head.
The model has 6.9\,M parameters (\cref{tab:supp_layers}).
All dimensions below omit the batch axis.

\paragraph{(1) Inputs.}
Each candidate has nine semantic input channels, in the implementation order below. $W_{i,k}$ is the source color sampled for candidate $k$ in view $i$ (\cref{eq:warp}), visibility $v_{i,k}$ is defined in \mainref{eq:occlusion_cue}, and $q_k$ is the candidate's quantile level.
\begin{center}
\small
\setlength{\tabcolsep}{6pt}
\begin{tabular}{@{}lcl@{}}
\toprule
Input & Channels & Encoding \\
\midrule
Sampled source RGB & 3 & Normalized RGB $\mathcal N(W_{i,k})$ \\
Visibility & 1 & $v_{i,k}$ \\
Quantile level & 1 & $q_k$ \\
Initial-render RGB & 3 & Normalized RGB $\mathcal N(\hat I_t)$ \\
Viewing angle & 1 & Log angle $\eta_{i,k}$ \\
\bottomrule
\end{tabular}
\end{center}
Source and render RGB use the standard ImageNet channel normalization. For valid candidates, the viewing-angle cue is $\eta_{i,k}(u)=\tfrac12\log_{10}(\gamma_{i,k}(u)+0.01)$, where $\gamma_{i,k}$ is the viewing angle in degrees, computed from the ray cosine clamped to $[0,1]$. The viewing-angle cue is set to zero for invalid observations.

\paragraph{(2) Context network.}
The shared candidate encoder produces features of shape $H\times W\times4\times S\times32$, where $S\le3$ is the number of selected input views. Features of invalid candidates are zeroed, and missing source slots are padded to three. Concatenating channels by increasing quantile, with source rank varying within each quantile, gives $H\times W\times384$.

\begin{samepage}
A convolutional stem feeds a four-level U-Net (\cref{tab:supp_layers}). Every encoder and decoder block uses two convolution--GroupNorm--SiLU layers, with 32 groups. Downsampling uses $2\times2$ average pooling. The decoder bilinearly upsamples to each encoder map's size, adds that map, then applies its block. Before the final upsampling and skip addition, a projection reduces 256 channels to 128. The output context $h(u)$ has shape $H\times W\times128$.
\par
\end{samepage}

\paragraph{(3) Fusion.}
The source logit head combines each candidate's features with a projection of $h$, then adds a bias specific to its depth--view slot. The render head combines normalized render RGB with $h$. Their layers are listed in \cref{tab:supp_layers}. Source logits have shape $H\times W\times4\times S$, and the render has one logit per pixel.

Invalid source candidates receive logit $-10^4$; the render is never masked. The final source and render logit convolutions and the slot-bias convolution are initialized to zero, giving uniform weights over valid candidates and the render at the start of training.

Let $\ell_0(u)$ denote the render logit and $\ell_{i,k}(u)$ the source
logits. The set $\mathcal A(u)$ contains the render index $0$ and the
source indices $(i,k)$ for which the validity mask of \mainref{sec:hyp} is $M_{i,k}(u)=1$.
The normalized weights are
\begin{equation}
  \omega_a(u)=
  \frac{\exp\ell_a(u)}
       {\sum_{b\in\mathcal A(u)}\exp\ell_b(u)},
  \quad a\in\mathcal A(u),
  \label{eq:kernel}
\end{equation}
with zero weight for masked entries.
Each weight multiplies one RGB vector at the same target pixel, as in
\mainref{eq:blend}.
With three selected views, one softmax normalizes 12 source logits and
one render logit.

\paragraph{(4) Correction head.}
The correction head takes $h$ concatenated with the blended RGB and applies a convolution followed by $0.2\tanh$ (\cref{tab:supp_layers}). The bounded correction is added to the blend, as in \mainref{eq:correction}. Its convolution is initialized to zero.
\begin{table}[!htbp]
\centering
\small
\setlength{\tabcolsep}{4pt}
\renewcommand{\arraystretch}{1.12}
\caption{\textbf{Network layer specifications.} Channel lists for the U-Net give the output width of each block. GroupNorm uses 32 groups. For efficient convolution, the candidate encoder stores a $32\times16\times3\times3$ weight tensor: nine input channels carry data, seven are zero-padded, and the weights on the padded channels remain zero. These registered weights are included in the 6.9\,M parameters.}
\label{tab:supp_layers}
\begin{tabular}{@{}p{0.24\linewidth}p{0.24\linewidth}p{0.46\linewidth}@{}}
\toprule
Module & Channels & Layers and operations \\
\midrule
Candidate encoder & $9\to32$ & $3\times3$ conv, SiLU; input padded to 16 channels \\
Context stem & $384\to128\to128$ & $3\times3$ conv, SiLU, $3\times3$ conv \\
U-Net encoder & $128,256,256,256$ & Four blocks, each with two $3\times3$ conv--GroupNorm--SiLU layers \\
U-Net decoder & $256,256,128$ & Three blocks of the same form; additive skips \\
Final skip projection & $256\to128$ & $1\times1$ conv, before final upsampling \\
\midrule
Candidate logit head & $32\to32\to1$ & $3\times3$ conv shared across candidates, add context projection, SiLU, $1\times1$ conv \\
Context projection & $128\to32$ & $3\times3$ conv without bias \\
Slot biases & $128\to12$ & $1\times1$ conv; one bias per depth--view slot \\
Render feature encoder & $3\to32$ & $3\times3$ conv, SiLU \\
Render logit head & $160\to128\to1$ & Concatenate render features with $h$; $1\times1$ conv, SiLU, $1\times1$ conv \\
\midrule
Correction head & $131\to3$ & Concatenate $h$ with blended RGB; $1\times1$ conv, $0.2\tanh$ \\
\bottomrule
\end{tabular}
\end{table}
\subsection{Training details}
\label{sec:supp_training}

\paragraph{Data and sampling.}
We follow the DL3DV training pipeline of TokenGS~\cite{ren2026tokengs}, the backbone that renders the novel views \method learns to enhance during training.
It provides the preprocessed $256\times256$ images and normalizes the cameras to the first input view, with translations scaled by 0.15 (random reflection disabled). It samples the input frames as follows. From each scene, an interval of 10 to 40 frames is drawn, with its length and position chosen uniformly at random. Its first and last frames are input views, and the remaining input views are drawn at random from the frames in between. Each sample also has four target frames, drawn from the same interval.
We depart from it in two ways.
First, we ensure that the scenes we train on are disjoint from the test set: training and validation use 8{,}358 and 64 DL3DV-10K scenes, none of which is in DL3DV-140.
Second, we ensure that target frames are never given as inputs: the targets are drawn only from the frames of the interval that are not input views.

\paragraph{Backbone.}
Training uses a frozen TokenGS~\cite{ren2026tokengs} model with
1{,}024 tokens at $256{\times}256$, smaller than the 4{,}096-token
checkpoints we evaluate on DL3DV-140.
Thus, even the TokenGS results test transfer to a configuration
not used during enhancer training; the other four backbone families
test transfer across architectures.
The smaller model keeps the pre-rendered reconstructions of thousands
of training scenes cheap to store and fast to render.

\paragraph{Training settings.}
\Cref{tab:training_recipe} lists the optimizer, schedule, batch and precision settings.

\begin{table}[h]
\centering
\small
\setlength{\tabcolsep}{4pt}
\caption{\textbf{Training settings of \method.}}
\label{tab:training_recipe}
\begin{tabular}{@{}ll@{}}
\toprule
Setting & Value \\
\midrule
Parameters & 6.9\,M, trained from scratch \\
Hardware & one NVIDIA H100 (80\,GB) \\
\midrule
\multicolumn{2}{@{}l}{\emph{Optimizer and schedule}} \\
Optimizer & AdamW, $\beta_1{=}0.9$, $\beta_2{=}0.999$, $\epsilon{=}10^{-8}$ \\
Weight decay & 0.01 \\
Peak learning rate & $4\times10^{-4}$ \\
Schedule & 500 linear warm-up steps, then cosine decay to $0.02\times$ peak \\
Steps & 60{,}000 (final checkpoint, no early stopping) \\
Gradient-norm clipping & 1.0 \\
\midrule
\multicolumn{2}{@{}l}{\emph{Batch and loss}} \\
Image size ($W\times H$) & $256\times256$ \\
Batch size & 8 scenes, 4 targets each \\
Gradient accumulation & 2 steps of 4 scenes \\
Loss & MSE $+\,0.2\,$LPIPS (VGG, frozen) \\
\midrule
\multicolumn{2}{@{}l}{\emph{Precision}} \\
Autocast & bf16 \\
TF32 & on for cuDNN convolutions, off for matrix multiplication \\
Seed & 0 \\
\bottomrule
\end{tabular}
\end{table}

\paragraph{Loss and numerics.}
The L2 term in \mainref{eq:loss} averages squared RGB errors over pixels and channels.
Both loss terms are averaged over the target views and divided by the number of accumulation steps.
Predictions are not clipped before either loss term; LPIPS is called with \texttt{normalize=True}, which maps inputs from $[0,1]$ to $[-1,1]$. At evaluation, predictions are clipped to $[0,1]$ before computing all metrics.
TF32 matrix multiplication is disabled to keep the reprojection accurate.
Scene samples whose Gaussians contain non-finite values are dropped, and optimizer steps with a non-finite gradient norm are skipped.
\FloatBarrier
\subsection{Depth sampling and color retrieval}
\label{sec:supp_retrieval}

\paragraph{Compositing and depth.}
The rasterizer sorts Gaussians front-to-back by their center depths,
measured along the camera's $z$ axis.
For a camera $j$ and Gaussian opacity $\alpha_{j,g}(u)$, the compositing
weights, accumulated opacity, and expected depth are
\begin{equation}
  \begin{aligned}
    \beta_{j,g}(u)&=\alpha_{j,g}(u)
      \prod_{g'<g}\bigl(1-\alpha_{j,g'}(u)\bigr),\\
    A_j(u)&=\sum_g\beta_{j,g}(u),\\
    D_j(u)&=\frac{\sum_g\beta_{j,g}(u)z_{j,g}}{A_j(u)}.
  \end{aligned}
  \label{eq:weight}
\end{equation}
Here, $g'<g$ denotes the rasterizer's front-to-back compositing order.
Expected depth is defined where $A_j>0$.
Subscripts $t$ and $i$ denote the target and input cameras, respectively.
For nonempty target rays, the cumulative fraction in \mainref{eq:quantiles}
is a step function with jumps at Gaussian center depths.
Each quantile hypothesis selects the first center depth reaching that
fraction, without interpolation between centers.

\paragraph{Depth sampling variants.}
The variants in \mainref{tab:distribution_main} change only the hypothesis depths $d_k(u)$.
The narrow band uses four quantiles evenly spaced from the 40th to the 60th percentile.
The log-uniform variant uses four depths evenly spaced in log depth between $d_{0.1}$ and $d_{0.9}$.
The fixed-width variant uses four depths evenly spaced in log depth between $\mu e^{-0.23}$ and $\mu e^{0.23}$; this width is the average 10th--90th percentile log-depth span over validation pixels covered by the reconstruction, so it matches the average spread without adapting to each pixel's distribution.

\paragraph{Projection and validity.}
For a target pixel $u$ and hypothesis $d_k(u)$, the 3D point, source
projection, and sampled RGB are
\begin{equation}
  \begin{aligned}
    X_k(u)&=\pi_t^{-1}(u,d_k(u)),\\
    u_{i,k}&=\pi_i(X_k(u)),\\
    W_{i,k}(u)&=I_i(u_{i,k}).
  \end{aligned}
  \label{eq:warp}
\end{equation}
Pixel centers are $(x{+}0.5,\,y{+}0.5)$, with $x$ the column and $y$ the row.
Back-projection multiplies the camera-intrinsic inverse by this homogeneous
pixel coordinate and the camera-$z$ depth, then transforms to world space.
Source observations use bilinear sampling with border padding and
\texttt{align\_corners=False}.

A candidate is valid when the rendered target depth $D_t>10^{-2}$,
the source-camera depth $z_{i,k}>10^{-3}$, and the projected coordinates
lie in $[0,W]\times[0,H]$; depth thresholds are in the reconstruction's
scene scale. No opacity or visibility threshold is applied.

\par\penalty-200
\begingroup\interlinepenalty=10000
\paragraph{Occlusion estimation.}
To estimate how visible a 3D point is from each source camera, we precompute a coarse per-pixel depth profile.
We rasterize the fixed Gaussians from source camera $i$ and, for each pixel $p$, record its accumulated opacity $A_i(p)$ and 64 quantile depths of its normalized compositing-weight CDF $F_{i,p}(z)$:
\begin{equation}
  \kappa_{i,m}(p)=
  \inf\left\{z:F_{i,p}(z)\ge\frac{m+\tfrac12}{64}\right\},
  \quad m=0,\ldots,63.
\end{equation}
\endgroup
At query time, we reconstruct $F_{i,p}$ by linear interpolation in log depth between adjacent quantile depths (zero before the first, one at or beyond the last).
Multiplying by $A_i(p)$ gives the estimated accumulated opacity before a queried depth.
$P_i(p,z)$ bilinearly interpolates these per-pixel opacity estimates in image coordinates. For candidate $(i,k)$, we query it at the projected source coordinate $u_{i,k}$ and slightly in front of its source-camera depth $z_{i,k}$. The resulting visibility is $v_{i,k}(u)=1-P_i(u_{i,k},0.95\,z_{i,k})$, as in \mainref{eq:occlusion_cue}; the 5\,\% margin keeps a point's own surface from occluding it.
Sampling coordinates are clamped to the outer pixel centers, and unresolved quantile depths are clamped to $10^{-6}$ before taking logs.
Fusion and source ranking both use this visibility.
Candidate validity is not thresholded by visibility.
Target quantiles use the exact first-crossing Gaussian depths in \mainref{eq:quantiles}.

\paragraph{Source ranking.}
The ranking uses expected-depth projections and the same validity test,
with the additional requirement $v_i^D(u)\ge0.5$.
Here, $v_i^D$ is one minus the estimated accumulated opacity evaluated at
the expected-depth point
$\pi_t^{-1}(u,D_t(u))$ instead of $X_k(u)$, using the same 5\% depth margin.
Each pixel with an eligible source votes for the one with largest ray
cosine; equal cosines select the first source in input order.
The up to three views with the most votes over the target grid are selected, in descending order; if fewer than three views receive votes, views without votes fill the remaining slots.
Sources with the same frame index as the target are excluded.

\paragraph{Invalid candidates and empty rays.}
Exact quantiles are resolved when target opacity exceeds $10^{-3}$;
otherwise all four take the last contributing Gaussian depth.
Zero hypothesis depths are replaced by the largest hypothesis depth in
that target view, lower-bounded by $10^{-2}$, to keep the cues finite.
Pixels without valid expected target depth still have $M_{i,k}=0$.
Non-finite sampled RGB values are set to zero.
Other invalid source observations retain their border-sampled RGB in
the candidate encoder, but their encoded features are zeroed before
context stacking and their fusion logits are masked.
Each valid source candidate contributes only its sampled color $W_{i,k}(u)$.
When all source candidates are invalid, the fused color is exactly
the initial rendered color at that pixel; the correction remains active.

\paragraph{Stored rendering quantities.}
Before rounding, the initial render is
$\sum_g\beta_g c_g+(1-A)c_{\mathrm{bg}}$, where $c_g$ is Gaussian RGB
and $c_{\mathrm{bg}}$ is the renderer's background color.
As in training, the initial render is quantized to 8 bits, and the expected depths and the target opacity are stored in fp16; target quantile depths are taken from the rasterizer before this rounding.

\end{document}